\documentclass[11pt,letterpaper]{article}

\usepackage[letterpaper,margin=0.82in]{geometry}
\usepackage{times}
\usepackage{microtype}
\usepackage{graphicx}
\usepackage{float}
\usepackage{placeins}
\usepackage{flafter}
\usepackage{algorithm}
\usepackage{algpseudocode}
\usepackage{amsmath,amssymb,bm}
\usepackage{booktabs}
\usepackage{multirow}
\usepackage{array}
\usepackage{xcolor}
\usepackage[font=small,labelfont=bf,skip=5pt]{caption}
\usepackage[hidelinks]{hyperref}

\graphicspath{{figures/}}

\newcommand{\yolf}{\textup{\textsc{YOLF}}}
\newcommand{\sahi}{\textup{\textsc{SAHI}}}
\newcommand{\car}{\textup{\textsc{CAR}}}
\newcommand{\scahi}{\textup{\textsc{SCAHI}}}
\newcommand{\ap}[1]{\mathrm{AP}_{#1}}

\title{\vspace{-1.2em}\Large\bfseries
You Only Look Focused: Detector-Guided Region Allocation and\\
Geometry-Driven Global Suppression}

\author{
\begin{tabular}{cc}
\textbf{Priyangshu Mukherjee} & \textbf{Rao Kumar Shrinidhi Reddy} \\
RV University, Bengaluru, India & RV University, Bengaluru, India \\
{\small\texttt{priyangshu.tech@gmail.com}} & {\small\texttt{rkumar664422@gmail.com}} \\[0.85em]
\textbf{Ankitha Hathwar T N} & \textbf{S.H. Shabbeer Basha} \\
RV University, Bengaluru, India & Vidyashilp University, Bengaluru, India \\
{\small\texttt{ankithahathwar7@gmail.com}} & {\small\texttt{shabbeer.basha@vidyashilp.edu.in}}
\end{tabular}
}
\date{}

\begin{document}
\maketitle

\begin{abstract}
In high-resolution object detection, downsampling a frame to a detector's nominal input size erases small targets, while running frozen detectors at high native resolutions strains memory and degrades large-object accuracy under scale shift. Learned sparse-query and adaptive cropping methods avoid uniform scanning through domain-specific training and often architectural coupling, whereas uniform slicers stay detector-agnostic while spending passes on empty background and splitting objects across tile borders. Dynamic slicers skip empty tiles yet rely on confidence-ranked global merging, while dense fusion requires pre-NMS prediction tensors unavailable in query-based transformers and black-box APIs. Inside an isolated crop, however, a detector can be locally accurate on a severed object yet blind to whether it extends past the border. Local detection belongs to the model, whereas cross-view aggregation is a problem of geometric observability.

We present \yolf{} (You Only Look Focused), a training-free inference framework that coordinates region allocation and global suppression using only decoded bounding boxes and source-window coordinates, keeping weights and per-pass decoding untouched. \yolf{} allocates computation from coarse to fine via a global discovery pass, a boundary-shifted coverage grid, and uncertainty-guided zoom crops. It then reconciles overlapping candidates in three steps: interior-border filtering (Stage~4), continuous radial weighting inside each crop via Geometric Non-Maximum Suppression (GNMS), and a full-frame scale rule (Base Trust) to protect large global anchors. Using defaults fixed once on a disjoint $500$-image VisDrone-dev split, we evaluate five benchmarks under frozen YOLOv8x and five detector architectures on VisDrone-val, where \yolf{} outperforms \sahi{}-NMS by $+2.7$ to $+5.1$ AP and \scahi{} by $+2.3$ to $+5.2$ AP. On domain-trained aerial weights, it lifts overall AP while keeping $+12.0$ and $+8.5\,\ap{l}$ above \sahi{}-NMS at \mbox{$1.8\times$--$1.9\times$} lower latency via batched crop inference against sequential \sahi{}, and on COCO val2017 it avoids tiled drops ($50.6$ vs.\ $50.3$ AP single-pass, matching SP-1280 latency at $+6.1$ AP). Isolated on identical external \sahi{} proposals, our suppression pipeline cuts Fragment Survival Rate by $2.6\times$ ($24.2\%$ to $9.3\%$) and adds $+1.9$ $\mathrm{AP}@500$ over \sahi{}-NMS ($+1.2$ over DAHI CMA-NMS, $+11.4$ on MOT17Det); a $2 \times 2 \times 2$ factorial shows that Stage~4 filtering and Base Trust drive the AP gains (matching Ultralytics-Cut on VisDrone-val, $23.36$ vs.\ $23.33$), while the full \yolf{} pipeline halves surviving near-seam tile fragments relative to both Ultralytics-Cut ($5.8\%$ vs.\ $11.8\%$ within $32$\,px) and Stage~4 + Base Trust ($11.4\%$), shifting VisDrone FSR from $9.41\%$ to $9.32\%$ ($48.08\% \rightarrow 48.11\%$ on MOT17Det) at $-0.10$ / $-0.34$ AP. Resolution sweeps also map compact and foreground-scale settings where single-pass scaling stays preferable.
\end{abstract}

\section{Introduction}
\label{sec:intro}

Standard object detectors achieve high throughput by resizing input images to a fixed working resolution. In high-resolution imagery from aerial platforms, roadside cameras, and urban surveillance feeds, frames often span millions of pixels and place distant targets only a few dozen pixels across alongside large foreground objects. Downsampling such frames shrinks small targets below the effective stride of the feature backbone and strips out the fine spatial cues needed for recognition. Raising the single-pass input resolution (for example, evaluating a detector natively at $1280$ to $2560$\,px) recovers many small targets, though compute and activation memory grow roughly with image area. Evaluating a detector far past its trained resolution can also push foreground objects outside its learned scale range: on VisDrone-val, scaling YOLOv8x from $640$ to $2560$\,px lowers large-object $\ap{l}$ from $64.8$ to $58.2$, and even on domain-trained aerial weights (\texttt{visdrone-yolov8m}), raising native resolution from $640$ to $1920$\,px lowers $\ap{l}$ from $60.28$ to $44.45$ (Table~\ref{tab:sota_visdrone}).

\begin{figure}[t]
    \centering
    \includegraphics[width=\textwidth]{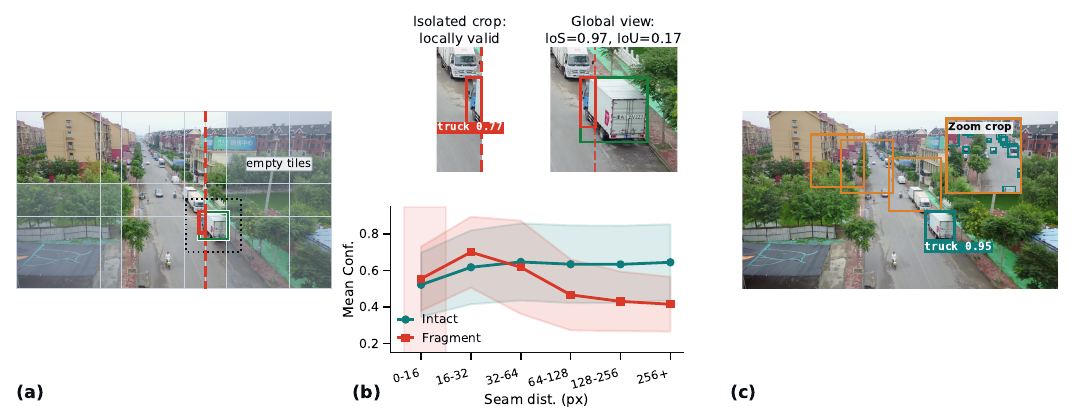}
    \caption{\textbf{Local detection vs.\ cross-view geometric observability on VisDrone-val.} \textbf{(a)} Uniform overlapping \sahi{} slicing wastes detector calls on empty sky and road tiles while bisecting foreground vehicles across internal tile seams. \textbf{(b)} Top: inside an isolated crop, a severed truck produces a locally valid, high-confidence partial box (score $0.77$; $\mathrm{IoS}=0.97$ inside the intact global truck but symmetric $\mathrm{IoU}=0.17$), evading score-ranked IoU-NMS. Bottom: across VisDrone-val \sahi{} grid detections ($s \ge 0.25$), seam fragments retain high confidence out to $32$\,px from tile borders before dropping toward the interior. \textbf{(c)} \yolf{} allocates uncertainty-guided zoom crops to distant clusters, and suppresses truncated fragments geometrically (\texttt{truck 0.95} global anchor preserved).}
    \label{fig:teaser}
\end{figure}

Prior work navigates this trade-off along three directions. Learned sparse-query and adaptive cropping detectors, such as QueryDet~\cite{yang2022querydet}, ClusDet~\cite{yang2019clusdet}, DMNet~\cite{li2020dmnet}, and CZDet~\cite{meethal2023cz}, avoid uniform high-resolution processing by focusing computation on dense regions through auxiliary sub-networks or density-guided training. They achieve strong accuracy and speed within their target domain, at the cost of domain-specific training and frequent coupling to internal feature-pyramid layers. Training-free slicers such as \sahi{}~\cite{akyon2022sahi} take the opposite path, keeping drop-in generality across arbitrary detectors by partitioning the frame into an overlapping tile grid. Because that grid is uniform, however, it spends equal compute on empty sky or road and bisects foreground objects along tile borders (Fig.~\ref{fig:teaser}a). Subsequent methods improve each half of uniform slicing independently: dynamic schedulers skip empty tiles while keeping confidence-ranked merging (greedy NMS, GreedyNMM, or WBF~\cite{solovyev2021wbf}), margin-aware rules such as DAHI~\cite{suarez2026dahi} pair a global pass with a binary $10$\,px border band ($\mathrm{IoS} > 0.90$), and dense fusion methods such as \scahi{}~\cite{becker2026scahi} model spatial reliability prior to decoding. Pre-NMS fusion improves cross-tile merging when compatible dense heads exist, yet cannot be applied directly to query-based transformers or black-box APIs returning only decoded boxes, leaving post-decode mergers dependent on local confidence or narrow binary border cutoffs.

A recurring failure mode in post-decode box merging comes from how local detector confidence behaves near crop borders. Consider a foreground truck bisected by an internal tile seam (Fig.~\ref{fig:teaser}b). Inside that isolated crop, the visible pixels actually belong to a truck, and the detector emits a tight box around the visible slice with score $0.77$. That score is not a calibration error; within its field of view, the detector is right. Across \sahi{} grid detections on VisDrone-val ($s \ge 0.25$), fragment boxes within $32$\,px of a tile border statistically exceed the mean confidence of intact objects ($0.56$ vs.\ $0.52$ within $16$\,px, $n = 1{,}310$ vs.\ $1{,}273$, two-sample normal $z = 4.73$, $p = 2.2 \times 10^{-6}$; peaking at $0.70$ vs.\ $0.62$ from $16$ to $32$\,px, $n = 513$ vs.\ $2{,}852$, $z = 8.84$, $p = 9.3 \times 10^{-19}$, despite overlapping per-box spreads with std $\approx 0.18\text{--}0.20$), while remaining at $0.62$ across $32$ to $64$\,px before dropping steeply to $0.47$ past $64$\,px. What the detector cannot observe is whether the truck ends at the border or continues outside it. During merging, the severed piece sits almost completely inside the intact full-frame truck ($\mathrm{IoS} = 0.97$) yet shares low symmetric overlap ($\mathrm{IoU} = 0.17$). Confidence-ranked IoU suppression therefore leaves the duplicate fragment intact. Local detection within a window belongs to the model, whereas global reconciliation across views is a problem of geometric observability.

Guided by this distinction, we introduce \yolf{} (You Only Look Focused), a training-free inference framework that coordinates region allocation and global reconciliation solely from decoded bounding boxes and their crop-window geometry, without modifying weights or touching internal features or pre-NMS tensors (Fig.~\ref{fig:arch}a). Inference runs in two decoupled phases. First, coarse-to-fine allocation pairs a full-frame discovery pass, a boundary-shifted coverage grid that avoids narrow border slivers, and uncertainty-guided zoom crops aimed at small, ambiguous clusters (Fig.~\ref{fig:teaser}c). Because the detector runs unmodified on every crop, both NMS-based and NMS-free models keep their native per-pass decoding. Second, global suppression resolves cross-view overlap using each candidate's source-window geometry in three steps: an interior-border filter removes edge-clipped detections, \emph{Geometric Non-Maximum Suppression (GNMS)} smoothly downweights near-border crop boxes by radial border distance, and a simple scale rule on full-image detections (\emph{Base Trust}) preserves full weight on large global anchors while discounting small global candidates so sharper crop detections win. Together, our central hypothesis is that pairing coarse-to-fine allocation with geometry-driven reconciliation raises small-object recall and cuts Fragment Survival Rate (FSR) across detector families without retraining, internal head access, or the large-object drop of single-pass scaling and uniform slicing.

We study a family of six geometric kernels for GNMS and adopt Super-Gaussian as our fixed default after selecting it on a disjoint $500$-image VisDrone-dev split. As our ablations confirm, extent-aware kernels in the same family (Corridor and Projection) score even higher on foreground-heavy scenes when border filtering is off. Once set on VisDrone-dev, every default in \yolf{} and every published default of our baselines stays fixed across all datasets and architectures, isolating genuine out-of-domain transfer rather than per-benchmark tuning.

We evaluate \yolf{} across five canonical benchmarks: aerial traffic (VisDrone), tiny aerial targets (AI-TOD v2), thermal driving (FLIR), urban driving (KITTI), and crowded pedestrian video (MOT17Det), plus a standard-resolution COCO val2017 control. To isolate reconciliation from extra crops, we freeze identical \sahi{} proposals and benchmark our suppression rules against competing post-decode mergers via TIDE error attribution~\cite{bolya2020tide}, seam-proximity tracing, and FSR. We also verify transfer across five architectures (YOLOv8x, YOLO26x, RT-DETR-L, RF-DETR-Large, Faster R-CNN) and public $10$-class domain-trained aerial weights. On VisDrone-val, \yolf{} beats \sahi{}-NMS by $+2.7$ to $+5.1$ AP and \scahi{} by $+2.3$ to $+5.2$ AP across all five architectures; on domain-trained weights, it improves overall AP while keeping $+12.0$ and $+8.5\,\ap{l}$ above \sahi{}-NMS; on COCO val2017, it avoids tiled degradation ($50.6$ vs.\ $50.3$ AP single-pass and $49.5$ \sahi{}-NMS); and on frozen \sahi{} boxes, it cuts FSR by $2.6\times$ ($24.2\%$ to $9.3\%$) and gains $+1.94$ $\mathrm{AP}@500$ ($+11.44$ on MOT17Det). Resolution sweeps also map compact and foreground-scale settings where single-pass scaling (SP-1280 / SP-1536) remains competitive.

Our contributions are summarized as follows:
\begin{itemize}
    \item \textbf{Geometric observability diagnosis:} We separate within-window recognition from cross-view geometric observability, showing why valid crop fragments evade confidence-ranked NMS and quantifying the failure via border confidence profiles, Fragment Survival Rate (FSR), and TIDE attribution.
    \item \textbf{Training-free \yolf{} framework:} We present a detector-agnostic framework coupling coarse-to-fine allocation (global pass, boundary-shifted grid, targeted zoom) with interior-border filtering, a six-kernel GNMS family, and Base Trust, running solely on decoded boxes and crop geometry across NMS and NMS-free detectors.
    \item \textbf{Decoupled transfer and regime map:} We isolate standalone reconciliation gains on identical external \sahi{} boxes against post-decode mergers (including DAHI's CMA-NMS rule, PASI, \car{}, and Ultralytics-Cut), separate interior-border filtering and Base Trust (the primary AP drivers) from GNMS's near-seam cleanup, verify cross-architecture and domain-trained transfer without per-domain tuning, and map where scaled single passes remain preferable.
\end{itemize}

\section{Related Work}
\label{sec:related}

High-resolution small-object detection follows three main directions: detector adaptation and learned region selection, inference-time slicing and dense fusion, and post-decode box merging (Table~\ref{tab:positioning}).

\subsection{Detector Adaptation and Learned Region Selection}
One family modifies the detector backbone or feature pyramid directly to retain fine spatial cues. TPH-YOLOv5~\cite{zhu2021tphyolov5} inserts transformer prediction heads and attention modules into convolutional backbones. To avoid evaluating dense high-resolution feature pyramids everywhere, QueryDet~\cite{yang2022querydet} attaches a Cascade Sparse Query head to FPN levels so coarse predictions guide sparse convolutions only at promising locations, while CEASC~\cite{du2023ceasc} adds context-enhanced adaptive sparse convolutions to keep global context during sparse inference.

A parallel line operates at the image level by learning where to crop. AutoFocus~\cite{najibi2019autofocus} trains a focus-pixel predictor to extract high-resolution FocusChips. In aerial imagery, ClusDet~\cite{yang2019clusdet} trains cluster-proposal (CPNet) and scale-estimation (ScaleNet) sub-networks, DMNet~\cite{li2020dmnet} predicts density maps for cropping, GLSAN~\cite{deng2021glsan} learns global-local fusion with a self-adaptive selector end-to-end, and UFPMP-Det~\cite{huang2022ufpmp} packs foreground crops into mosaics under multi-proxy training. Focus-and-Detect~\cite{koyun2022focus} pairs a Gaussian Mixture Model-supervised focus network with a detector fine-tuned on focal patches. CZDet~\cite{meethal2023cz} avoids separate proposal networks by retraining the detector to emit density crops directly, while CAMS-AI~\cite{chen2026camsai} pairs a trained Region Proposal Network with DBSCAN clustering. Across both feature-level and crop-level designs, learned selection achieves strong domain accuracy while tying deployment to retraining under domain or scale shifts and often to internal FPN layers.

\subsection{Inference-Time Slicing, Guided Allocation, and Dense Fusion}
To stay independent of model internals, \sahi{}~\cite{akyon2022sahi} partitions frames into an overlapping uniform grid paired with an optional full-image pass (supporting both zero-shot inference and slicing-aided fine-tuning). Uniform slicing transfers across detectors immediately, at the cost of running equal passes on empty background and splitting foreground objects along tile seams. Later slicers trim background waste or adapt tile geometry: ASAHI~\cite{zhang2023asahi} switches between $6$- and $12$-patch grids by image size and pairs Cluster-DIoU-NMS with slicing-assisted fine-tuning; GOIS~\cite{muzammul2025gois} applies two-stage hierarchical slicing to drop background patches and adjust slice size and overlap to density; and DAHI~\cite{suarez2026dahi} combines a global pass with density-guided crops (RDE and DACS) and Crop Margin Aware NMS (CMA-NMS). Adaptive crop scheduling is thus well developed; the remaining bottleneck is reconciling predictions across views without losing black-box generality.

Moving merging ahead of decoding, the concurrent preprint \scahi{}~\cite{becker2026scahi} splats dense pre-NMS predictions across overlapping tiles into a spatial-scale volume weighted by a raised-cosine border taper, followed by coverage normalization and peak-grid extraction. On YOLO and FCOS detectors, keeping pre-NMS signals improves over box-level NMS on identical tile sets. Because coverage weighting operates on dense per-location prediction tensors (such as auxiliary one-to-many heads on YOLOv10), adapting it directly to one-to-one transformers or black-box APIs is not straightforward, motivating stronger reconciliation after decoding.

\subsection{Post-Decode Box Fusion and Observation-Window Reconciliation}
Standard post-decode mergers use confidence and inter-box geometry alone. Greedy NMS orders candidates by score and suppresses by IoU, so a severed fragment with high containment ($\mathrm{IoS}$) inside an intact full-image box yet low symmetric $\mathrm{IoU}$ can survive. Soft-NMS~\cite{bodla2017softnms} decays scores smoothly with IoU, while DIoU-NMS and Cluster-NMS~\cite{zheng2020distance,zheng2022ciou} (combined as Cluster-DIoU-NMS in ASAHI~\cite{zhang2023asahi}) add center distance during suppression. Adaptive NMS~\cite{liu2019adaptivenms} scales thresholds using a learned density branch. Coordinate-merging methods combine overlapping boxes directly: GreedyNMM~\cite{akyon2022sahi} merges under IoS, clearing fragments while risking merging distinct neighbors in dense crowds; Weighted Boxes Fusion (WBF)~\cite{solovyev2021wbf} and Non-Maximum Weighted (NMW)~\cite{zhou2017cad} average box coordinates by score or IoU, which pulls an intact global box toward a truncated tile fragment when the two meet.

Fewer methods inspect where a box lies inside its source crop. Focus-and-Detect~\cite{koyun2022focus} uses Incomplete Box Suppression (IBS) along focal crop edges, though with binary rules tied to supervised focal patches. DAHI's CMA-NMS~\cite{suarez2026dahi} flags boxes inside a $10$\,px border band and suppresses them when IoS against an unflagged box exceeds $0.90$, falling back to IoU-NMS elsewhere; as Fig.~\ref{fig:teaser}b shows, narrow binary cutoffs miss confident fragments $16\text{--}32$\,px inside the tile and apply no smooth interior decay. Two concurrent works explore complementary window signals: \car{}~\cite{na2026car} rescales confidence by cross-view agreement after a margin check, altering score order without modifying suppression weighting or global-scale protection, while PASI~\cite{pasi2026} applies quadratic center-to-margin score weighting inside greedy NMS for cyclic equirectangular panoramas, without Stage~4 border deletion or full-frame scale anchoring.

\yolf{} brings hard interior-border filtering, continuous 2D rectangular source-window weighting (GNMS), and scale-weighted full-frame anchoring (Base Trust) together inside a decoded-box interface. Section~\ref{sec:experiments} evaluates this design against DAHI's post-decode CMA-NMS rule, \car{}, PASI, and \scahi{} on identical frozen box sets (beating PASI by $+0.93$ AP on VisDrone-val and $+8.01$ AP on MOT17Det, Table~\ref{tab:fusion_ctrl}) and across five detector families.

\begin{table}[t]
\centering
\caption{\textbf{Methodological positioning of high-resolution detection and inference frameworks.} \emph{Method families reflect primary methodological emphasis and are not mutually exclusive. ``Required Representation'' denotes inputs needed beyond the image; ``Inference Training-Free'' indicates whether deployment requires no additional training or architectural modification (noting where original papers also evaluate slicing fine-tuning). $\dagger$ denotes concurrent 2026 preprints evaluated directly in Section~\ref{sec:experiments}.}}
\label{tab:positioning}
\scriptsize
\setlength{\tabcolsep}{3.5pt}
\begin{tabular}{@{}>{\raggedright\arraybackslash}p{2.3cm}>{\raggedright\arraybackslash}p{2.6cm}>{\raggedright\arraybackslash}p{2.7cm}>{\raggedright\arraybackslash}p{2.1cm}>{\raggedright\arraybackslash}p{2.1cm}>{\raggedright\arraybackslash}p{3.6cm}@{}}
\toprule
Method Family & Representative Methods & Region Allocation & Required Representation & Inference Training-Free & Global Reconciliation Mechanism \\
\midrule
Detector \& sparse feature adaptation & TPH-YOLOv5, QueryDet, CEASC & Dense / sparse FPN & Internal features \& heads & No (supervised) & Detector-native NMS \\
\addlinespace[3pt]
Learned region selection & AutoFocus, ClusDet, DMNet, GLSAN, UFPMP-Det, Focus-and-Detect, CZDet, CAMS-AI & Learned focus, cluster, mosaic, or RPN ROIs & Auxiliary selector or retrained model & No (supervised) & Standard NMS or rule-based IBS \\
\addlinespace[3pt]
Exhaustive slicing & \sahi{} & Fixed overlapping grid + global pass & Decoded boxes & Yes (optional fine-tuning) & Score + IoU (NMS) or IoS (GreedyNMM) \\
\addlinespace[3pt]
Adaptive / guided slicing & ASAHI, GOIS & Resolution- / density-adaptive grids & Decoded boxes & Yes (ASAHI paper uses SAF) & Cluster-DIoU-NMS / optimized NMS \\
\addlinespace[3pt]
Margin-aware slicing & DAHI & Global pass + density-guided crops & Decoded boxes + crop margins & Yes & Binary CMA-NMS ($10$\,px band + strict IoS) \\
\addlinespace[3pt]
Dense pre-NMS fusion & \scahi{}$^\dagger$ & Uniform overlapping grid & Dense pre-NMS prediction grids & Yes (compatible heads) & Pre-NMS raised-cosine taper + peak grid \\
\addlinespace[3pt]
Cross-view score rescoring & \car{}$^\dagger$ & Multi-view / tiled inference & Decoded boxes + view margin insets & Yes & Score-only re-ranking via view votes \\
\addlinespace[3pt]
Panoramic border weighting & PASI$^\dagger$ & Cyclic equirectangular slicing & Decoded boxes + crop margins & Yes & Quadratic center-to-margin weight in NMS \\
\addlinespace[3pt]
\textbf{Post-decode geometric suppression} & \textbf{\yolf{} (Ours)} & \textbf{Global pass, shifted grid, zoom} & \textbf{Decoded boxes + crop coordinates} & \textbf{Yes} & \textbf{Border filter + GNMS + Base Trust} \\
\bottomrule
\end{tabular}
\end{table}

\section{Method}
\label{sec:method}

\yolf{} separates \emph{where a detector looks} (Stages~1--3) from \emph{how overlapping cross-view predictions are reconciled} (Stages~4--5), operating solely on decoded bounding boxes and crop coordinates.

\subsection{Decoded-Box Contract and Cross-View Failure Modes}
\label{sec:contract}

\begin{figure}[t]
    \centering
    \includegraphics[width=0.95\textwidth]{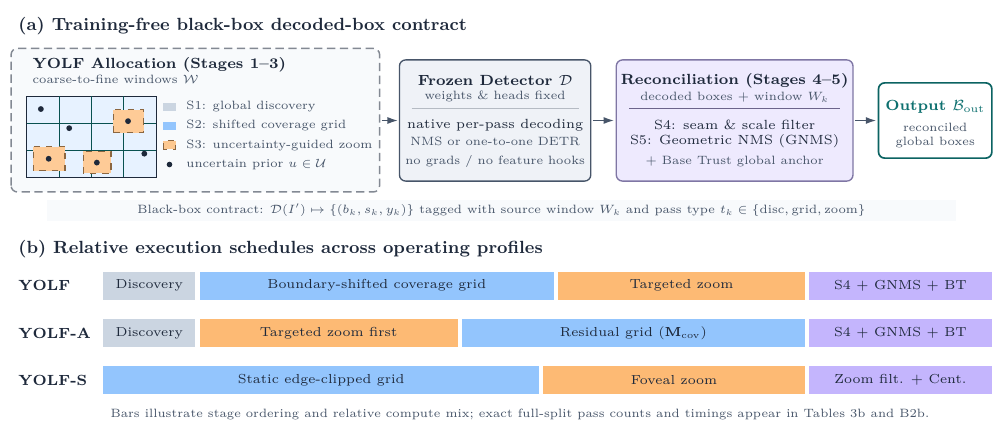}
    \caption{\textbf{General \yolf{} architecture and operating schedules.} \textbf{(a) Training-free black-box decoded-box contract (default \yolf{} flow):} \yolf{}'s coarse-to-fine allocation policy (Stages~1--3: global discovery, boundary-shifted coverage grid, and uncertainty-guided zoom) feeds crops to the frozen detector $\mathcal{D}$ (preserving native local decoding without gradients, parameter updates, or dense feature hooks) and passes decoded boxes tagged with source-window geometry to kernel-agnostic post-decode reconciliation (Stage~4 seam/scale filtering, Stage~5 Geometric NMS, and Base Trust global anchoring). \textbf{(b) Relative execution schedules:} \yolf{}-A and \yolf{}-S share the same black-box decoded-box contract while reordering or adapting their allocation and reconciliation stages as shown (static edge-clipped grid, foveal zoom, and linear centrality).}
    \label{fig:arch}
\end{figure}

\paragraph{Decoded-Box and Source-Window Interface.}
Let $I \in \mathbb{R}^{H \times W \times 3}$ be a high-resolution image and $\mathcal{D}$ an unmodified, frozen detector with nominal working resolution $S \times S$ (default $S = 640$). Invoking $\mathcal{D}$ on any image or crop $I'$ yields its native decoded boxes:
\begin{equation}
\mathcal{D}(I') = \{(b_k, s_k, y_k)\}_{k=1}^{M},
\end{equation}
where $b_k$ is a bounding box, $s_k \in [0, 1]$ is the detector confidence, and $y_k$ is the predicted class. \yolf{} accesses no weights, gradients, internal feature pyramids, or pre-NMS prediction grids (Fig.~\ref{fig:arch}a), so both NMS-based detectors and one-to-one NMS-free architectures keep their native local decoding.

Given planned observation windows $\{W_t\}_{t=1}^{T}$, \yolf{} runs $\mathcal{D}$ on each crop, projects local detections into global pixel coordinates via $\mathcal{T}_{W_t}$, and tags each box with its source window $W_k = (w_{x1}, w_{y1}, w_{x2}, w_{y2})$ (pixel span $w_W \times h_W$) and pass type $t_k \in \{\mathrm{disc}, \mathrm{grid}, \mathrm{zoom}\}$. Global reconciliation operates only on the tagged box set $\mathcal{C} = \{(b_k, s_k, y_k, W_k, t_k)\}_{k=1}^{N}$, where $(w_k, h_k)$ denotes the image-space width and height of $b_k$ in pixels.

\paragraph{Why Score-Only Global Merging Fails.}
Conventional merging treats confidence $s_k$ as an intrinsic property of the object alone. Across multi-view crops, however, $s_k$ depends jointly on $(\text{object}, W_k)$: inside an isolated tile cutting a vehicle, the detector sees no pixels beyond $W_k$ and assigns a high local score to the visible slice. When a cut fragment $A$ competes against an intact detection $B$ of the same object, ranking by $s_k$ alone fails in two ways:
\begin{enumerate}
    \item \textbf{Fragment Suppression:} If $s_A > s_B$ and $\mathrm{IoU}(A, B) > \tau_{\mathrm{nms}}$, score-ranked NMS keeps the truncated fragment $A$ and suppresses the intact detection $B$.
    \item \textbf{Fragment Duplication:} If $A$ lies within $B$ ($A \subset B$), symmetric overlap equals the area ratio $\mathrm{IoU}(A, B) = |A| / |B|$, which can stay below $\tau_{\mathrm{nms}}$ even when directed containment $\mathrm{IoS}(A, B) = 1$. IoU-NMS never fires, leaving both the complete object and its severed duplicate in the output.
\end{enumerate}
Resolving both failures through a decoded-box interface requires scoring each detection jointly with its source-window geometry.

\subsection{Coarse-to-Fine Region Allocation (Stages~1--3)}
\label{sec:allocation}

\yolf{} separates \emph{coverage} (guaranteed tile-scale coverage independent of global-pass blind spots) from \emph{refinement} (zooming only where initial evidence is small and uncertain). Both \yolf{} and \yolf{}-A plan all grid and zoom windows upfront in batched passes, whereas \yolf{}-S derives zoom crops after a static grid pass (Section~\ref{sec:variants}).

\paragraph{Stage~1: Global Discovery Pass.}
\yolf{} runs $\mathcal{D}$ once on the full image $I$ at nominal scale $S = 640$ (letterboxed to $S \times S$ under Ultralytics backends, or via each detector's native input transform on TorchVision Faster R-CNN and RF-DETR-Large) using discovery confidence $\tau_{\mathrm{disc}} = \min(\tau_{\mathrm{eval}}, 0.05)$ (equal to $\tau_{\mathrm{eval}} = 0.01$ under our COCO protocol, and more permissive at standard deployment thresholds), local suppression $\mathrm{IoU}_{\mathrm{disc}} = 0.25$, and cap $D_{\max} = 500$. Decoded boxes map to global pixel coordinates with $W_{\mathrm{full}} = (0, 0, W, H)$ and $t_k = \mathrm{disc}$. All discovery boxes may seed Stage~3 zoom, while those with $s_k \ge \tau_{\mathrm{eval}}$ enter global reconciliation as full-frame evidence. Throughout Stages~1--3, external $S = 640$ resizing and local IoU thresholds ($\mathrm{IoU}_{\mathrm{disc}} = 0.25$ and $\mathrm{IoU}_{\mathrm{tile}} = 0.65$) apply only to backends exposing them; TorchVision Faster R-CNN and RF-DETR-Large use their native preprocessing and unmodified decoding.

\paragraph{Stage~2: Boundary-Shifted Coverage Grid.}
To cover the image at tile scale without relying on discovery recall, \yolf{} divides the frame into $C \times R$ cells:
\begin{equation}
C = \max\!\left(1,\, \left\lceil \frac{W}{S} \right\rceil\right), \qquad R = \max\!\left(1,\, \left\lceil \frac{H}{S} \right\rceil\right),
\end{equation}
with cell steps $p_w = \lceil W / C \rceil$ and $p_h = \lceil H / R \rceil$. Each tile expands the larger of $S$ and the cell step by span multiplier $\rho = 0.20$:
\begin{equation}
v_w = \min\!\left(W,\, \left\lceil \max(S, p_w)(1 + \rho) \right\rceil\right), \qquad v_h = \min\!\left(H,\, \left\lceil \max(S, p_h)(1 + \rho) \right\rceil\right).
\end{equation}
Because the base span is floored at $S$, $\rho$ acts as a margin multiplier rather than a strict fractional overlap (even at $\rho = 0$, a $640$\,px tile overlaps neighbors whenever $p_w < S$ or $p_h < S$).

For cell $(i, j)$ centered at $(c_x, c_y) = ((i + 0.5)p_w,\, (j + 0.5)p_h)$, edge-clipped grids truncate border tiles at the image boundary, leaving narrow slivers with distorted aspect ratios. \yolf{} shifts border windows \emph{inward} instead to keep the full $v_w \times v_h$ footprint:
\begin{equation}
w_{x1} = \mathrm{round}\!\left(\min\!\left(\max\!\left(c_x - \frac{v_w}{2},\, 0\right),\, \max(W - v_w,\, 0)\right)\right), \qquad w_{x2} = \min(W,\, w_{x1} + v_w),
\end{equation}
with $w_{y1}, w_{y2}$ computed identically along $H$. Since $v_w \ge p_w$ (and $v_h \ge p_h$), every tile contains its nominal cell $[i p_w,\, \min(W, (i+1)p_w)]$ even when shifted inward to $[0, v_w]$ or $[W - v_w, W]$, guaranteeing full $[0, W] \times [0, H]$ coverage.

\paragraph{Stage~3: Uncertainty-Guided Targeted Zoom.}
Distant or crowded targets frequently surface in Stage~1 as small, low-confidence detections. \yolf{} collects a seed set $\mathcal{U}$ of discovery centers satisfying
\begin{equation}
\mathcal{U} = \left\{(c_x, c_y)_k \;\middle|\; t_k = \mathrm{disc},\; s_k < \tau_{\mathrm{unc}} = 0.50,\; \max(w_k, h_k) \le s_{\mathrm{unc}} = 64\text{ px}\right\},
\end{equation}
using low confidence as an operational seed gate rather than a calibrated probability. To focus compute on clusters rather than isolated noise, \yolf{} greedily packs $\mathcal{U}$ into at most $K = 8$ square zoom windows of nominal side $S_z = \max(64,\, \min(S / 2,\, \max(W, H)))$. Letterboxing a $w_c \times h_c$ crop to $S \times S$ gives isotropic magnification $m_{\mathrm{eff}} = \min(S / w_c,\, S / h_c) = S / \max(w_c, h_c)$, yielding $2\times$ zoom whenever $\max(W, H) \ge S / 2 = 320$\,px (and higher only when both image sides are under $320$\,px). On single-tile images ($C = R = 1$), the zoom budget is capped at $2(C+1)(R+1) - CR = 7$, while $K = 8$ holds on all larger frames.

For each uncovered seed $u_i \in \mathcal{U}$, a candidate window $\mathcal{W}(u_i)$ is centered at $u_i$, shifted inward to $[0, W] \times [0, H]$ without shrinking whenever an axis exceeds $S_z$, and clipped along any axis shorter than $S_z$. At each step, \yolf{} selects the window covering the most uncovered seeds under half-open containment $[x_1, x_2) \times [y_1, y_2)$, stopping early if fewer than $m_{\min} = 2$ seeds remain covered. Each selected window is re-centered to the mean of its covered seeds (reverting to $u_i$ if coverage drops) before marking those seeds consumed. Because candidate windows are updated and re-centered dynamically, Stage~3 is a fast coverage-inspired heuristic rather than an exact submodular solver. All benchmark experiments evaluate this uncertainty-guided planner, while our reference package also exposes an optional confidence-sorted placed-tile effective-radius zoom policy alongside it. Grid tiles and zoom crops execute in batched detector passes ($\tau_{\mathrm{eval}} = 0.01$, local $\mathrm{IoU}_{\mathrm{tile}} = 0.65$, $D_{\max} = 500$), bounding total passes at $1 + R \cdot C + K$ regardless of object density.

\subsection{Geometry-Driven Global Reconciliation (Stages~4--5)}
\label{sec:reconciliation}

Global reconciliation resolves cross-view reliability in three steps: filtering directly cut interior border boxes (Stage~4), discounting near-border detections smoothly inside intact crops (Stage~5a), and weighting full-image detections by scale during suppression (Stage~5b). Section~\ref{sec:experiments} tests each step additively on identical external \sahi{} proposals.

\paragraph{Stage~4: Interior-Border and Zoom Scale Filter.}
A detection touching the outer boundary of the full image may be an actually truncated scene object, whereas a detection flush against an \emph{interior} crop edge faces artificial seam clipping while an overlapping tile or global pass sees the complete object. For local coordinates $(x_1^{\mathrm{loc}}, y_1^{\mathrm{loc}}, x_2^{\mathrm{loc}}, y_2^{\mathrm{loc}})$ inside window $W_k = (w_{x1}, w_{y1}, w_{x2}, w_{y2})$ of span $(w_W, h_W)$, \yolf{} evaluates an interior-border indicator with margin $\delta = 2$\,px:
\begin{equation}
\begin{aligned}
\mathbb{I}_{\mathrm{inner}}(b_k, W_k) &= \big(x_1^{\mathrm{loc}} \le \delta \land w_{x1} > 0\big) \lor \big(y_1^{\mathrm{loc}} \le \delta \land w_{y1} > 0\big) \\
&\quad \lor \big(x_2^{\mathrm{loc}} \ge w_W - \delta \land w_{x2} < W\big) \lor \big(y_2^{\mathrm{loc}} \ge h_W - \delta \land w_{y2} < H\big).
\end{aligned}
\end{equation}
Any \texttt{grid} or \texttt{zoom} box with $\mathbb{I}_{\mathrm{inner}} = \mathrm{True}$ is discarded, while detections along true outer image boundaries ($w_{x1} = 0$, $w_{y1} = 0$, $w_{x2} = W$, or $w_{y2} = H$) stay exempt. Because a contained fragment ($\mathrm{IoS} \approx 1$) with low $\mathrm{IoU} < \tau_{\mathrm{nms}}$ cannot be suppressed by ranking changes alone (Failure Mode~2), removing directly clipped border boxes prior to NMS is essential. Since $320$\,px zoom crops target small clusters rather than large foreground objects, any \texttt{zoom} box larger than $\max(w_k, h_k) > \tau_{\mathrm{zoom}} = S / 4 = 160$\,px is discarded as well.

\paragraph{Stage~5a: Continuous Source-Window Weighting (GNMS).}
Removing boxes within $2$\,px of an interior edge eliminates direct clips, yet VisDrone-val \sahi{} grid detections ($s \ge 0.25$, Fig.~\ref{fig:teaser}b) show fragment mean confidence exceeding intact boxes out to $32$\,px inside the tile border ($0.70$ vs.\ $0.62$ in $16\text{--}32$\,px) and remaining high into $32\text{--}64$\,px ($0.62$ before dropping to $0.47$ past $64$\,px). To downweight near-border detections smoothly without penalizing interior predictions, GNMS assigns each surviving crop box a geometric prior weight $q(b_k, W_k) \in [0, 1]$ inside its source window $W_k$.

\begin{figure}[t]
    \centering
    \includegraphics[width=0.52\textwidth]{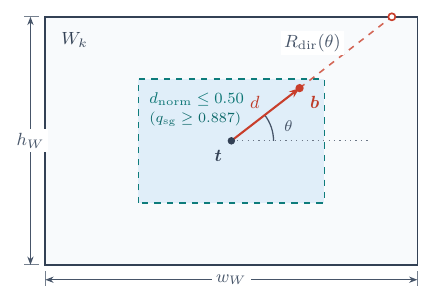}
    \caption{\textbf{Directional boundary distance $R_{\mathrm{dir}}(\theta)$ inside observation window $W_k$ ($w_W \times h_W$).} From window center $\bm{t}$ toward detection center $\bm{b}$, $d$ measures radial offset and $R_{\mathrm{dir}}(\theta)$ gives the exact exit distance along the ray; the shaded central region marks $d_{\mathrm{norm}} \le 0.50$ ($q_{\mathrm{sg}} \ge 0.887$).}
    \label{fig:gnms_geom}
\end{figure}

Let $(t_{cx}, t_{cy}) = (w_W/2,\, h_W/2)$ be the window center and $(b_{cx}, b_{cy})$ be the local box center, with displacement $(\Delta x, \Delta y) = (b_{cx} - t_{cx},\, b_{cy} - t_{cy})$ and radial distance $d = \sqrt{\Delta x^2 + \Delta y^2}$. Along the unit outward ray $(\cos\theta, \sin\theta) = (\Delta x / d,\, \Delta y / d)$, the exact distance from the window center to the rectangular boundary of $W_k$ is:
\begin{equation}
\label{eq:rdir}
R_{\mathrm{dir}}(\theta) = \min\!\left(r_x(\theta),\, r_y(\theta)\right), \quad r_x(\theta) = \begin{cases} \dfrac{w_W}{2|\cos\theta|} & \text{if } |\cos\theta| > 0, \\ +\infty & \text{otherwise}, \end{cases} \quad r_y(\theta) = \begin{cases} \dfrac{h_W}{2|\sin\theta|} & \text{if } |\sin\theta| > 0, \\ +\infty & \text{otherwise}, \end{cases}
\end{equation}
yielding a dimensionless radial offset $d_{\mathrm{norm}} = \min\!\big(1,\, d / \max(R_{\mathrm{dir}}(\theta),\, 10^{-6})\big)$ that is exact for arbitrary rectangular crops and axis-aligned rays (Fig.~\ref{fig:gnms_geom}). For any center inside $W_k$, Eq.~\eqref{eq:rdir} simplifies algebraically to $d / R_{\mathrm{dir}}(\theta) = \max\!\big(2|\Delta x| / w_W,\, 2|\Delta y| / h_W\big)$, the window-normalized $\ell_\infty$ displacement from the crop center.

\begin{figure}[t]
    \centering
    \includegraphics[width=\textwidth]{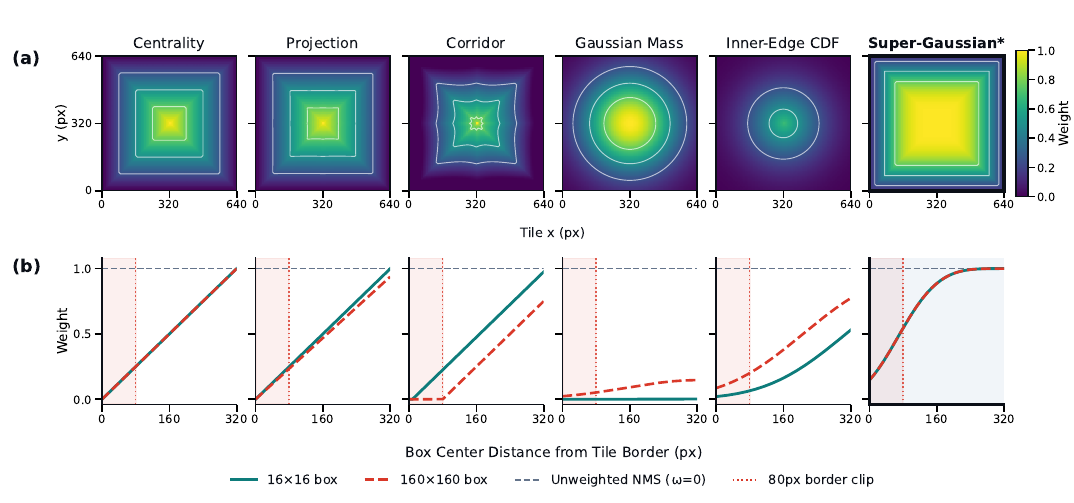}
    \caption{\textbf{2D spatial reliability fields and 1D border-to-center decay curves across all six GNMS kernels.} \textbf{(a)} 2D spatial weight fields over a $640 \times 640$ observation window ($96 \times 96$\,px reference box; iso-weight contours at $0.25, 0.50, 0.75$). Gaussian Mass is self-normalized to its $[0, 0.056]$ color range rather than $[0, 1.0]$ (making its peak appear bright in (a) despite sitting flat near $0.056$ in (b)); Super-Gaussian* (selected kernel, thick border) preserves a broad rectangular interior plateau aligned with crop boundaries. \textbf{(b)} Separate 1D border-to-center decay curves ($0$ to $320$\,px from tile border) for small ($16 \times 16$\,px, teal solid) and boundary-scale ($160 \times 160$\,px, red dashed) boxes relative to unweighted NMS ($\omega = 0$, gray dashed) and the $80$\,px border-clip zone (shaded).}
    \label{fig:gnms_kernels}
\end{figure}

GNMS supports a family of six geometric kernels evaluated in Section~\ref{sec:ablations}: linear Centrality ($q_{\mathrm{cent}} = \max(0, 1 - d/R_{\mathrm{dir}})$), extent-scaled Projection, far-edge Corridor, 2D Gaussian Mass, radial Inner-Edge CDF, and a fourth-order Super-Gaussian decay (closed forms in Appendix~\ref{app:kernels}; fields and 1D profiles in Fig.~\ref{fig:gnms_kernels}). Using our disjoint VisDrone development split, we select Super-Gaussian as the fixed experimental default:
\begin{equation}
\label{eq:sg}
q_{\mathrm{sg}}(b_k, W_k) = \exp\!\left(-\left(\frac{d_{\mathrm{norm}}}{\tau_{\mathrm{sg}}}\right)^4\right), \qquad \tau_{\mathrm{sg}} = 0.85,
\end{equation}
with $q_{\mathrm{sg}} = 1.0$ whenever $d < 10^{-6}$. Normalizing by $R_{\mathrm{dir}}(\theta)$ applies a single scale-free curve across both $640$\,px grid tiles and $320$\,px zoom crops, holding a broad interior plateau ($q_{\mathrm{sg}} \ge 0.887$ for $d_{\mathrm{norm}} \le 0.50$, i.e., the inner $160$\,px half-span of a $640$\,px tile) before dropping toward seams ($0.545$ at $d_{\mathrm{norm}} = 0.75$ or $80$\,px from a $640$\,px border; $0.147$ at the border). Because $q_{\mathrm{sg}}$ in Eq.~\eqref{eq:sg} acts as a center-position prior rather than modeling full box extent or calibrated truncation probability, large-object integrity is protected jointly by Stage~4 border filtering and Stage~5b Base Trust. As Table~\ref{tab:ablation_kernels} later shows, extent-aware Corridor and Projection kernels score higher on foreground-heavy scenes when Stage~4 is off.

\paragraph{Stage~5b: Full-Frame Scale Anchoring (Base Trust) and NMS.}
Full-image and cropped views capture opposite ends of the scale spectrum well: large foreground objects appear intact without seams in Stage~1 discovery, while small targets are resolved far more clearly inside Stage~2--3 crops. \yolf{} encodes this asymmetry through \emph{Base Trust}. For each eligible discovery candidate ($t_k = \mathrm{disc}$), let $q_{\mathrm{base}} = q_{\mathrm{sg}}(b_k, W_{\mathrm{full}})$. Its weight $g_k$ is assigned using scale cutoff $\tau_{\mathrm{trust}} = S / 4 = 160$\,px and attenuation factor $\gamma_{\mathrm{base}} = 0.50$:
\begin{equation}
\label{eq:basetrust}
g_k = \begin{cases}
1.0 & \text{if } \max(w_k, h_k) > \tau_{\mathrm{trust}}, \\
\gamma_{\mathrm{base}} \cdot q_{\mathrm{base}} & \text{if } \max(w_k, h_k) \le \tau_{\mathrm{trust}}.
\end{cases}
\end{equation}
Surviving \texttt{grid} and \texttt{zoom} boxes retain $g_k = q_{\mathrm{sg}}(b_k, W_k)$.

Global reconciliation then ranks candidates using a multiplicative priority score combining detector confidence $s_k$ and clipped geometric reliability $g_k$ with mixing weight $\omega = 0.50$:
\begin{equation}
\label{eq:rank}
\mathrm{rank}(b_k) = s_k \cdot \Big[(1 - \omega) + \omega \cdot \mathrm{clip}(g_k,\, 0,\, 1)\Big].
\end{equation}
Conditional on confidence $s_k$, Eqs.~\eqref{eq:basetrust}--\eqref{eq:rank} separate view roles cleanly: intact large discovery anchors retain full weight ($1.000\,s_k$) and outrank near-border crop fragments of comparable score (spanning $0.574\,s_k$ at the border up to $0.944\,s_k$ at $d_{\mathrm{norm}} = 0.50$, so a border-edge fragment $A$ beats a centered intact anchor $B$ under NMS only when $s_A / s_B > 1 / 0.574 \approx 1.74$), whereas small discovery boxes are discounted to $[0.537\,s_k,\, 0.750\,s_k]$ so well-centered crop detections ($> 0.944\,s_k$ for $d_{\mathrm{norm}} \le 0.50$) win without stopping a strong global detection from beating a weak crop candidate. Candidates within each class are sorted descending by $\mathrm{rank}(b_k)$ and suppressed greedily at $\mathrm{IoU} > \tau_{\mathrm{nms}} = 0.40$, followed by the confidence gate $s_k \ge \tau_{\mathrm{eval}}$ (tie-breaking details appear in Appendix~\ref{app:protocol}). Because $\mathrm{rank}(b_k)$ governs suppression priority only and leaves $s_k$ untouched, no detection is dropped unless an overlapping higher-ranked box replaces it. Post-NMS containment suppression stays disabled by default to avoid deleting valid nested crowd targets.

\paragraph{Defaults, Properties, and Complexity.}
Spatial scales tie directly to the detector input size $S = 640$ ($S_z = S/2 = 320$\,px, $\tau_{\mathrm{zoom}} = \tau_{\mathrm{trust}} = S/4 = 160$\,px), while remaining scalar constants ($\tau_{\mathrm{sg}}$, $\gamma_{\mathrm{base}}$, $\omega$, $\tau_{\mathrm{nms}}$, $\rho$, and zoom gates) were fixed once on the disjoint $500$-image VisDrone-dev split and held unchanged across all benchmarks and architectures (Table~\ref{tab:app_hparams}). Practitioners deploying under strong domain shifts can adjust both the kernel and thresholds as needed. By construction, $q_{\mathrm{sg}}$ decreases monotonically along every center-to-border ray with zero gradient at the center, stays invariant to crop aspect ratio via dimensionless $d_{\mathrm{norm}}$, and never inflates confidence ($\mathrm{clip}(g_k, 0, 1) \in [0, 1]$), recovering standard confidence-ranked greedy NMS at $\omega = 0$. Evaluating $q_{\mathrm{sg}}$ is $O(1)$ per box, and reconciliation retains the standard $O(N \log N)$ sort and $O(N^2)$ worst-case IoU cost of greedy NMS, which is negligible next to batched detector passes. Algorithm~\ref{alg:yolf} summarizes the full inference loop.

\begin{algorithm}[htbp]
\caption{\yolf{} inference under a frozen decoded-box contract}
\label{alg:yolf}
\begin{algorithmic}[1]
\Require Image $I$ ($H \times W$); frozen detector $\mathcal{D}$ (input $S = 640$); policy $P \in \{\text{\yolf{}}, \text{\yolf{}-A}, \text{\yolf{}-S}\}$; overlap $\rho = 0.20$; zoom size $S_z = 320$; budget $K = 8$; trust scale $\tau_{\mathrm{trust}} = 160$; GNMS weight $\omega = 0.50$; global NMS IoU $\tau_{\mathrm{nms}} = 0.40$; eval conf $\tau_{\mathrm{eval}} = 0.01$
\Ensure Reconciled global detections $\mathcal{B}_{\mathrm{out}}$
\State $\mathcal{C} \gets \emptyset$ \Comment{tagged global candidate pool}
\If{$P \neq \text{\yolf{}-S}$} \Comment{Stage~1: Global discovery}
    \State $\mathcal{B}_{\mathrm{disc}} \gets \mathcal{D}(\mathrm{letterbox}(I, S);\; \mathrm{conf}=\min(\tau_{\mathrm{eval}}, 0.05),\; \mathrm{iou}=0.25)$
    \State Project $\mathcal{B}_{\mathrm{disc}}$ to global coords with $W_{\mathrm{full}} = (0, 0, W, H)$, type $=\mathrm{disc}$
    \State Extract uncertain seeds $\mathcal{U} = \{b \in \mathcal{B}_{\mathrm{disc}} \mid s < 0.50 \text{ and } \max(w, h) \le 64\}$
    \State Add $\{b \in \mathcal{B}_{\mathrm{disc}} \mid s \ge \tau_{\mathrm{eval}}\}$ to $\mathcal{C}$
\EndIf
\If{$P = \text{\yolf{}}$} \Comment{Stages~2--3: Allocation}
    \State $\mathcal{W}_{\mathrm{grid}} \gets \mathrm{BoundaryShiftedGrid}(W, H, S, \rho)$
    \State $\mathcal{W}_{\mathrm{zoom}} \gets \mathrm{GreedyMaxCoverageZoom}(\mathcal{U}, W, H, S_z, K, m_{\min}=2)$
    \State $\mathcal{W}_{\mathrm{all}} \gets \mathcal{W}_{\mathrm{grid}} \cup \mathcal{W}_{\mathrm{zoom}}$
\ElsIf{$P = \text{\yolf{}-A}$}
    \State $\mathcal{W}_{\mathrm{zoom}} \gets \mathrm{GreedyMaxCoverageZoom}(\mathcal{U}, W, H, S_z, K, m_{\min}=2)$
    \State $\mathcal{W}_{\mathrm{grid}} \gets \mathrm{ResidualBoundaryShiftedGrid}(W, H, S, \rho, \mathbf{M}_{\mathrm{cov}}(\mathcal{W}_{\mathrm{zoom}}))$
    \State $\mathcal{W}_{\mathrm{all}} \gets \mathcal{W}_{\mathrm{zoom}} \cup \mathcal{W}_{\mathrm{grid}}$
\Else \Comment{$P = \text{\yolf{}-S}$ (discovery-free)}
    \State $\mathcal{W}_{\mathrm{grid}} \gets \mathrm{StaticEdgeClippedGrid}(W, H, S, \rho=0.0)$
    \State $\mathcal{B}_{\mathrm{grid}} \gets \mathcal{D}(\mathcal{W}_{\mathrm{grid}};\; \mathrm{conf}=\tau_{\mathrm{eval}},\; \mathrm{iou}=0.65)$; project to global coords and add to $\mathcal{C}$
    \State Partition $\{b \in \mathcal{B}_{\mathrm{grid}} \mid s \ge 0.05\}$ via tile $r_{\mathrm{eff}}$ routing and pack peripheral boxes into $\mathcal{W}_{\mathrm{zoom}}$ ($K \le 6$, $m_{\min}=1$)
    \State $\mathcal{W}_{\mathrm{all}} \gets \mathcal{W}_{\mathrm{zoom}}$ \Comment{only zoom crops remain to decode}
\EndIf
\State Evaluate $\mathcal{D}$ in batched passes over $\mathcal{W}_{\mathrm{all}}$ ($\mathrm{conf}=\tau_{\mathrm{eval}}, \mathrm{iou}=0.65$); map to global coords
\Statex \textbf{Stage~4:} Interior-seam \& zoom scale filtering
\State Discard \texttt{zoom} boxes with $\max(w, h) > 160$ or $\mathbb{I}_{\mathrm{inner}}(b, W_k, \delta=2) = \mathrm{True}$
\If{$P \neq \text{\yolf{}-S}$}
    \State Discard \texttt{grid} boxes with $\mathbb{I}_{\mathrm{inner}}(b, W_k, \delta=2) = \mathrm{True}$
\EndIf
\State Add surviving crop boxes from $\mathcal{W}_{\mathrm{all}}$ to $\mathcal{C}$
\Statex \textbf{Stage~5:} Continuous GNMS + Base Trust global reconciliation
\For{each $(b_k, s_k, y_k, W_k, t_k) \in \mathcal{C}$}
    \State $q_k \gets q_{\mathrm{cent}}(b_k, W_k)$ \textbf{if} $P = \text{\yolf{}-S}$ \textbf{else} $q_{\mathrm{sg}}(b_k, W_k)$
    \If{$t_k = \mathrm{disc}$}
        \State $g_k \gets 1.0$ \textbf{if} $\max(w_k, h_k) > \tau_{\mathrm{trust}}$ \textbf{else} $0.50 \cdot q_k$
    \Else
        \State $g_k \gets q_k$
    \EndIf
    \State $\mathrm{rank}_k \gets s_k \cdot ((1 - \omega) + \omega \cdot \mathrm{clip}(g_k, 0, 1))$
\EndFor
\State $\mathcal{B}_{\mathrm{out}} \gets \mathrm{ClassWiseGreedyNMS}(\mathcal{C}, \mathrm{key}=\mathrm{rank}_k, \mathrm{iou\_thresh}=\tau_{\mathrm{nms}})$
\State \Return $\{b \in \mathcal{B}_{\mathrm{out}} \mid s \ge \tau_{\mathrm{eval}}\}$
\end{algorithmic}
\end{algorithm}

\subsection{Configurable Operating-Point Variants}
\label{sec:variants}

Decoupling spatial allocation from global suppression exposes three accuracy and compute profiles under the same decoded-box contract (Fig.~\ref{fig:arch}b and Table~\ref{tab:variants}).
\begin{itemize}
    \item \textbf{\yolf{} (Balanced Default):} Runs global discovery, full boundary-shifted coverage tiling ($\rho = 0.20$), and uncertainty-guided zoom ($K \le 8, m_{\min} = 2$), reconciled via Stage~4 filtering, Super-Gaussian GNMS, and Base Trust.
    \item \textbf{\yolf{}-A (Adaptive Residual):} Plans $320$\,px zoom crops right after global discovery and initializes a dense binary mask $\mathbf{M}_{\mathrm{cov}} \in \{0, 1\}^{H \times W}$ over all placed zoom windows. Any boundary-shifted grid cell $W_g$ (edge-clamped with $\lfloor\cdot\rfloor/\lceil\cdot\rceil$ bounds) whose pixels are already $100\%$ covered ($\mathbf{M}_{\mathrm{cov}}|_{W_g} \equiv 1$) is skipped; otherwise $W_g$ runs and updates $\mathbf{M}_{\mathrm{cov}}$. Reconciliation matches \yolf{}.
    \item \textbf{\yolf{}-S (Static-First Lightweight):} Drops global discovery for lower latency and memory. It runs a non-overlapping $640$\,px edge-clipped static grid ($\rho = 0.0$, detector default cap $D_{\max} = 300$) first, then applies a per-tile density and scale Effective Radius routing rule (Appendix~\ref{app:yolfs}) to retain centered detections directly while packing peripheral boxes ($s_k \ge 0.05$) into up to $K \le 6$ zoom crops via greedy max-coverage placement ($320$\,px, $m_{\min} = 1$, without the $64$\,px size gate or single-tile cap). Static grid detections skip Stage~4 border deletion so non-zoomed borders do not lose targets, and reconciliation uses zoom filtering plus linear centrality GNMS ($q_{\mathrm{cent}}$) without Base Trust.
\end{itemize}

\begin{table}[t]
\centering
\caption{\textbf{Scheduling and reconciliation configurations across \yolf{} operating profiles.}}
\label{tab:variants}
\resizebox{\textwidth}{!}{%
\begin{tabular}{@{}lclll>{\raggedright\arraybackslash}p{4.6cm}@{}}
\toprule
Variant & Discovery Pass & Tile \& Zoom Schedule & Grid Span / Placement & Zoom Budget ($320$\,px) & Global Reconciliation \\
\midrule
\textbf{\yolf{}} & Yes & Discovery $\rightarrow$ Coverage $\rightarrow$ Zoom & $\rho = 0.20$ / Boundary-shifted & $K \le 8$ ($m_{\min} = 2$) & Stage~4 + Super-Gaussian GNMS + Base Trust \\
\textbf{\yolf{}-A} & Yes & Discovery $\rightarrow$ Zoom $\rightarrow$ Residual ($\mathbf{M}_{\mathrm{cov}}$) & $\rho = 0.20$ / Boundary-shifted (res.) & $K \le 8$ ($m_{\min} = 2$) & Stage~4 + Super-Gaussian GNMS + Base Trust \\
\textbf{\yolf{}-S} & No & Static Grid $\rightarrow$ Effective Radius Route $\rightarrow$ Zoom & $\rho = 0.00$ / Edge-clipped & $K \le 6$ ($m_{\min} = 1$, periph.) & Zoom filter + Centrality GNMS (no Base Trust) \\
\bottomrule
\end{tabular}}
\end{table}

\subsection{Seam-Fragmentation Diagnostics}
\label{sec:diagnostics}

Aggregate COCO AP blends missed small objects, localization jitter, and surviving tile fragments into a single number. To evaluate cross-view geometric failures directly alongside TIDE error attribution~\cite{bolya2020tide}, we define two offline evaluation diagnostics (never used during inference).

\paragraph{Fragment Survival Rate (FSR).}
For each image and class, final detections are sorted descending by confidence and matched one-to-one against same-class ground truths $\mathcal{G}$ at $\mathrm{IoU} \ge 0.50$, yielding true positives $\mathcal{T}$ and unmatched false positives $\mathcal{F}$. Let $\mathcal{R} = \mathcal{G} \cup \mathcal{T}$ be the intact reference pool and $\mathcal{F}_{\ge 0.25} = \{p \in \mathcal{F} \mid s_p \ge 0.25\}$ be high-confidence false positives. We flag $p \in \mathcal{F}_{\ge 0.25}$ as a geometric fragment whenever there exists $r \in \mathcal{R}$ satisfying high directed containment and low symmetric overlap:
\begin{equation}
\label{eq:frag_cond}
\mathrm{IoS}(p, r) = \frac{\mathrm{area}(p \cap r)}{\mathrm{area}(p)} \ge 0.70 \qquad \text{and} \qquad \mathrm{IoU}(p, r) < 0.50.
\end{equation}
Algebraically, $\mathrm{IoS} \ge 0.70 \land \mathrm{IoU} < 0.50$ guarantees $\mathrm{area}(p) < \mathrm{area}(r)$ (otherwise $\mathrm{IoU} \ge 0.70 / 1.30 > 0.538$), so directed containment equals intersection-over-smaller on every flagged box. FSR measures the share of high-confidence false positives meeting Eq.~\eqref{eq:frag_cond} (raw numerator/denominator counts appear in Appendix~\ref{app:c}):
\begin{equation}
\mathrm{FSR} = \frac{\left|\{p \in \mathcal{F}_{\ge 0.25} \mid \exists\, r \in \mathcal{R}:\; \mathrm{IoS}(p, r) \ge 0.70 \land \mathrm{IoU}(p, r) < 0.50\}\right|}{\max(|\mathcal{F}_{\ge 0.25}|,\, 1)}.
\end{equation}

\paragraph{Seam-Distance Confidence Profile.}
To check whether detectors remain locally confident near artificial borders (Fig.~\ref{fig:teaser}b, computed on \texttt{grid} boxes with $s \ge 0.25$), each pre-fusion crop detection $p$ inside window $W = (w_{x1}, w_{y1}, w_{x2}, w_{y2})$ with local center $(b_{cx}, b_{cy})$ receives its nearest window-edge distance:
\begin{equation}
d_{\mathrm{edge}}(p, W) = \max\!\big(0,\; \min(b_{cx},\, b_{cy},\, w_W - b_{cx},\, h_W - b_{cy})\big).
\end{equation}
We bin candidates ($s_p \ge 0.25$) into six half-open intervals ($[0,16)$, $[16,32)$, $[32,64)$, $[64,128)$, $[128,256)$, and $[256, \infty)$\,px) and stratify them against same-class ground truths into \emph{intact boxes} ($\max_{g \in \mathcal{G}} \mathrm{IoU}(p, g) \ge 0.50$) and \emph{fragment boxes} ($\max_{g \in \mathcal{G}} \mathrm{IoU}(p, g) < 0.50$ while $\exists\, g \in \mathcal{G}$ with $\mathrm{IoS}(p, g) \ge 0.70$).

\FloatBarrier

\section{Experiments}
\label{sec:experiments}

Our experimental evaluation examines four questions: (1) How does \yolf{} perform across diverse imaging domains and resolution and compute regimes relative to single-pass scaling, external slicers, and dense fusion (Section~\ref{sec:showdown})? (2) On identical frozen \sahi{} proposals, how much gain comes solely from global reconciliation rather than extra crops, and what does each step contribute (Section~\ref{sec:fusion_eval})? (3) Does our decoded-box interface generalize across five detector architectures, domain-trained aerial weights, and standard-scale COCO imagery (Section~\ref{sec:transfer})? (4) How do the six GNMS kernels and targeted zoom budget behave without validation leakage (Section~\ref{sec:ablations})?

\subsection{Experimental Setup and Protocol}
\label{sec:setup}

\paragraph{Benchmarks and Disjoint Development Split.}
We evaluate across five canonical full-split benchmarks spanning distinct imaging domains and object scales: aerial scenes (VisDrone2019-DET val~\cite{zhu2021visdrone}, $548$ images, $35{,}207$ COCO-mapped boxes; plus VisDrone-testdev, $1{,}610$ images, for domain-trained transfer), tiny aerial targets (AI-TOD v2 val~\cite{xu2022aitodv2}, $2{,}804$ images, $800 \times 800$), thermal driving (Teledyne FLIR ADAS v2 val~\cite{flir2019}, $1{,}144$ images, $640 \times 512$), urban driving (KITTI~\cite{geiger2012kitti}, $7{,}481$ labeled frames, $\sim 1242 \times 375$), and dense pedestrian video (MOT17Det~\cite{dendorfer2021motchallenge}, $5{,}316$ frames, mostly $1920 \times 1080$). We also run a standard-resolution control on COCO val2017~\cite{lin2014coco} ($5{,}000$ images). The default GNMS kernel and the parameters not tied to detector resolution were selected once on a disjoint $500$-image VisDrone-dev split sampled from VisDrone2019-DET-train (seed $2026$) and kept fixed thereafter.

\paragraph{Fixed-Default Protocol and Statistical Testing.}
Unless noted otherwise, every method runs in FP32 under identical frozen COCO-pretrained YOLOv8x~\cite{ultralytics2023yolov8} weights (\texttt{yolov8x.pt}), preprocessing, evaluation confidence ($\tau_{\mathrm{eval}} = 0.01$), per-tile local NMS ($0.65$), and $0.20$ tile overlap. Both \yolf{} and every baseline (\sahi{}-NMS, \scahi{}, Ultralytics-Tile, UC, GOIS) execute on their standard fixed configurations with zero per-benchmark or per-detector tuning. Here, \texttt{UC} follows DAHI's Uniform Cropping~\cite{suarez2026dahi} ($2 \times 2$ zero-overlap grid plus full-image pass, fixed at $5.00$ passes/image with $\mathrm{IoU} = 0.50$ NMS), while \texttt{Ultralytics-Tile} implements Ultralytics' interior-edge cut-filtering workflow~\cite{ultralytics2023yolov8} ($640 \times 640$ overlapping tiles at $0.20$ overlap without a global pass, discarding detections within $2$\,px of an interior tile border whenever an unclipped interior same-class box covers $>50\%$ of their area, followed by $\mathrm{IoU} = 0.50$ NMS); in Section~\ref{sec:fusion_eval}, \texttt{Ultralytics-Cut} applies that exact interior-cut rule on the shared frozen \sahi{} candidate pool (which includes the full-image pass). We verify \sahi{} and \scahi{} against official implementations and exclude closed-code methods lacking public end-to-end code (ASAHI, DAHI, ROI-Gated \sahi{}, CAMS-AI) from end-to-end Table~\ref{tab:main_acc}, while re-implementing DAHI's post-decode CMA-NMS rule verbatim on identical box sets in Table~\ref{tab:fusion_ctrl} (Appendix~\ref{app:protocol}). Because dense aerial and crowd frames regularly exceed $100$ objects per image, COCO-style evaluations adopt $\mathrm{maxDets} = 500$ uniformly; domain-trained VisDrone runs also report official ignore-region VisDrone AP, and COCO val2017 reports both $\mathrm{AP}@500$ and official COCO $\mathrm{AP}@100$ (Table~\ref{tab:sota_coco}). We compute $1{,}000$-draw paired bootstrap $95\%$ confidence intervals on $\Delta\mathrm{AP} = \mathrm{AP}_{\mathrm{YOLF}} - \mathrm{AP}_{\mathrm{baseline}}$ alongside $P(\Delta > 0)$ (image-level on independent frames and sequence-clustered across the $7$ sequences of MOT17Det). End-to-end latency ($\mathrm{mean} \pm \mathrm{std}$, P95) and peak allocated VRAM (Appendix~\ref{app:protocol}) are timed on an isolated Tesla T4 over a fixed $200$-image subset ($10$ warmup images, $3$ timed repeats, CUDA-synchronized). Because \sahi{}'s default NMS ($\mathrm{IoU}=0.50$) is bit-identical to explicit \sahi{}-NMS in our harness, we show one \sahi{}-NMS row in Tables~\ref{tab:main_acc}, \ref{tab:main_eff}, \ref{tab:arch_gen}, \ref{tab:sota_visdrone}, and~\ref{tab:sota_coco}, and test \sahi{}-GreedyNMM directly in Table~\ref{tab:fusion_ctrl}.

\subsection{Multi-Domain Evaluation and Scale and Compute Regimes}
\label{sec:showdown}

\begin{figure}[t]
    \centering
    \includegraphics[width=\textwidth]{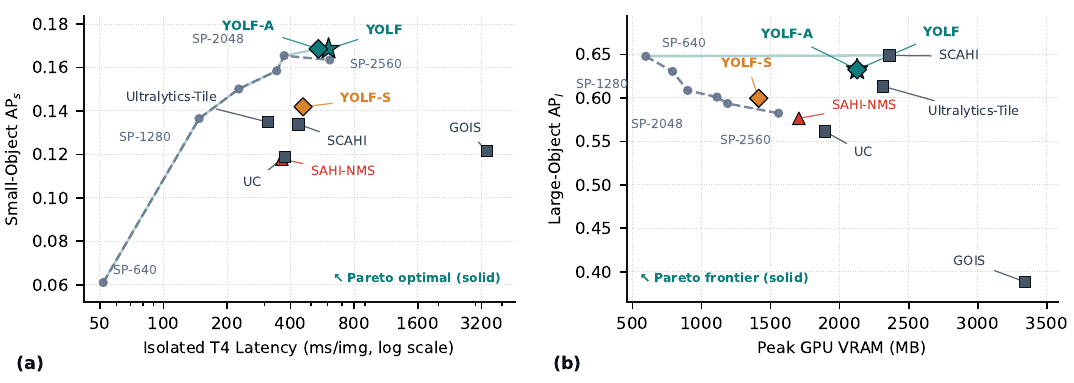}
    \caption{\textbf{VisDrone-val accuracy versus latency and large-object accuracy versus VRAM (frozen YOLOv8x).} \textbf{(a)} Small-object $\ap{s}$ vs.\ isolated T4 latency (log scale): \yolf{} and \yolf{}-A extend the upper-left Pareto frontier above single-pass scaling (dashed trajectory), uniform slicers (\sahi{}-NMS, Ultralytics-Tile), and dense \scahi{}, while \yolf{}-A cuts latency at identical accuracy. \textbf{(b)} Large-object $\ap{l}$ vs.\ peak GPU VRAM: high-resolution single-pass scaling collapses $\ap{l}$ from $64.78$ (SP-640) to $58.24$ (SP-2560), whereas \yolf{} maintains $63.26\,\ap{l}$ via full-frame Base Trust anchoring (SP-1280/1536/2560 points use standalone post-load reset counters; see Table~\ref{tab:main_eff}).}
    \label{fig:pareto}
\end{figure}

Tables~\ref{tab:main_acc} and~\ref{tab:main_eff} summarize accuracy, latency, and peak VRAM across all five benchmarks under frozen YOLOv8x weights against single-pass scaling (SP-640 to SP-2560), post-decode slicers, and native dense \scahi{}, while Fig.~\ref{fig:pareto} plots VisDrone accuracy against latency and large-object accuracy against VRAM.

\begin{table}[t]
\centering
\renewcommand{\thetable}{3a}
\caption{\textbf{Five-domain accuracy comparison under frozen YOLOv8x ($\mathrm{AP}@500 / \ap{s} / \ap{l}$ in \%).} \emph{Best tiled/dense-fusion score per metric column in \textbf{bold}; best single-pass scaling score underlined where it exceeds all tiled methods. AI-TOD v2 has $\ap{l} = 0.0$ by dataset scale. Full 6-resolution sweeps appear in Table~\ref{tab:app_sweep}.}}
\label{tab:main_acc}
\scriptsize
\setlength{\tabcolsep}{3.5pt}
\begin{tabular}{@{}llllll@{}}
\toprule
Method & VisDrone-val (548) & FLIR Thermal (1,144) & AI-TOD v2 (2,804) & KITTI (7,481) & MOT17Det (5,316) \\
 & $\mathrm{AP} / \ap{s} / \ap{l}$ & $\mathrm{AP} / \ap{s} / \ap{l}$ & $\mathrm{AP} / \ap{s}$ & $\mathrm{AP} / \ap{s} / \ap{l}$ & $\mathrm{AP} / \ap{s} / \ap{l}$ \\
\midrule
\multicolumn{6}{@{}l}{\textbf{Single-Pass Scaling}} \\
SP-640 & 16.08 / 6.10 / 64.78 & 25.10 / 12.36 / \underline{56.60} & 1.53 / 1.75 & 27.76 / 15.43 / 38.15 & 32.05 / 4.29 / 47.50 \\
SP-1280 & 23.94 / 13.65 / 63.04 & \underline{26.86} / \underline{15.87} / 55.02 & 2.73 / 2.84 & 30.31 / 16.82 / 38.97 & 35.21 / \underline{8.31} / 50.06 \\
SP-1536 & 25.06 / 15.01 / 60.86 & 25.66 / 15.37 / 50.46 & 2.88 / 2.88 & 29.81 / 16.35 / 38.54 & \underline{35.73} / 7.53 / \underline{50.39} \\
SP-2048 & 25.32 / 16.54 / 59.35 & 21.92 / 13.81 / 48.10 & 3.28 / \underline{3.07} & 29.40 / 15.89 / 37.81 & 35.16 / 6.75 / 49.67 \\
SP-2560$^\dagger$ & 24.76 / 16.35 / 58.24 & 17.71 / 12.30 / 30.27 & \underline{3.40} / 2.89 & 28.53 / 15.58 / 36.26 & 33.87 / 5.86 / 47.54 \\
\midrule
\multicolumn{6}{@{}l}{\textbf{External Slicers \& Dense Fusion}} \\
GOIS & 18.43 / 12.15 / 38.85 & 22.83 / 14.13 / 41.16 & 2.55 / \textbf{2.78} & 16.89 / 12.88 / 19.99 & 9.22 / 2.47 / 11.72 \\
UC & 21.03 / 11.89 / 56.15 & 19.83 / 12.29 / 42.09 & 2.26 / 2.63 & 17.62 / 5.33 / 28.04 & 15.76 / 2.35 / 21.77 \\
\sahi{}-NMS & 21.64 / 11.78 / 57.65 & 24.66 / 12.29 / \textbf{54.00} & 1.86 / 2.04 & 27.93 / 14.20 / 35.91 & 22.10 / 4.74 / 29.52 \\
Ultralytics-Tile & 23.78 / 13.49 / 61.34 & 24.74 / 12.40 / 53.92 & 2.00 / 2.21 & 29.20 / 15.89 / 37.17 & 24.60 / 6.90 / 30.46 \\
\scahi{} \emph{(dense)} & 22.95 / 13.39 / \textbf{64.88} & 25.25 / 12.13 / 52.29 & 1.98 / 2.19 & 29.17 / 17.79 / 37.76 & 31.82 / \textbf{7.54} / 44.39 \\
\midrule
\multicolumn{6}{@{}l}{\textbf{\yolf{} Family}} \\
\yolf{}-S & 23.81 / 14.19 / 59.96 & 25.35 / 13.67 / 52.04 & 2.38 / 2.62 & 29.19 / 16.90 / 37.17 & 18.82 / 5.26 / 22.55 \\
\yolf{}-A & \textbf{26.00} / \textbf{16.85} / 63.26 & \textbf{26.32} / \textbf{15.09} / 53.74 & \textbf{2.56} / 2.75 & \textbf{30.38} / \textbf{18.23} / \textbf{39.12} & \textbf{33.76} / 7.22 / \textbf{47.86} \\
\textbf{\yolf{}} & \textbf{26.00} / \textbf{16.85} / 63.26 & \textbf{26.32} / 15.08 / 53.74 & 2.55 / 2.74 & \textbf{30.38} / \textbf{18.23} / \textbf{39.12} & \textbf{33.76} / 7.22 / \textbf{47.86} \\
\bottomrule
\end{tabular}
\end{table}

\begin{table}[t]
\centering
\renewcommand{\thetable}{3b}
\caption{\textbf{Isolated Tesla T4 efficiency across all five domains (mean latency in ms/img / peak GPU VRAM in MB; 200-image isolated subset for all frameworks, full-split T4 sweep for SP-1280/1536/2560$^\dagger$).} \emph{SP-640 and all tiled frameworks are measured inside the shared multi-framework 200-image timing harness (which includes shared workspace allocation; standalone SP-640 peak allocated memory is $597.1$\,MB, Table~\ref{tab:app_sweep}), whereas SP-1280/1536/2560$^\dagger$ report standalone full-split sweep memory after post-load counter reset, explaining why SP-1280 ($791$\,MB) reads lower than SP-640 ($1391$\,MB). Complete $\mathrm{mean} \pm \mathrm{std}$ and P95 latency tables appear in Table~\ref{tab:app_timing}; mean patches/img appear in Table~\ref{tab:app_patches}.}}
\label{tab:main_eff}
\scriptsize
\setlength{\tabcolsep}{4.5pt}
\begin{tabular}{@{}lrrrrr@{}}
\toprule
Method & VisDrone-val (ms / MB) & FLIR Thermal (ms / MB) & AI-TOD v2 (ms / MB) & KITTI (ms / MB) & MOT17Det (ms / MB) \\
\midrule
SP-640 & 50.7 / 1391 & 59.6 / 1415 & 140.4 / 1439 & 47.0 / 1363 & 58.8 / 1391 \\
SP-1280 / SP-1536$^\dagger$ & 147.6 / 791 (1280) & 203.6 / 977 (1280) & 523.2 / 1085 (1280) & 123.1 / 710 (1280) & 428.1 / 1023 (1536) \\
SP-2560 & 613.4 / 1558 & 794.6 / 2307 & 2075.3 / 2358 & 398.8 / 1226 & 1158.8 / 1900 \\
Ultralytics-Tile & 311.8 / 2313 & 60.8 / 1415 & 526.5 / 1781 & 158.5 / 1527 & 767.0 / 2237 \\
\sahi{}-NMS & 363.6 / 1705 & 71.6 / 1682 & 687.4 / 1705 & 227.2 / 1658 & 829.5 / 1705 \\
UC & 375.3 / 1894 & 343.4 / 1894 & 649.5 / 1896 & 414.5 / 1894 & 424.4 / 1894 \\
\scahi{} \emph{(dense)} & 435.1 / 2362 & 132.2 / 1427 & 678.0 / 1845 & 225.8 / 1555 & 969.3 / 2362 \\
GOIS & 3396.7 / 3340 & 811.6 / 2920 & 1443.5 / 3593 & 1354.7 / 2919 & 6112.6 / 3340 \\
\yolf{}-S & 458.1 / 1415 & 107.7 / 757 & 368.2 / 986 & 190.9 / 871 & 1033.0 / 1448 \\
\yolf{}-A & 541.6 / 2127 & 218.9 / 986 & 503.0 / 1442 & 358.5 / 1224 & 807.4 / 1669 \\
\textbf{\yolf{}} & 604.6 / 2127 & 219.5 / 987 & 674.8 / 1696 & 361.5 / 1223 & 773.3 / 1669 \\
\bottomrule
\end{tabular}
\end{table}

\setcounter{table}{3}

\paragraph{Five-Domain Accuracy Under Fixed Inputs.}
Under fixed $640$\,px detector inputs (Table~\ref{tab:main_acc}), \yolf{}-A ranks first on every benchmark and \yolf{} ranks first on four while matching GOIS on AI-TOD v2. On VisDrone-val, \yolf{} reaches $26.00$ AP ($16.85\,\ap{s}$, $63.26\,\ap{l}$), exceeding SP-640 by $+9.92$ AP ($95\%$ CI $[+9.20, +10.73]$), \sahi{}-NMS by $+4.36$ AP ($[+3.72, +5.04]$, with $+5.07\,\ap{s}$ and $+5.61\,\ap{l}$), Ultralytics-Tile by $+2.22$ AP ($[+1.61, +2.87]$), and dense \scahi{} by $+3.05$ AP ($[+2.59, +3.55]$). The same pattern holds on FLIR Thermal ($26.32$ AP; $+1.66$ over \sahi{}-NMS $[+1.17, +2.24]$, $+1.07$ over \scahi{} $[+0.22, +1.80]$) and KITTI ($30.38$ AP; $+2.45$ over \sahi{}-NMS $[+2.08, +2.77]$, $+1.21$ over \scahi{} $[+0.85, +1.54]$, $+1.18$ over Ultralytics-Tile $[+0.80, +1.57]$). On tiny $800 \times 800$ AI-TOD v2 frames, frozen COCO YOLOv8x reaches just $11.47\%$ candidate-pool recall (Table~\ref{tab:app_oracle}), so absolute AP ($\sim 2.55$) reflects a detector recall ceiling; comparatively, \yolf{} still leads \sahi{}-NMS ($+0.69$, $[+0.41, +1.31]$), \scahi{} ($+0.57$, $[+0.33, +1.19]$), and UC ($+0.29$, $[+0.03, +0.67]$), while matching GOIS ($[-0.41, +0.26]$) at less than half the latency and VRAM ($674.8$ vs.\ $1443.5$\,ms; $1696$ vs.\ $3593$\,MB).

The widest margin appears on MOT17Det, where foreground pedestrians cross tile borders continuously. Every conventional slicer falls well behind single-pass SP-640 ($32.05$ AP): \sahi{}-NMS drops $-9.95$ AP to $22.10$, Ultralytics-Tile drops to $24.60$, and dense \scahi{} reaches $31.82$. \yolf{} is the only tiled framework to beat SP-640 ($33.76$ AP, $+1.71$ AP, sequence-clustered CI $[+0.28, +3.30]$, $P(\Delta > 0) = 0.989$). It outperforms \sahi{}-NMS by $+11.66$ AP ($[+4.71, +21.61]$, $P = 1.000$), Ultralytics-Tile by $+9.16$ AP ($[+1.32, +21.38]$, $P = 0.991$), and \scahi{} by $+1.94$ AP ($[-0.42, +5.71]$, $P = 0.926$) with lower latency ($773.3$\,ms vs.\ $829.5$\,ms and $969.3$\,ms) and lower VRAM; the wide intervals reflect resampling across just seven video sequences, so we report both CIs and $P(\Delta > 0)$.

\paragraph{Operating Regimes, Variants, and Adaptive Budget Control.}
Comparing against dynamic single-pass scaling (Fig.~\ref{fig:pareto} and Table~\ref{tab:app_sweep}) shows clearly where tiling helps and where scaling a single pass stays preferable. On mixed-scale VisDrone-val, raising single-pass resolution drops $\ap{l}$ by $-6.54$ points from SP-640 to SP-2560 and peaks at $25.32$ AP (SP-2048), leaving \yolf{} $+0.68$ AP ahead while holding $\ap{l}$ within $1.52$ points of SP-640; \yolf{} also edges out every single-pass scale on KITTI ($30.38$ vs.\ $30.31$). By contrast, where dynamic input shapes are supported, SP-1280 leads on compact FLIR Thermal ($26.86$ vs.\ $26.32$ AP, before SP-2560 drops $\ap{l}$ from $56.60$ to $30.27$) and AI-TOD v2 ($2.73$ vs.\ $2.55$ AP; SP-2560 reaches $3.40$ at $3.1\times$ \yolf{}'s latency), and SP-1536 leads on predominantly foreground-scale MOT17Det ($35.73$ vs.\ $33.76$ AP at $428.1$ vs.\ $773.3$\,ms).

Across the \yolf{} family, \yolf{}-A matches \yolf{} within $0.01$ AP across every benchmark while skipping redundant Stage~2 residual cells covered by $\mathbf{M}_{\mathrm{cov}}$ to trim isolated T4 latency by $10.4\%$ on VisDrone-val ($541.6$ vs.\ $604.6$\,ms) and $25.5\%$ on AI-TOD v2 ($503.0$ vs.\ $674.8$\,ms; $1442$ vs.\ $1696$\,MB). Discovery-free \yolf{}-S cuts peak VRAM by $23\text{--}42\%$ across VisDrone, FLIR, AI-TOD, and KITTI ($757\text{--}1415$\,MB) and beats \sahi{}-NMS on all four, whereas its collapse on MOT17Det ($18.82$ AP, $22.55\,\ap{l}$) shows why global discovery and Base Trust matter when foreground objects dominate. Default \yolf{} ($K = 8$) costs more wall latency than sequential \sahi{}-NMS on VisDrone-val ($604.6$ vs.\ $363.6$\,ms) and KITTI ($361.5$ vs.\ $227.2$\,ms), trading speed for recall. Even so, its runtime zoom cap $K$ ($0 \le k \le K$, capped at $1 + R \cdot C + K$ passes) gives a direct compute knob (logged for \yolf{} at $K=0$ and $K=8$ in Tables~\ref{tab:app_patches}--\ref{tab:app_zoom_budget}): Stage~2's coverage floor plus discovery uses fewer or equal passes than \sahi{}-NMS across all multi-tile splits ($6.12$ vs.\ $6.19$ on VisDrone-val, scoring $23.46$ vs.\ $21.64$ AP; $5.00$ vs.\ $5.00$ on AI-TOD v2; $3.00$ vs.\ $4.00$ on KITTI; $6.21$ vs.\ $7.90$ on MOT17Det), and $K = 4$ ($9.52$ passes/img) captures $95.3\%$ of full $K = 8$ zoom gains on VisDrone-val ($26.10$ vs.\ $26.23$ AP), while dropping $K = 8 \rightarrow 0$ cuts total passes by $42.1\%$ ($10.56 \rightarrow 6.12$) and unfiltered runtime by $42.2\%$ ($730.4 \rightarrow 422.5$\,ms, Table~\ref{tab:ablation_k}). Stage~3 naturally scales compute with scene density, averaging $4.45$ zoom crops on VisDrone-val ($4.38\%$ $k=0$, $8.39\%$ $K=8$), $1.63$ on KITTI ($8.43\%$ $k=0$), $1.46$ on FLIR ($5.94\%$ $k=0$), $1.30$ on MOT17Det ($26.03\%$ $k=0$, totaling fewer passes and lower latency than \sahi{}-NMS and \scahi{} while beating \sahi{}-NMS by $+11.66$ AP), and $0.73$ on AI-TOD v2 ($66.83\%$ $k=0$, $0.00\%$ $K=8$).

\subsection{Decoupled Fusion Transfer and Seam-Fragmentation Attribution}
\label{sec:fusion_eval}

\begin{figure}[t]
    \centering
    \includegraphics[width=\textwidth]{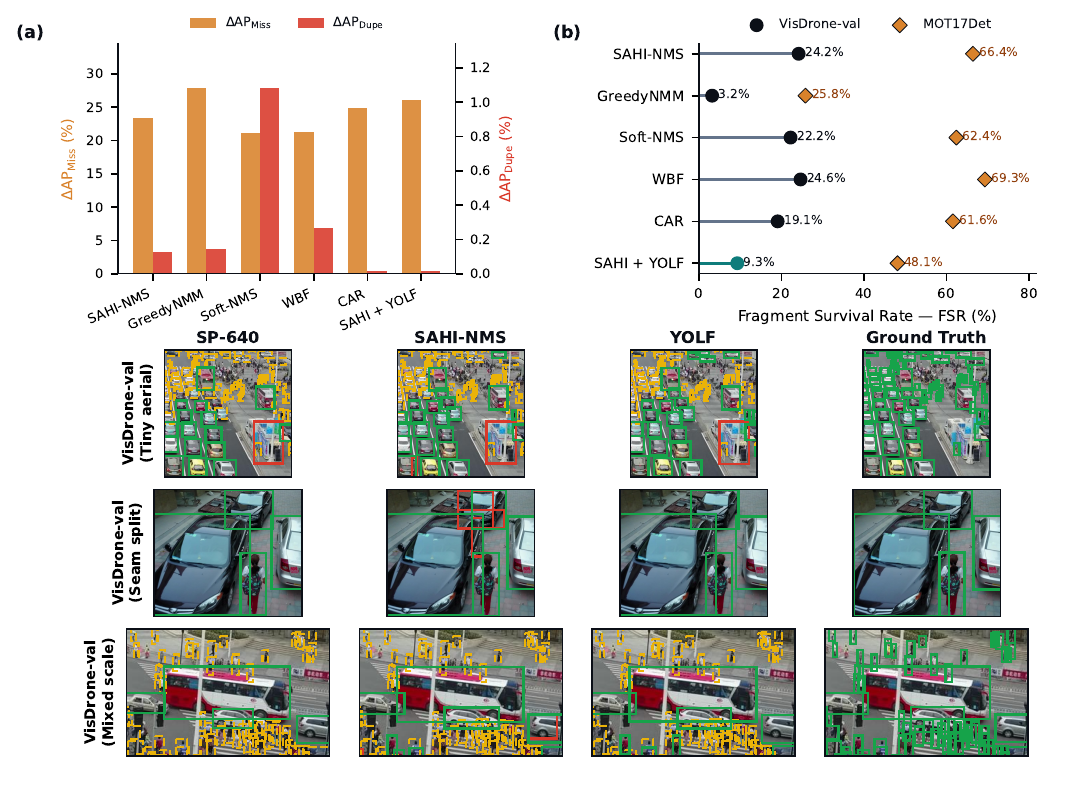}
    \caption{\textbf{Controlled seam diagnostics (identical \sahi{} candidate pool) and qualitative visual comparison.} \textbf{(a)} TIDE miss and duplicate error attribution on VisDrone-val: GreedyNMM cuts duplicates at the expense of $\Delta\mathrm{AP}_{\mathrm{Miss}} = 27.91\%$, Soft-NMS leaves high $\Delta\mathrm{AP}_{\mathrm{Dupe}} = 1.08\%$, whereas \sahi{} + \yolf{} (Full \yolf{} Reconciliation on frozen \sahi{} proposals) minimizes $\Delta\mathrm{AP}_{\mathrm{Dupe}} = 0.02\%$. \textbf{(b)} Fragment Survival Rate (FSR, lower is better) on VisDrone-val (circles) and MOT17Det (diamonds): geometric merging cuts VisDrone FSR $2.6\times$ ($24.2\% \rightarrow 9.3\%$) and MOT17Det FSR ($66.4\% \rightarrow 48.1\%$). \textbf{Bottom:} Qualitative crops on VisDrone-val showing tiny-cluster recovery, seam-fragment elimination (red FPs suppressed without losing the intact vehicle), and mixed-scale detection (green: TP, red: FP, yellow dashed: FN at $s \ge 0.25$).}
    \label{fig:diag_qual}
\end{figure}

To separate geometric reconciliation from crop scheduling, we freeze the exact raw detections emitted by external \sahi{} (full-frame pass plus $640 \times 640 / 0.20$ overlapping tiles) on VisDrone-val and MOT17Det and test 19 post-decode merging rules offline on CPU alongside DAHI CMA-NMS~\cite{suarez2026dahi}, a $2 \times 2 \times 2$ factorial, and $1{,}000$-draw paired bootstrap CIs (Table~\ref{tab:fusion_ctrl}, Fig.~\ref{fig:diag_qual}, and Tables~\ref{tab:app_17rules}--\ref{tab:app_factorial}).

\begin{table}[t]
\centering
\caption{\textbf{Controlled fusion comparison on identical external \sahi{} candidate pools (YOLOv8x, all metrics in \%).} \emph{All rows consume the exact same fixed candidate pool per dataset. Because the shared pool exports raw slice detections up to $D_{\max} = 500$ per tile (with integer-rounded coordinates) before evaluating post-decode rules on the exact same candidate set rather than \sahi{}'s live interface ($D_{\max} = 300$, floating-point NMS), \sahi{}-NMS here ($21.32$ / $21.30$) differs slightly from end-to-end Table~\ref{tab:main_acc} ($21.64$ / $22.10$). DAHI CMA-NMS is evaluated at its default $\mathrm{IoU}=0.50$ ($10$\,px margin, $\mathrm{IoS}>0.90$); Table~\ref{tab:fusion_ctrl} shows the higher-AP WBF configuration ($\mathrm{IoU}=0.55$), while all rules ($\mathrm{IoU}=0.40/0.50$ controls and $2 \times 2 \times 2$ factorial) appear in Tables~\ref{tab:app_17rules}--\ref{tab:app_factorial}.}}
\label{tab:fusion_ctrl}
\resizebox{\textwidth}{!}{%
\begin{tabular}{@{}llllll@{}}
\toprule
 & \multicolumn{2}{c}{\textbf{VisDrone-val}} & \multicolumn{2}{c}{\textbf{MOT17Det}} & \\
\cmidrule(lr){2-3} \cmidrule(lr){4-5}
Fusion Rule & $\mathrm{AP}@500 / \ap{s} / \ap{l}$ & $\mathrm{FSR}\,(\downarrow) / \mathrm{Dupe} / \mathrm{Miss}$ & $\mathrm{AP}@500 / \ap{s} / \ap{l}$ & $\mathrm{FSR}\,(\downarrow) / \mathrm{Dupe} / \mathrm{Miss}$ & Role \\
\midrule
\sahi{}-GreedyNMM ($\mathrm{IoS}=0.50$) & 17.97 / 9.89 / 56.44 & \textbf{3.2} / 0.14 / 27.91 & 23.69 / \textbf{5.68} / 33.93 & \textbf{25.8} / 1.21 / 30.95 & Over-merges neighbors ($\uparrow$ Miss) \\
WBF ($\mathrm{IoU}=0.55$) & 20.50 / 11.36 / 56.90 & 24.6 / 0.27 / 21.29 & 22.82 / 3.73 / 32.76 & 69.3 / 1.92 / 15.74 & Averages truncated boxes \\
Cluster-DIoU & 21.28 / 11.17 / 57.34 & 24.2 / 0.18 / 23.03 & 21.32 / 3.60 / 29.22 & 66.1 / 2.28 / 16.29 & Score-ranked overlap only \\
\sahi{}-NMS ($\mathrm{IoU}=0.50$) & 21.32 / 11.16 / 57.37 & 24.2 / 0.13 / 23.32 & 21.30 / 3.60 / 29.08 & 66.4 / 2.03 / 16.74 & Baseline post-decode NMS \\
\car{} ($\lambda=0.25$) & 21.45 / 11.53 / 59.59 & 19.1 / 0.02 / 24.83 & 26.54 / 5.63 / 38.38 & 61.6 / 0.48 / 22.37 & Cross-view agreement rescore \\
Standard NMS ($\mathrm{IoU}=0.40$) & 21.58 / 11.26 / 58.11 & 21.2 / 0.02 / 25.21 & 21.46 / 3.60 / 29.35 & 65.2 / 1.42 / 20.20 & Tighter IoU threshold only \\
DAHI CMA-NMS ($\mathrm{IoU}=0.50$) & 22.04 / 12.13 / 58.58 & 12.2 / 0.07 / 24.67 & 22.28 / 5.11 / 28.62 & 56.1 / 1.33 / 22.59 & $10$\,px margin + $\mathrm{IoS}>0.90$ \\
Soft-NMS & 22.07 / 11.60 / 60.90 & 22.2 / 1.08 / \textbf{21.18} & 25.38 / 3.85 / 36.31 & 62.4 / 1.46 / \textbf{11.96} & Score decay ($\uparrow$ Dupe) \\
PASI~\cite{pasi2026} & 22.33 / 12.35 / 59.38 & 22.1 / 0.13 / 22.82 & 24.70 / 5.07 / 34.68 & 67.2 / 0.12 / 15.95 & Border-aware post-processing \\
Ultralytics-Cut & 23.33 / 12.83 / \textbf{64.23} & 10.2 / 0.09 / 24.85 & \textbf{33.44} / 5.32 / \textbf{48.16} & 48.2 / 0.04 / 21.88 & Edge cut \emph{(needs global pass)} \\
\midrule
\multicolumn{6}{@{}l}{\textbf{\yolf{} Three-Part Global Suppression (Additive)}} \\
Stage~4 + NMS & 23.18 / 12.77 / 63.92 & 9.4 / \textbf{0.02} / 26.18 & 33.03 / 5.30 / 47.60 & 48.0 / \textbf{0.01} / 24.11 & Removes direct seam cuts \\
Stage~4 + Base Trust & \textbf{23.36} / \textbf{12.99} / 63.75 & 9.4 / \textbf{0.02} / 26.12 & 33.05 / 5.30 / 47.61 & 48.1 / \textbf{0.01} / 24.08 & Adds global scale anchor \\
\textbf{Full \yolf{} Reconciliation} \emph{(Stage~4 + SG GNMS + BT)} & 23.26 / 12.92 / 63.19 & \textbf{9.3} / \textbf{0.02} / 26.09 & 32.71 / 5.27 / 47.38 & 48.1 / \textbf{0.01} / 23.94 & Adds continuous seam decay \\
\bottomrule
\end{tabular}}
\end{table}

\paragraph{Standalone Reconciliation Gains and Component Roles.}
On identical frozen \sahi{} proposals, replacing \sahi{}-NMS with Full \yolf{} Reconciliation raises $\mathrm{AP}@500$ by $+1.94$ points on VisDrone-val ($95\%$ CI $[+1.42, +2.47]$, $P = 1.000$; $\ap{l} +5.82$) and $+11.44$ points unrounded on MOT17Det ($+11.41$ from rounded Table~\ref{tab:fusion_ctrl} entries, $21.30 \rightarrow 32.71$; clustered $95\%$ CI $[+4.63, +20.92]$, $P = 1.000$ under exact floating-point box matching, Table~\ref{tab:app_factorial}). FSR falls $2.6\times$ on VisDrone-val ($24.2\% \rightarrow 9.3\%$) and from $66.4\%$ to $48.1\%$ on MOT17Det, while TIDE duplicate error ($\Delta\mathrm{AP}_{\mathrm{Dupe}}$) drops from $0.13$ to $0.02$ and $2.03$ to $0.01$. It also beats DAHI's post-decode CMA-NMS rule ($\mathrm{IoU}=0.50$, tested verbatim on shared \sahi{} proposals; full closed-code DAHI scheduling is not compared end-to-end) by $+1.21$ AP unrounded ($+1.22$ rounded, $[+0.72, +1.71]$, $P = 1.000$) on VisDrone-val and $+10.44$ AP unrounded ($+10.43$ rounded, $[+3.76, +21.38]$, $P = 1.000$) on MOT17Det (and by $+1.32$ / $+10.81$ AP at $\mathrm{IoU}=0.40$, Tables~\ref{tab:app_17rules}--\ref{tab:app_17rules_mot17}). Because CMA-NMS checks only a $10$\,px border band at $\mathrm{IoS} > 0.90$, it leaves $41.1\%$ / $48.4\%$ of tile fragments within $32$\,px of internal seams active (Table~\ref{tab:app_seam_prox}) and lacks Base Trust. Pairing FSR with TIDE explains each baseline's trade-off: \sahi{}-GreedyNMM achieves low FSR ($3.2\%$ / $25.8\%$) only by absorbing nearby objects ($\Delta\mathrm{AP}_{\mathrm{Miss}} = 27.91\%$ / $30.95\%$, $17.97$ AP on VisDrone), Soft-NMS ($1.08\%$ / $1.46\%$ $\Delta\mathrm{AP}_{\mathrm{Dupe}}$) and WBF ($24.6\%$ / $69.3\%$ FSR) leave severed duplicates intact, standalone Ultralytics-Tile drops to $24.60$ AP on MOT17Det in Table~\ref{tab:main_acc} because it lacks global discovery, whereas Ultralytics-Cut reaches $23.33$ / $33.44$ AP here only because \sahi{} supplies a full-frame pass).

The $2 \times 2 \times 2$ factorial (Table~\ref{tab:app_factorial}) separates the three steps. When an overlapping candidate set includes a global pass, Stage~4 border filtering and Base Trust account for most of the pooled AP gain ($+1.78$ on VisDrone-val and $+11.61$ on MOT17Det over unweighted $\mathrm{IoU}=0.40$ NMS), matching Ultralytics-Cut statistically on VisDrone-val ($+0.02$\,pp, CI $[-0.03, +0.13]$, $P = 0.904$; Full \yolf{} vs.\ Ultralytics-Cut: $-0.07$\,pp, $[-0.15, +0.02]$) while trading $-0.10$\,pp (VisDrone) and $-0.34$\,pp (MOT17Det, CI $[-0.67, +0.02]$) for continuous Super-Gaussian decay. On MOT17Det, Ultralytics-Cut edges out Stage~4 + Base Trust ($-0.39$\,pp) and Full \yolf{} ($-0.73$\,pp) primarily through lower TIDE miss error ($21.88\%$ vs.\ $24.08\%$ / $23.94\%$) under its looser $\mathrm{IoU}=0.50$ global NMS cutoff relative to \yolf{}'s $0.40$. Relative to Ultralytics-Cut, the complete \yolf{} reconciliation pipeline halves surviving near-seam tile fragments ($5.8\%$ / $7.1\%$ vs.\ $11.8\%$ / $13.6\%$ within $32$\,px, Table~\ref{tab:app_seam_prox}). Isolating GNMS against Stage~4 + Base Trust in Table~\ref{tab:app_seam_prox} confirms the specific role of continuous weighting: Stage~4 + Base Trust alone stays close to Ultralytics-Cut near seams ($11.4\%$ / $12.7\%$ within $32$\,px), whereas adding Super-Gaussian GNMS cuts those remaining near-seam fragments to $5.8\%$ / $7.1\%$ ($20.8\% \rightarrow 10.2\%$ and $24.1\% \rightarrow 17.3\%$ within $64$\,px), gives slightly lower miss error ($26.09\%$ vs.\ $26.12\%$; $23.94\%$ vs.\ $24.08\%$) and lowest duplicate error ($0.02\%$ / $0.01\%$), nudges VisDrone FSR from $9.41\%$ to $9.32\%$ ($48.08\% \rightarrow 48.11\%$ on MOT17Det) while trading $-0.10$ / $-0.34$ AP, and carries the gain when hard edge deletion cannot run (without Stage~4, Super-Gaussian GNMS alone lifts AP by $+0.65$ on VisDrone-val and $+1.52$ on MOT17Det, and adds $+4.34$ AP on top of Base Trust). Post-NMS containment suppression degrades AP on both datasets (Tables~\ref{tab:app_17rules}--\ref{tab:app_17rules_mot17}) and stays disabled.

\paragraph{Seam-Proximity Validation, Stage~4 Removal Cost, and Scale Bins.}
Dense crowds contain nested ground truths even without tiling (single-pass SP-640 records $45.34\%$ FSR on MOT17Det). Table~\ref{tab:app_fsr} therefore logs raw fragment counts alongside excess tiling fragmentation above SP-640 ($\Delta\mathrm{FSR}_{\mathrm{tile}} = \mathrm{FSR}_{\mathrm{method}} - \mathrm{FSR}_{\mathrm{SP-640}}$). \sahi{}-NMS adds $+15.93$\,pp excess FSR on VisDrone-val and $+20.51$\,pp on MOT17Det ($38{,}552$ fragments), whereas \yolf{} drops excess FSR to $+1.32$\,pp on VisDrone-val ($3.07\times$ fewer fragments, $552$ vs.\ $1{,}693$) and $-0.56$\,pp on MOT17Det ($2.99\times$ fewer, $12{,}892$ vs.\ $38{,}552$), with $2.11\times$ and $1.61\times$ fewer fragments on AI-TOD v2 and KITTI. Source-window tracing on the frozen \sahi{} sets (Table~\ref{tab:app_seam_prox}) confirms that this reduction targets real seam cuts: under \sahi{}-NMS, $92.8\%$ (VisDrone-val) and $93.8\%$ (MOT17Det) of flagged boxes come from tiled passes, with $78.4\%$ / $73.7\%$ having an edge within $32$\,px of an internal seam. Full \yolf{} Reconciliation cuts flagged fragments to $458$ and $13{,}576$, leaving only $5.8\%$ / $7.1\%$ within $32$\,px of a seam. Auditing the cost of Stage~4's $2$\,px cut (Table~\ref{tab:app_stage4_cost}) shows that $81.3\%$ / $84.4\%$ of all deleted boxes ($58.2\%$ / $55.4\%$ at $s \ge 0.25$) fail $\mathrm{IoU} \ge 0.50$ with any ground truth; among unique ground-truth objects touched by a deleted box ($2{,}054$ on VisDrone-val, $23{,}509$ on MOT17Det), $96.6\%$ / $97.7\%$ keep a surviving alternative candidate in the Stage~4 pool ($97.1\%$ on \yolf{}'s VisDrone Stage-A pool), holding unrecovered candidate-pool GT losses to $0.20\%$ ($70 / 35{,}207$) and $0.47\%$ ($530 / 112{,}297$), distributed smoothly across small, medium, and large objects. Scale bins across $\tau_{\mathrm{trust}} = 160$\,px (Table~\ref{tab:app_scalebins}) reflect Base Trust directly: on VisDrone-val, \yolf{} lifts $<32$\,px $\mathrm{AP}_{50}$ to $29.0\%$ (vs.\ $21.8\%$ \sahi{}-NMS, $11.2\%$ SP-640) while recovering $83.0\%$ $\mathrm{AP}_{50}$ and $49.4\%$ precision in $160\text{--}320$\,px ($49.4\%$ vs.\ $34.0\%$); on MOT17Det, it prevents \sahi{}-NMS's collapse on $>320$\,px pedestrians ($79.1\%$ vs.\ $54.7\%$ $\mathrm{AP}_{50}$; $68.8\%$ vs.\ $38.8\%$ precision). Fig.~\ref{fig:diag_qual} illustrates both gains qualitatively, with remaining misses clustered under heavy occlusion where local decoding suppresses overlapping targets prior to reconciliation.

\subsection{Cross-Architecture Transfer, Domain-Trained Weights, and COCO Control}
\label{sec:transfer}

\paragraph{Five Detector Architectures (Table~\ref{tab:arch_gen}).}
With \yolf{}'s crop scales and thresholds anchored at $S = 640$ ($640$\,px grid tiles, $320$\,px zoom crops, and $\tau_{\mathrm{trust}} = 160$\,px, while Ultralytics models decode at $640$\,px and RF-DETR-Large and Faster R-CNN keep their native internal image preprocessing), \yolf{} transfers across anchor-free CNNs (YOLOv8x~\cite{ultralytics2023yolov8}), end-to-end CNNs (YOLO26x~\cite{ultralytics2026yolo26}), vision transformers (RT-DETR-L~\cite{zhao2024rtdetr}, RF-DETR-Large~\cite{robinson2025rfdetr}), and two-stage Faster R-CNN (ResNet50-FPN~\cite{ren2015faster}). Because \scahi{} requires compatible pre-NMS dense heads, it falls back to post-NMS mode on transformers and Faster R-CNN, while \yolf{} runs through the identical decoded-box interface on all five.

\begin{table}[t]
\centering
\caption{\textbf{Cross-architecture generalization on VisDrone-val ($548$ images, $\mathrm{AP}@500 / \ap{s} / \ap{l}$ in \%).} \emph{\scahi{} uses native pre-NMS dense heads ($\dagger$) on YOLO architectures and falls back to its post-NMS black-box mode ($\ddagger$) on transformers and Faster R-CNN; \yolf{} applies the identical decoded-box policy to all five architectures. All $1{,}000$-draw paired $95\%$ CIs yield $P(\text{\yolf{}} > \text{baseline}) = 1.000$.}}
\label{tab:arch_gen}
\resizebox{\textwidth}{!}{%
\begin{tabular}{@{}llllllll@{}}
\toprule
Detector Backbone & Paradigm & SP-640 & \sahi{}-NMS & \scahi{} & \textbf{\yolf{}} & $\Delta$ vs.\ \sahi{}-NMS (95\% CI) & $\Delta$ vs.\ \scahi{} (95\% CI) \\
\midrule
YOLOv8x & Anchor-free CNN & 16.08 / 6.10 / 64.78 & 21.64 / 11.78 / 57.65 & 22.95$^\dagger$ / 13.39 / \textbf{64.88} & \textbf{26.00} / \textbf{16.85} / 63.26 & \textbf{+4.36} $[+3.72, +5.04]$ & \textbf{+3.05} $[+2.59, +3.55]$ \\
YOLO26x & End-to-end CNN & 19.14 / 8.41 / 63.36 & 25.00 / 15.10 / 57.68 & 26.90$^\dagger$ / 17.07 / \textbf{66.44} & \textbf{29.96} / \textbf{19.88} / 65.60 & \textbf{+4.96} $[+4.17, +5.64]$ & \textbf{+3.06} $[+2.56, +3.65]$ \\
RT-DETR-L & Real-time DETR & 15.73 / 7.40 / 59.49 & 20.60 / 11.96 / 55.59 & 20.06$^\ddagger$ / 11.15 / 59.04 & \textbf{24.04} / \textbf{15.11} / \textbf{63.37} & \textbf{+3.44} $[+2.85, +4.00]$ & \textbf{+3.98} $[+3.45, +4.50]$ \\
RF-DETR-Large & DINOv2 DETR & 21.50 / 10.62 / 67.03 & 26.93 / 17.09 / 63.19 & 26.88$^\ddagger$ / 15.81 / 67.50 & \textbf{32.06} / \textbf{22.36} / \textbf{69.82} & \textbf{+5.13} $[+4.28, +5.89]$ & \textbf{+5.18} $[+4.62, +5.84]$ \\
Faster R-CNN & Two-stage R-CNN & 11.86 / 5.49 / 45.81 & 13.40 / 7.16 / 45.28 & 13.80$^\ddagger$ / 7.30 / 42.53 & \textbf{16.13} / \textbf{10.32} / \textbf{46.75} & \textbf{+2.73} $[+2.06, +3.27]$ & \textbf{+2.33} $[+1.75, +2.80]$ \\
\bottomrule
\end{tabular}}
\end{table}

\yolf{} ranks first across all five architectures with $P(\text{\yolf{}} > \text{baseline}) = 1.000$ against every comparator, outperforming \sahi{}-NMS by $+2.73$ to $+5.13$ AP ($+3.15$ to $+5.27\,\ap{s}$) and outperforming \scahi{} by $+3.05$ to $+3.06$ AP on native dense-head YOLO models and $+3.98$ to $+5.18$ AP on one-to-one transformers where dense pre-NMS grid fusion is unavailable.

\paragraph{Domain-Trained SOTA Transfer and COCO Standard-Scale Control (Tables~\ref{tab:sota_visdrone} and~\ref{tab:sota_coco}).}
We also test a public domain-trained $10$-class VisDrone model (\texttt{visdrone-yolov8m}) on VisDrone-val ($548$ images) and VisDrone-testdev ($1{,}610$ images, Table~\ref{tab:sota_visdrone}), paired with a $5{,}000$-image COCO val2017 control under frozen YOLOv8x (Table~\ref{tab:sota_coco}).

\begin{table}[t]
\centering
\renewcommand{\thetable}{6a}
\caption{\textbf{Domain-trained 10-class VisDrone transfer (\texttt{visdrone-yolov8m}) on VisDrone-val (548 images) and VisDrone-testdev (1,610 images).} \emph{Both splits report COCO-style $\mathrm{AP}@500$ (no ignore-region filtering), official VisDrone AP (with ignore-region exclusion), mean latency (ms/img), and peak allocated GPU VRAM (MB).}}
\label{tab:sota_visdrone}
\resizebox{\textwidth}{!}{%
\begin{tabular}{@{}lllllll@{}}
\toprule
Method & VisDrone-val & Val Official & Val Lat / VRAM & VisDrone-testdev & Test-dev Official & Test-dev Lat / VRAM \\
 & $\mathrm{AP}@500 / \ap{s} / \ap{l}$ & $\mathrm{AP} / \mathrm{AP}_{50}$ & (ms / MB) & $\mathrm{AP}@500 / \ap{s} / \ap{l}$ & $\mathrm{AP} / \mathrm{AP}_{50}$ & (ms / MB) \\
\midrule
SP-640 & 21.76 / 11.32 / 60.28 & 22.19 / 38.66 & 38.7 / 241 & 15.95 / 5.84 / 44.55 & 19.42 / 33.47 & 39.6 / 249 \\
SP-1280 & 33.63 / 24.58 / 53.08 & 34.71 / 57.56 & 101.4 / 345 & 25.26 / 15.30 / 47.43 & 29.92 / 49.89 & 106.3 / 385 \\
SP-1920 & 34.58 / 26.83 / 44.45 & 35.78 / 59.28 & 212.4 / 514 & 25.76 / 16.85 / 37.81 & 30.67 / 51.51 & 226.8 / 615 \\
Ultralytics-Tile & 32.90 / 24.11 / 50.69 & 34.06 / 56.94 & 159.8 / 793 & 25.13 / 15.65 / 41.80 & 29.93 / 50.34 & 188.4 / 793 \\
\scahi{} & 33.19 / 23.70 / \textbf{62.11} & 33.89 / 56.47 & 313.4 / 765 & 26.10 / 15.60 / 49.54 & 30.78 / 51.21 & 338.5 / 765 \\
\sahi{}-NMS & 34.51 / \textbf{27.45} / 48.80 & 35.58 / 59.91 & 617.3 / 751 & 25.87 / 17.38 / 41.35 & 30.85 / 52.03 & 721.1 / 751 \\
\yolf{}-S & 34.07 / 26.01 / 50.44 & 35.36 / 58.63 & 241.7 / 770 & 25.35 / 16.65 / 37.63 & 30.26 / 50.84 & 243.3 / 770 \\
\yolf{}-A & 35.42 / 27.40 / 60.82 & 36.40 / 60.49 & 278.3 / 1359 & 27.10 / 17.52 / 49.78 & 31.91 / 53.28 & 363.6 / 1359 \\
\textbf{\yolf{}} & \textbf{35.44} / 27.41 / 60.82 & \textbf{36.42} / \textbf{60.52} & 340.1 / 1260 & \textbf{27.14} / \textbf{17.54} / \textbf{49.87} & \textbf{31.92} / \textbf{53.32} & 370.0 / 1260 \\
\bottomrule
\end{tabular}}
\end{table}

\begin{table}[t]
\centering
\renewcommand{\thetable}{6b}
\caption{\textbf{Standard-resolution control on COCO val2017 (5,000 images, frozen YOLOv8x).} \emph{Reports tiled-parity $\mathrm{AP}@500$, official COCO $\mathrm{AP}@100$ ($\mathrm{maxDets} = 100$), full-split latency ($\mathrm{mean} \pm \mathrm{std}$ / P95 in ms/img), and peak allocated GPU VRAM (MB). Per-image predictions were not saved for the SP-1280 scaling run, so $\mathrm{AP}@100$ is unavailable.}}
\label{tab:sota_coco}
\resizebox{\textwidth}{!}{%
\begin{tabular}{@{}llllr@{}}
\toprule
Method & COCO $\mathrm{AP}@500 / \ap{s} / \ap{l}$ & Official COCO $\mathrm{AP}@100 / \mathrm{AP}_{50} / \ap{s} / \ap{l}$ & Lat ($\mathrm{mean} \pm \mathrm{std}$ / P95, ms) & Peak VRAM (MB) \\
\midrule
SP-640 & 50.30 / 25.54 / \textbf{66.42} & 50.26 / 66.55 / 25.37 / \textbf{66.41} & $60.1 \pm 6.1$ / 73.0 & 664.0 \\
SP-1280 & 44.51 / \textbf{29.77} / 52.48 & \emph{unavailable} & $191.7 \pm 21.4$ / 242.4 & 1041.5 \\
\sahi{}-NMS & 49.53 / 25.41 / 65.33 & 49.51 / 66.31 / 25.25 / 65.33 & $69.9 \pm 9.4$ / 86.0 & 1174.9 \\
\textbf{\yolf{}} & \textbf{50.61} / 29.01 / 64.74 & \textbf{50.57} / \textbf{67.52} / \textbf{28.73} / 64.73 & $192.5 \pm 73.2$ / 326.7 & 1857.4 \\
\bottomrule
\end{tabular}}
\end{table}

\setcounter{table}{6}

\yolf{} gains hold on domain-trained VisDrone weights (\texttt{dronefreak/visdrone-yolov8m}), achieving top $\mathrm{AP}@500$ and official VisDrone AP on both splits ($36.42$ official AP on val; $31.92$ on test-dev, Table~\ref{tab:sota_visdrone}). It outperforms \sahi{}-NMS by $+0.93\,\mathrm{AP}@500$ on val (CI $[+0.45, +1.37]$) and $+1.27\,\mathrm{AP}@500$ on test-dev (CI $[+0.96, +1.55]$) while preserving $+12.02$ and $+8.52$ higher $\ap{l}$, outperforms SP-1920 by $+0.64$ / $+1.25$ official AP ($+16.37$ / $+12.06\,\ap{l}$), and runs \mbox{$1.81\times$--$1.95\times$} faster in wall latency than sequential \sahi{}-NMS ($340.1$ vs.\ $617.3$\,ms on val; $370.0$ vs.\ $721.1$\,ms on test-dev) because batched crop execution reduces per-crop Python overhead on the lighter backbone despite extra zoom crops. On COCO val2017 (Table~\ref{tab:sota_coco}), \sahi{}-NMS drops $-0.77$ AP below SP-640 ($49.53$) and SP-1280 drops $-5.79$ AP ($44.51$, $\ap{l} -13.94$). \yolf{} reaches $50.61$ AP, trading extra latency and slight large-object drop ($192.5$ vs.\ $60.1$\,ms, $64.74$ vs.\ $66.42\,\ap{l}$) for $+3.47\,\ap{s}$ and $+0.31$ AP over SP-640 (CI $[+0.04, +0.59]$) and $+1.08$ AP over \sahi{}-NMS (CI $[+0.81, +1.33]$), while beating SP-1280 by $+6.10$ AP ($+12.26\,\ap{l}$) at matched latency ($192.5$ vs.\ $191.7$\,ms); it leads under official COCO $\mathrm{AP}@100$ as well ($50.57$ vs.\ $50.26$ SP-640, $+3.36\,\ap{s}$, and $49.51$ \sahi{}-NMS).

\subsection{Component Ablations}
\label{sec:ablations}

We test all six geometric reliability kernels (Gaussian Mass, Inner-Edge CDF, Centrality, Projection, Corridor, and Super-Gaussian; Fig.~\ref{fig:gnms_kernels}) alongside unweighted NMS ($\omega = 0$) and targeted zoom ($K = 8$ vs.\ $K = 0$) under an unfiltered setup (edge-clipped grid, Stage~4 off, Base Trust off) across all six splits (Tables~\ref{tab:ablation_kernels} and~\ref{tab:ablation_k}).

\begin{table}[t]
\centering
\renewcommand{\thetable}{7a}
\caption{\textbf{Isolated component ablations across all six splits (YOLOv8x, edge-clipped grid, Stage~4 off, Base Trust off; $\mathrm{AP}@500$ in \%): GNMS kernel design-space exploration ($K = 8$ and $K = 0$ means).} \emph{All rows evaluate the exact same fixed \yolf{} $K = 8$ candidate set per split; the $6$-split mean averages $\mathrm{AP}@500$ across all six splits, with the second entry averaging the corresponding $K = 0$ baseline sets (ranks ordered by the $K = 8$ $6$-split mean; per-split $K = 8$ $95\%$ CIs and $K = 0$ breakdowns appear in Table~\ref{tab:app_ci} and Table~\ref{tab:app_k0}). $\Delta$ vs.\ $\omega=0$ reports differences of rounded $6$-split means (unrounded Centrality $\Delta = +0.71$).}}
\label{tab:ablation_kernels}
\resizebox{\textwidth}{!}{%
\begin{tabular}{@{}lrrrrrrrr@{}}
\toprule
Kernel (6-Split $K=8$ Rank) & VisDrone-dev \emph{(select)} & VisDrone-val & FLIR Thermal & AI-TOD v2 & KITTI & MOT17Det & 6-Split Mean ($K=8 / K=0$) & $\Delta$ vs.\ $\omega=0$ \\
\midrule
Unweighted ($\omega=0$) & 9.08 & 23.70 & 24.78 & 2.42 & 26.35 & 22.51 & 18.14 / 18.41 & --- \\
Gaussian Mass (6) & 9.19 & 23.75 & 24.55 & 2.42 & 26.92 & 22.75 & 18.26 / 18.66 & +0.12 \\
Inner-Edge CDF (5) & 9.39 & 24.20 & 25.04 & 2.44 & 27.51 & 23.29 & 18.64 / 18.70 & +0.50 \\
Centrality (4) & 9.47 & 24.12 & 25.24 & 2.43 & 27.86 & 23.94 & 18.84 / 18.80 & +0.70 \\
\textbf{Super-Gaussian} \emph{(Selected)} (3) & \textbf{9.50} & \textbf{24.36} & 25.26 & \textbf{2.45} & 27.96 & 23.76 & 18.88 / 18.81 & +0.74 \\
Projection (2) & 9.48 & 24.29 & 25.33 & 2.43 & \textbf{28.22} & 24.48 & 19.04 / 18.83 & +0.90 \\
Corridor (1) & 9.46 & 24.02 & \textbf{25.35} & 2.43 & 28.01 & \textbf{26.88} & \textbf{19.36} / \textbf{19.15} & \textbf{+1.22} \\
\bottomrule
\end{tabular}}
\end{table}

\begin{table}[t]
\centering
\renewcommand{\thetable}{7b}
\caption{\textbf{Targeted zoom budget ablation (Super-Gaussian, $K = 8$ vs.\ $K = 0$) alongside the full \yolf{} pipeline from Table~\ref{tab:main_acc}.} \emph{For the $K = 0$ offline ablation evaluation, patch counts report populated non-zoom windows ($6.08$ on VisDrone-val, $4.76$ on AI-TOD v2) rather than the deterministic forward-pass floor ($6.12$ and $5.00$ in Tables~\ref{tab:app_patches} and~\ref{tab:app_zoom_budget}). $\Delta\mathrm{AP} / \Delta\ap{s}$ report differences of rounded table entries (unrounded deltas agree within $0.01$\,pp).}}
\label{tab:ablation_k}
\scriptsize
\setlength{\tabcolsep}{4.5pt}
\begin{tabular}{@{}lllll@{}}
\toprule
Split & $K = 8$ $\mathrm{AP} / \ap{s}$ (Patches, ms) & $K = 0$ $\mathrm{AP} / \ap{s}$ (Patches, ms) & $\Delta\mathrm{AP} / \Delta\ap{s}$ & Full \yolf{} (Table~\ref{tab:main_acc}, Stage~4 + Base Trust) \\
\midrule
VisDrone-dev & \textbf{9.50} / \textbf{5.73} (11.87, 779.9) & 9.08 / 5.15 (7.46, 488.4) & +0.42 / +0.58 & --- \emph{(tuning split)} \\
VisDrone-val & \textbf{24.36} / \textbf{14.79} (10.56, 730.4) & 22.50 / 12.12 (6.08, 422.5) & \textbf{+1.86} / \textbf{+2.67} & \textbf{26.00} ($+1.64$ over baseline) \\
FLIR Thermal & \textbf{25.26} / \textbf{14.68} (3.46, 314.4) & 24.59 / 12.39 (2.00, 182.3) & +0.67 / \textbf{+2.29} & \textbf{26.32} ($+1.06$ over baseline) \\
AI-TOD v2 & \textbf{2.45} / \textbf{2.79} (5.73, 349.0) & 2.13 / 2.44 (4.76, 289.9) & +0.32 / +0.35 & \textbf{2.55} ($+0.10$ over baseline) \\
KITTI & 27.96 / 16.80 (4.63, 290.0) & \textbf{29.84} / \textbf{17.45} (3.00, 187.8) & $-1.88$ / $-0.65$ & \textbf{30.38} ($+2.42$ over baseline) \\
MOT17Det & 23.76 / \textbf{6.54} (7.52, 604.2) & \textbf{24.73} / 6.23 (6.21, 498.1) & $-0.97$ / +0.31 & \textbf{33.76} ($+10.00$ over baseline) \\
\bottomrule
\end{tabular}
\end{table}

\setcounter{table}{7}

\paragraph{Kernel Selection, Component Coupling, and Sensitivity.}
Every directional kernel (Centrality, Super-Gaussian, Projection, and Corridor) beats unweighted NMS ($\omega = 0$) across VisDrone-dev, VisDrone-val, FLIR, KITTI, and MOT17Det ($P(\Delta > 0) \ge 0.997$; $\ge 0.998$ for Super-Gaussian, Projection, and Corridor, Table~\ref{tab:app_ci}), confirming that border-aware weighting helps broadly rather than through fragile curve tuning. Selecting Super-Gaussian on disjoint VisDrone-dev ($9.50$, top-ranked, CI $[+0.35, +0.51]$) prevents benchmark leakage and keeps it first on VisDrone-val ($24.36$) and AI-TOD v2 ($2.45$). When Stage~4 and Base Trust are off, however, extent-aware Corridor ($19.36$ $6$-split mean, $26.88$ on MOT17Det) and Projection ($19.04$ mean, $24.48$ on MOT17Det) lead on foreground-heavy scenes because box extent directly penalizes unclipped large fragments. Once Stage~4 and Base Trust handle direct seam clips and global anchors (Table~\ref{tab:fusion_ctrl}), center-only Super-Gaussian reverses that ranking and beats Projection on both VisDrone-val ($23.26$ vs.\ $23.08$) and MOT17Det ($32.71$ vs.\ $32.02$).

Stage~3 zoom displays the same coupling (Table~\ref{tab:ablation_k}). Enabling $K = 8$ boosts small-target accuracy on VisDrone-val ($+1.86$ AP / $+2.67\,\ap{s}$), FLIR ($+2.29\,\ap{s}$), and AI-TOD ($+0.32$ AP), while a live $K = 0$ pass on VisDrone-val agrees with our offline replay within $-0.02$ AP ($22.48$ vs.\ $22.50$, $6.12$ vs.\ $6.08$ patches). Without Stage~4 or Base Trust, $K = 8$ zoom crops hurt KITTI ($-1.88$) and MOT17Det ($-0.97$) as truncated foreground slices survive merging; enabling full \yolf{} reconciliation reverses both drops ($+2.42$ AP to $30.38$ on KITTI and $+10.00$ AP to $33.76$ on MOT17Det over those unfiltered $K = 8$ runs, while full-reconciliation $K = 0 \rightarrow K = 8$ zoom gains are measured on VisDrone-val in Table~\ref{tab:app_zoom_budget}, adding $+2.77$ AP from $23.46$ to $26.23$). Super-Gaussian sensitivity sweeps over $\omega \in [0.00, 1.00]$ and $\tau_{\mathrm{trust}} \in [96, 256]$\,px (Appendix~\ref{app:sensitivity}, Table~\ref{tab:app_sens}) vary by at most $0.05\text{--}0.41$ AP across $\tau_{\mathrm{trust}}$ on four splits (with $\ap{s}$ invariant), while $\omega > 0$ lifts MOT17Det $\ap{l}$ by $+4.00$ to $+5.84$ points ($38.76 \rightarrow 42.76\text{--}44.60$), with $\omega = 0.50$ balancing large-object protection and small-target recall.

\section{Limitations and Conclusion}
\label{sec:conclusion}

\subsection{Limitations and Operational Regime Boundaries}
Our evaluation defines both where \yolf{} helps and where simpler inference policies remain stronger.

\paragraph{Dynamic-Shape Single-Pass Regimes.}
When a runtime supports dynamic input scaling and higher resolution does not cause severe large-object collapse, single-pass scaling outperforms $640$\,px tiling on compact canvases (SP-1280 edges past \yolf{} on FLIR Thermal at $26.86$ vs.\ $26.32$ AP and AI-TOD v2 at $2.73$ vs.\ $2.55$ AP, while SP-2560 reaches $3.40$ at $3.1\times$ \yolf{}'s latency) and on predominantly foreground-scale 1080p video (SP-1536 hits $35.73$ vs.\ $33.76$ AP on MOT17Det at $428.1$ vs.\ $773.3$\,ms). \yolf{} is most useful when detectors run at a fixed nominal input shape, or on high-resolution mixed-scale scenes such as VisDrone, KITTI, and COCO where higher native inputs degrade large objects or fall short on small-object recall.

\paragraph{Multi-Patch Latency and Memory Overhead.}
\yolf{} trades extra detector passes for small-target recall and large-object stability. Default \yolf{} ($K = 8$) takes $604.6$\,ms/img and $2{,}127$\,MB peak VRAM on VisDrone-val on an isolated Tesla T4 (vs.\ $363.6$\,ms / $1{,}705$\,MB for sequential \sahi{}-NMS and $50.7$\,ms for SP-640). Tighter compute budgets can lower $K$ directly (all the way to coverage-only $K = 0$ at $6.12$ patches/img in Table~\ref{tab:app_patches}, fewer than \sahi{}-NMS's $6.19$, with $K = 4$ retaining $95.3\%$ of full zoom gains) or use \yolf{}-A ($541.6$\,ms) or \yolf{}-S ($458.1$\,ms, $1{,}415$\,MB).

\paragraph{Decoded-Box Ceiling, Crowd Occlusion, and Center Weighting.}
Because \yolf{} reads only decoded boxes, it does not use the dense pre-NMS features of \scahi{} and cannot recover targets missed by the frozen detector across every window. Under heavy crowd occlusion, reconciliation stays bounded by per-pass local decoding and global IoU suppression ($\tau_{\mathrm{nms}} = 0.40$), and video splits such as MOT17Det are evaluated frame by frame without temporal tracking. Super-Gaussian GNMS also weights each detection by its center position rather than full box extent, so a large object centered well inside a crop can keep high weight even when its outer edge nears an internal seam without touching the $\delta = 2$\,px Stage~4 margin; likewise, Stage~4 assumes an overlapping neighbor or global pass covers objects cut at internal seams; Table~\ref{tab:app_stage4_cost} audits that trade-off directly on frozen \sahi{} and \yolf{} Stage-A pools, finding $96.6\%$--$97.7\%$ alternative-view recovery of touched ground truths and $0.20\%$--$0.47\%$ unrecovered GT pool loss, though uncorroborated single-view targets right against an internal seam can still be discarded. Base Trust also applies $\tau_{\mathrm{trust}} = S/4 = 160$\,px in original image pixels (spanning a smaller fraction of larger frames than on $640$\,px imagery) and weights small discovery boxes by $q_{\mathrm{sg}}(b_k, W_{\mathrm{full}})$ even near true outer image boundaries.

\paragraph{Seed Confidence, Fixed Defaults, Reproducibility, and Responsible Deployment.}
Stage~3 uses low detector confidence ($s_k < 0.50$) as a simple seed gate rather than a calibrated probability; miscalibrated models may direct zoom toward background false positives or miss confidently wrong regions. Spatial scales anchor to detector input size $S = 640$ ($S/2, S/4$), while remaining scalar defaults were selected once on frozen COCO YOLOv8x over the $500$-image VisDrone-dev subset (disjoint from VisDrone-val and VisDrone-testdev, and fixed prior to evaluating \texttt{dronefreak/visdrone-yolov8m}, \texttt{yolo26x.pt}, \texttt{rtdetr-l.pt}, \texttt{rfdetr:large}, and TorchVision \texttt{fasterrcnn\_resnet50\_fpn}; checkpoint details in Appendix~\ref{app:protocol}). Although holding these defaults unchanged across five domains and five architectures demonstrates transferability, extreme domain shifts may benefit from adjusting kernel choice or thresholds. To support independent reproduction, our reference implementation, benchmark YAML configurations (the locked \texttt{paper\_campaign} evaluation settings alongside the released package's uncertainty-guided and optional effective-radius zoom policies), the $500$-image VisDrone-dev split manifest, and evaluation scripts will be made publicly available upon publication. Finally, while high-resolution detection aids wildlife monitoring, disaster response, and traffic analysis, it can also support intrusive surveillance if deployed without proper governance, consent, and access controls.

\subsection{Conclusion}
Scaling input resolution alone does not solve high-resolution detection with frozen models. Because an isolated tile detector cannot tell from cropped pixels alone whether an object ends inside its view or continues across a seam, cross-view suppression must account for source-window geometry rather than relying solely on local confidence. We presented \yolf{}, a training-free, detector-agnostic inference framework that pairs coarse-to-fine allocation (global discovery, boundary-shifted coverage tiling, and uncertainty-guided zoom) with a three-part geometric reconciliation pipeline combining interior-border filtering, continuous Super-Gaussian GNMS, and full-frame Base Trust anchoring.

Across five benchmarks under frozen YOLOv8x and five architectures on VisDrone-val spanning convolutional, transformer, and two-stage paradigms, \yolf{} recovers small targets while avoiding the large-object collapse of single-pass scaling and uniform slicing, without retraining or internal tensor hooks. Those gains carry over to domain-trained $10$-class aerial weights and maintain accuracy without regression on a $5{,}000$-image COCO val2017 control, while multi-resolution sweeps show where moderately scaled single passes remain competitive. Isolated on identical external \sahi{} proposals, our reconciliation cuts Fragment Survival Rate by $2.6\times$ on VisDrone-val, adds $+1.94$ to $+11.44$ $\mathrm{AP}@500$ over \sahi{}-NMS and $+1.21$ to $+10.44$ points over DAHI's post-decode CMA-NMS rule, and demonstrates through a $2 \times 2 \times 2$ factorial that Stage~4 border filtering and Base Trust supply the primary pooled AP gains (matching Ultralytics-Cut in AP on VisDrone-val while retaining $96.6\%$--$97.7\%$ of Stage~4-touched ground truths via overlapping views) while the full reconciliation pipeline cuts surviving near-seam tile fragments to $5.8\%$ / $7.1\%$ vs.\ $11.8\%$ / $13.6\%$ for Ultralytics-Cut and $11.4\%$ / $12.7\%$ for Stage~4 + Base Trust alone. Future extensions include applying source-window geometric reconciliation to multi-frame video tracking, modeling full box extent near tile borders, empirically calibrating positional reliability curves from boundary truncation rates, and calibrating zoom uncertainty estimators.

\section*{Acknowledgments}
We thank Dhanush S Gowda for his code review and quality assurance during the initial development of the \yolf{} framework.

\clearpage
{\small
\bibliographystyle{IEEEtran}
\bibliography{references}
}

\clearpage
\appendix
\section*{Appendix}
\addcontentsline{toc}{section}{Appendix}

This appendix provides full kernel equations and protocol details for Section~\ref{sec:method} (Appendix~\ref{app:a}), multi-resolution sweeps, latency and pass-count profiles, all 19 controlled merging rules, per-split kernel confidence intervals, and sensitivity sweeps for Section~\ref{sec:experiments} (Appendix~\ref{app:b}), plus seam-fragment, scale-bin, and oracle diagnostics (Appendix~\ref{app:c}).

\section{Method Formulations and Protocol Details}
\label{app:a}

\subsection{GNMS Kernel Family and Spatial Fields}
\label{app:kernels}

In Section~\ref{sec:reconciliation}, \yolf{} evaluates six geometrically distinct positional reliability formulations $q(b_k, W_k) \in [0, 1]$ inside an observation window $W_k = (w_{x1}, w_{y1}, w_{x2}, w_{y2})$ of pixel span $(w_W, h_W)$ and center $(t_{cx}, t_{cy}) = (w_W/2,\, h_W/2)$. All local detection coordinates $b_k = (x_1, y_1, x_2, y_2)$ are expressed in the local pixel coordinate frame $[0, w_W] \times [0, h_W]$ of $W_k$, with box center $(b_{cx}, b_{cy}) = ((x_1 + x_2)/2,\, (y_1 + y_2)/2)$, width $w_k = x_2 - x_1$, height $h_k = y_2 - y_1$, radial displacement $d = \sqrt{(b_{cx} - t_{cx})^2 + (b_{cy} - t_{cy})^2}$, unit outward ray $(\cos\theta, \sin\theta) = ((b_{cx} - t_{cx})/d,\, (b_{cy} - t_{cy})/d)$, exact rectangular boundary exit distance $R_{\mathrm{dir}}(\theta)$ (Eq.~\ref{eq:rdir}), and normalized radial offset $d_{\mathrm{norm}} = \min\!\big(1,\, d / \max(R_{\mathrm{dir}}(\theta),\, 10^{-6})\big)$.

For directional extent-aware formulations, let $E$ denote the box's projected half-extent along the outward ray:
\begin{equation}
E = \begin{cases}
0 & \text{if } d < 10^{-6}, \\
\dfrac{w_k}{2}|\cos\theta| + \dfrac{h_k}{2}|\sin\theta| & \text{otherwise}.
\end{cases}
\end{equation}

The six evaluated reliability formulations are defined as follows:

\begin{enumerate}
\item \textbf{Super-Gaussian (Selected Default):} Holds a flat interior trust plateau ($q_{\mathrm{sg}} \ge 0.887$ for $d_{\mathrm{norm}} \le 0.50$) before decaying steeply near artificial seams ($0.545$ at $d_{\mathrm{norm}} = 0.75$, $0.147$ at $d_{\mathrm{norm}} = 1.00$):
\begin{equation}
q_{\mathrm{sg}}(b_k, W_k) = \begin{cases}
1.0 & \text{if } d < 10^{-6}, \\
\exp\!\left(-\left(\dfrac{d_{\mathrm{norm}}}{\tau_{\mathrm{sg}}}\right)^4\right) & \text{otherwise},
\end{cases} \qquad \tau_{\mathrm{sg}} = 0.85.
\end{equation}

\item \textbf{Centrality (Linear Directional):} Penalizes displacement linearly along the ray to the rectangular border:
\begin{equation}
q_{\mathrm{cent}}(b_k, W_k) = \begin{cases}
1.0 & \text{if } d < 10^{-6}, \\
\max\!\left(0,\, 1 - \dfrac{d}{R_{\mathrm{dir}}(\theta)}\right) & \text{otherwise}.
\end{cases}
\end{equation}

\item \textbf{Projection (Extent-Scaled Directional):} Modulates linear centrality by the box's projected outward extent and relative area scale $\eta_k = \max\!\big(s_{\min},\, (w_k h_k / (w_W h_W))^{\beta}\big)$ (with $\beta = 0.5$, $s_{\min} = 0.05$, and $\lambda_{\mathrm{pe}} = 1.0$):
\begin{equation}
q_{\mathrm{proj}}(b_k, W_k) = \begin{cases}
1.0 & \text{if } d < 10^{-6}, \\
\max\!\left(0,\; q_{\mathrm{cent}}(b_k, W_k) \cdot \left(1 - \lambda_{\mathrm{pe}}\, \eta_k\, \dfrac{E}{R_{\mathrm{dir}}(\theta)}\right)\right) & \text{otherwise}.
\end{cases}
\end{equation}

\item \textbf{Corridor (Far-Edge Occupancy):} Penalizes the box's far-edge ray reach $d + E$ against $R_{\mathrm{dir}}(\theta)$, dropping to zero whenever the outward extent reaches the tile border:
\begin{equation}
q_{\mathrm{corr}}(b_k, W_k) = \begin{cases}
1.0 & \text{if } d < 10^{-6}, \\
\max\!\left(0,\; 1 - \dfrac{d + E}{R_{\mathrm{dir}}(\theta)}\right) & \text{otherwise}.
\end{cases}
\end{equation}

\item \textbf{Gaussian Mass (Analytic 2D Integration):} Integrates an axis-aligned 2D Gaussian density centered at $(t_{cx}, t_{cy})$ with standard deviations $\sigma_x = \sigma_{\mathrm{scale}} w_W$ and $\sigma_y = \sigma_{\mathrm{scale}} h_W$ ($\sigma_{\mathrm{scale}} = 0.25$) over the local box footprint $[x_1, x_2] \times [y_1, y_2]$:
\begin{equation}
q_{\mathrm{gauss}}(b_k, W_k) = \frac{1}{4}\left[\operatorname{erf}\!\left(\frac{x_2 - t_{cx}}{\sqrt{2}\sigma_x}\right) - \operatorname{erf}\!\left(\frac{x_1 - t_{cx}}{\sqrt{2}\sigma_x}\right)\right]\left[\operatorname{erf}\!\left(\frac{y_2 - t_{cy}}{\sqrt{2}\sigma_y}\right) - \operatorname{erf}\!\left(\frac{y_1 - t_{cy}}{\sqrt{2}\sigma_y}\right)\right].
\end{equation}

\item \textbf{Inner-Edge CDF (Radial Cumulative Margin):} Evaluates the standard normal CDF $\Phi(z) = \frac{1}{2}(1 + \operatorname{erf}(z/\sqrt{2}))$ on the signed margin between the box half-diagonal $r_{\mathrm{box}} = \frac{1}{2}\sqrt{w_k^2 + h_k^2}$ and radial offset $d$, scaled by $\tau = \max(10^{-6},\, \tau_{\mathrm{scale}}\, r_{\mathrm{tile}})$ where $r_{\mathrm{tile}} = \frac{1}{2}\sqrt{w_W^2 + h_W^2}$ and $\tau_{\mathrm{scale}} = 0.3333$:
\begin{equation}
q_{\mathrm{cdf}}(b_k, W_k) = \Phi\!\left(\frac{r_{\mathrm{box}} - d}{\tau}\right).
\end{equation}
\end{enumerate}

\begin{figure}[t]
    \centering
    \renewcommand{\thefigure}{A1}
    \includegraphics[width=0.92\textwidth]{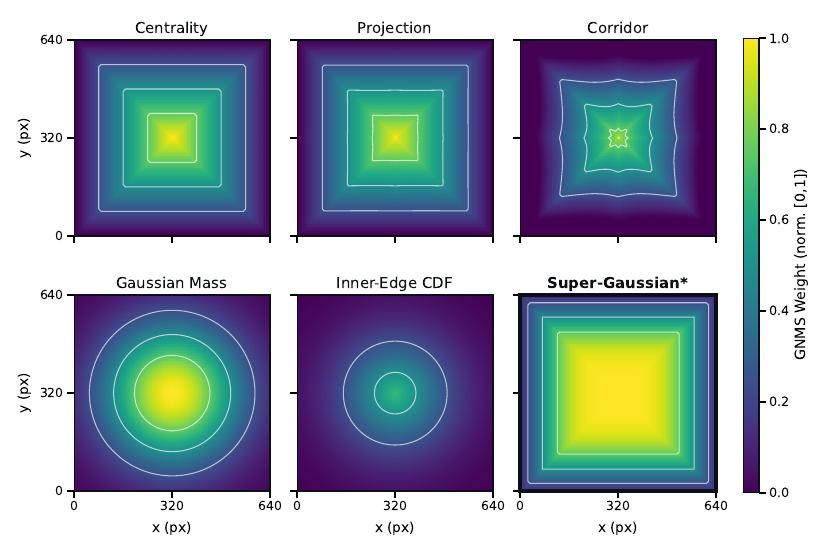}
    \caption{\textbf{2D spatial reliability fields over a $640 \times 640$ observation window ($96 \times 96$\,px reference box) for all six GNMS kernels, with iso-weight contours at $0.25, 0.50, 0.75$.} Gaussian Mass is self-normalized to its $[0, 0.056]$ peak range (making its center appear bright relative to the shared $[0, 1]$ color bar used by all other panels). Super-Gaussian* (bottom right) preserves a broad rectangular interior plateau aligned with crop geometry, whereas Gaussian Mass and Inner-Edge CDF induce circular contours and Centrality, Projection, and Corridor attenuate interior observations linearly.}
    \label{fig:app_heatmaps}
\end{figure}

\subsection{\texorpdfstring{\yolf{}-S}{YOLF-S} Per-Tile Peripheral Routing}
\label{app:yolfs}

Unlike \yolf{} and \yolf{}-A, the discovery-free lightweight profile \yolf{}-S executes a non-overlapping static edge-clipped grid ($\rho = 0.0$) first and partitions decoded detections satisfying the routing threshold ($s_k \ge 0.05$) into directly retained central predictions versus peripheral candidates routed to Stage~3 zoom ($K \le 6$, $320$\,px, $m_{\min} = 1$). For each qualifying detection $b_k$ ($s_k \ge 0.05$) in a static tile $W_g = (w_{x1}, w_{y1}, w_{x2}, w_{y2})$ of span $(w_T, h_T)$, let its normalized scale relative to nominal detector input $S = 640$ be $u_k = \max(w_k, h_k) / S$. Across the $N_{\mathrm{tile}}$ qualifying detections in tile $W_g$, \yolf{}-S computes a density- and scale-adaptive effective radius:
\begin{equation}
\alpha = \alpha_c \log_{10}(10 + N_{\mathrm{tile}}) \quad (\alpha_c = 1.0), \qquad r_{\mathrm{eff}} = \begin{cases}
\max\!\left(0.1,\; 1.0 - \alpha \cdot \dfrac{1}{N_{\mathrm{tile}}}\displaystyle\sum_{k=1}^{N_{\mathrm{tile}}} u_k\right) & \text{if } N_{\mathrm{tile}} > 0, \\
0.85 & \text{if } N_{\mathrm{tile}} = 0.
\end{cases}
\end{equation}
Using half-span $h_c = r_{\mathrm{eff}} / 2$, each tile defines a closed, axis-aligned central foveal zone:
\begin{equation}
\mathcal{F}(W_g, r_{\mathrm{eff}}) = \big[w_{x1} + (0.5 - h_c)w_T,\; w_{x1} + (0.5 + h_c)w_T\big] \times \big[w_{y1} + (0.5 - h_c)h_T,\; w_{y1} + (0.5 + h_c)h_T\big].
\end{equation}
A qualifying detection ($s_k \ge 0.05$) with global centroid $(c_x, c_y)$ is retained directly if $(c_x, c_y) \in \mathcal{F}(W_t, r_{\mathrm{eff}})$ for at least one relevant tile $W_t$ containing $(c_x, c_y)$ (including its source tile); otherwise it is routed into the greedy max-coverage zoom planner (\texttt{dynamic\_select=uncertain}, $m_{\min} = 1$, budget $K \le 6$, $320$\,px crops, without the $64$\,px size gate or single-tile cap).

\paragraph{Design Motivation.} \yolf{}-S skips both overlapping tiles and global discovery, so objects near static tile edges risk truncation or low resolution. Scaling $\alpha$ logarithmically with $N_{\mathrm{tile}}$ keeps the central direct-retention zone from collapsing abruptly in dense crowds. Multiplying by mean normalized box size $\bar{u}$ widens the peripheral zoom band when larger objects sit in the tile and are more likely to cross edges. The $0.1$ floor prevents zero-area foveal zones, and the $0.85$ fallback at $N_{\mathrm{tile}} = 0$ sets a default central zone spanning $85\%$ of tile width and height ($72.25\%$ of tile area) on empty tiles. Both constants are simple heuristic bounds rather than theoretical optima. Static grid boxes skip Stage~4 border deletion, while zoom boxes undergo Stage~4 filtering ($\delta = 2$\,px, $\max(w_k, h_k) \le 160$\,px) and global merging uses linear centrality ($q_{\mathrm{cent}}$) without Base Trust. Notice that under the locked \texttt{paper\_campaign} preset, only confidence ($\tau_{\mathrm{eval}} = 0.01$), per-tile IoU ($0.65$), and global fusion NMS IoU ($0.40$) are overridden for \yolf{}-S, keeping its static edge-clipped schedule, $K \le 6$, and detector-default per-pass cap ($D_{\max} = 300$).

\subsection{Implementation and Evaluation Protocol Details}
\label{app:protocol}

\begin{itemize}
\item \textbf{Discretization and Deterministic Suppression:} Local crop coordinates are rounded to integer pixels before testing the $\delta = 2$\,px border condition in Stage~4. Class-wise greedy NMS sorts candidates by descending $\mathrm{rank}(b_k)$ with a stable sort so ties break identically across runs and hardware. Stage~3 seed packing tests half-open window inclusion $[x_1, x_2) \times [y_1, y_2)$ and bounds nominal zoom size via $S_z = \max(64,\, \min(S/2,\, \max(W, H)))$.
\item \textbf{Memory Accounting:} Peak GPU memory values measure peak allocated device memory in MiB during inference (\texttt{torch.cuda.max\_memory\_allocated}).
\item \textbf{Model Provenance and Unified Baseline Protocol:} Five-domain benchmarks use public COCO-pretrained \texttt{yolov8x.pt}; cross-architecture runs evaluate YOLOv8x (\texttt{yolov8x.pt}), YOLO26x (\texttt{yolo26x.pt}), RT-DETR-L (\texttt{rtdetr-l.pt}), RF-DETR-Large (\texttt{rfdetr:large}), and TorchVision Faster R-CNN (\texttt{fasterrcnn\_\allowbreak{}resnet50\_\allowbreak{}fpn}); and domain-trained VisDrone runs evaluate public \texttt{dronefreak/\allowbreak{}visdrone-yolov8m}, running in FP32 under PyTorch ($\ge 2.1$), TorchVision ($\ge 0.16$), Ultralytics ($\ge 8.1$), and SAHI ($\ge 0.11$). Under Ultralytics checkpoints, frames and crops use Ultralytics' default $640$\,px input resize, whereas TorchVision Faster R-CNN and RF-DETR-Large receive full frames and raw crops directly through their native internal transforms without external $640$\,px resizing or NMS overrides. All benchmark tables run under our locked benchmark configuration (\texttt{paper\_campaign}: $\tau_{\mathrm{eval}} = 0.01$, $\mathrm{IoU}_{\mathrm{tile}} = 0.65$, $0.20$ overlap, Super-Gaussian GNMS, boundary-shifted grids, Stage~3 uncertainty-guided zoom, and $D_{\max} = 500$ for \yolf{} / \yolf{}-A), distinct from higher-confidence interactive deployment defaults in the released package (which exposes both uncertainty-guided and optional effective-radius zoom suppression). Main-table baselines run under fixed default configurations with confidence threshold ($0.01$), per-tile local NMS ($0.65$), and $0.20$ tile overlap. \texttt{UC} follows DAHI's $2 \times 2$ Uniform Cropping baseline~\cite{suarez2026dahi} (zero overlap plus full-image pass, fixed $5.00$ passes/img, $\mathrm{IoU}=0.50$ NMS). \texttt{Ultralytics-Tile} runs overlapping $640 \times 640$ tiles ($0.20$ overlap, no global pass) with $2$\,px interior-edge cut filtering ($\mathrm{cover} > 0.50$ against unclipped same-class interior boxes) and $\mathrm{IoU}=0.50$ NMS, while \texttt{Ultralytics-Cut} applies that identical interior-cut rule to our frozen \sahi{} candidate pools. Closed-code methods without verified public end-to-end code (ASAHI, DAHI, ROI-Gated \sahi{}, and CAMS-AI) are excluded from Table~\ref{tab:main_acc}; DAHI's post-decode CMA-NMS rule is re-implemented verbatim and tested on identical box sets in Tables~\ref{tab:fusion_ctrl}, \ref{tab:app_17rules}, and~\ref{tab:app_17rules_mot17}. End-to-end \sahi{}-NMS (Table~\ref{tab:main_acc}) uses \sahi{}'s default per-image limit ($D_{\max} = 300$), while the controlled fusion benchmark (Table~\ref{tab:fusion_ctrl}) exports raw slice detections up to $D_{\max} = 500$ per tile before testing all 19 merging rules on the exact same frozen box set.
\item \textbf{Category Alignment:} Under frozen COCO weights, evaluation maps each dataset's classes to shared COCO labels: \textbf{VisDrone-val} (person, bicycle, car, motorcycle, bus, truck; 6 classes), \textbf{FLIR Thermal} (bicycle, bus, car, motorcycle, person, truck; 6 classes, mapping \texttt{bike} $\rightarrow$ bicycle and \texttt{motor} $\rightarrow$ motorcycle), \textbf{AI-TOD v2} (airplane, boat, car, person; 4 classes), \textbf{KITTI} (car, person, truck; 3 classes), and \textbf{MOT17Det} (person; 1 class). Domain-trained \texttt{visdrone-yolov8m} (Table~\ref{tab:sota_visdrone}) evaluates all 10 native VisDrone classes under both COCO-style $\mathrm{AP}@500$ and the official ignore-region VisDrone protocol.
\end{itemize}

\begin{table}[H]
\centering
\renewcommand{\thetable}{A1}
\caption{\textbf{Hyperparameter specification and variant configurations.} \emph{Structural scales anchor to nominal detector input $S = 640$; remaining constants were selected once on the disjoint 500-image VisDrone-dev split and held invariant across all benchmarks and detector architectures.}}
\label{tab:app_hparams}
\resizebox{\textwidth}{!}{%
\begin{tabular}{@{}llll@{}}
\toprule
Parameter (Symbol) & \yolf{} / \yolf{}-A & \yolf{}-S & Selection / Provenance \\
\midrule
Detector input size ($S$) & 640 & 640 & Nominal backbone resolution \\
Grid span multiplier ($\rho$) & 0.20 & 0.00 & Standardized tiled protocol / static grid \\
Grid tile placement & Boundary-shifted & Edge-clipped & Design choice (Sec.~\ref{sec:allocation}, Sec.~\ref{sec:variants}) \\
Nominal zoom crop size ($S_z$) & 320 ($S/2$) & 320 ($S/2$) & Scale-anchored ($2\times$ zoom) \\
Max zoom budget ($K$) & 8 (7 if $C=R=1$) & 6 & Selected on VisDrone-dev / \yolf{}-S default \\
Min seeds per zoom crop ($m_{\min}$) & 2 & 1 & Cluster packing vs.\ isolated periphery \\
Uncertainty / routing gates ($\tau_{\mathrm{unc}}, s_{\mathrm{unc}}$ / $\tau_{\mathrm{route}}$) & $s < 0.50$, $\le 64$\,px & $s \ge 0.05$ (periph.\ route, no size cap) & Operational seed gates \\
Discovery conf / local NMS ($\tau_{\mathrm{disc}}, \mathrm{IoU}_{\mathrm{disc}}$) & 0.01, 0.25 & Disabled (no discovery) & Permissive full-frame pass \\
Tile conf / local NMS / cap ($\tau_{\mathrm{eval}}, \mathrm{IoU}_{\mathrm{tile}}, D_{\max}$) & 0.01, 0.65, 500 & 0.01, 0.65, 300 (det.\ default) & \texttt{paper\_campaign} ($D_{\max}=500$ for \yolf{}/\yolf{}-A) \\
Interior-seam margin ($\delta$) & 2 px & 2 px (zoom only) & Stage~4 interior-seam margin \\
Stage~4 grid filtering & Enabled & Disabled & Protects non-overlapping static grid \\
Zoom max box extent ($\tau_{\mathrm{zoom}}$) & 160 px ($S/4$) & 160 px ($S/4$) & Scale-anchored zoom cap \\
GNMS reliability kernel ($q(\cdot), \tau_{\mathrm{sg}}$) & Super-Gaussian (0.85) & Centrality & Selected on VisDrone-dev \\
Base Trust scale / decay ($\tau_{\mathrm{trust}}, \gamma_{\mathrm{base}}$) & 160 px ($S/4$), 0.50 & Disabled & Scale-anchored + VisDrone-dev \\
Geometric mixing weight ($\omega$) & 0.50 & 0.50 & Selected on VisDrone-dev \\
Global NMS IoU threshold ($\tau_{\mathrm{nms}}$) & 0.40 & 0.40 & Selected on VisDrone-dev \\
Post-NMS containment & Disabled (0.0) & Disabled (0.0) & Avoids nested-crowd deletion (Sec.~\ref{sec:fusion_eval}) \\
\bottomrule
\end{tabular}}
\end{table}

\section{Extended Benchmark, Timing, Fusion, and Sensitivity Tables}
\label{app:b}

\subsection{Complete Six-Resolution Single-Pass Sweeps}

\begin{table}[H]
\centering
\renewcommand{\thetable}{B1}
\caption{\textbf{Single-pass resolution sweeps (YOLOv8x, input size $\in \{640, 1280, 1536, 1920, 2048, 2560\}$, FP32, Tesla T4).} \emph{All AP metrics in \%; mean latency in ms/img; peak allocated GPU memory in MB. Table~\ref{tab:app_sweep} measures peak allocated memory during the full-split single-pass sweep after resetting device memory counters following model load (e.g., 51.9 ms / 597.1 MB at 640 px on VisDrone-val), whereas Tables~\ref{tab:main_eff} and~\ref{tab:app_timing} measure all ten frameworks under the isolated 200-image timing protocol with shared workspace allocation (50.7 ms / 1391 MB for SP-640).}}
\label{tab:app_sweep}
\footnotesize
\setlength{\tabcolsep}{6pt}
\begin{tabular}{@{}lrrrrrr@{}}
\toprule
Dataset & Input Size & $\mathrm{AP}@500$ & $\ap{s}$ & $\ap{l}$ & Mean Lat (ms) & Peak VRAM (MB) \\
\midrule
\multirow{6}{*}{\textbf{VisDrone-val} (548)}
 & 640 & 16.08 & 6.10 & \textbf{64.78} & 51.9 & 597.1 \\
 & 1280 & 23.94 & 13.65 & 63.04 & 147.6 & 790.9 \\
 & 1536 & 25.06 & 15.01 & 60.86 & 227.4 & 900.0 \\
 & 1920 & 25.09 & 15.84 & 60.09 & 343.7 & 1112.4 \\
 & 2048 & \textbf{25.32} & \textbf{16.54} & 59.35 & 372.8 & 1189.3 \\
 & 2560 & 24.76 & 16.35 & 58.24 & 613.4 & 1557.9 \\
\midrule
\multirow{6}{*}{\textbf{FLIR Thermal} (1,144)}
 & 640 & 25.10 & 12.36 & \textbf{56.60} & 60.5 & 642.6 \\
 & 1280 & \textbf{26.86} & \textbf{15.87} & 55.02 & 203.6 & 977.1 \\
 & 1536 & 25.66 & 15.37 & 50.46 & 295.3 & 1180.3 \\
 & 1920 & 21.52 & 13.55 & 42.70 & 454.9 & 1531.9 \\
 & 2048 & 21.92 & 13.81 & 48.10 & 518.0 & 1690.1 \\
 & 2560 & 17.71 & 12.30 & 30.27 & 794.6 & 2307.2 \\
\midrule
\multirow{6}{*}{\textbf{AI-TOD v2} (2,804)}
 & 640 & 1.53 & 1.75 & 0.00 & 143.0 & 669.6 \\
 & 1280 & 2.73 & 2.84 & 0.00 & 523.2 & 1084.7 \\
 & 1536 & 2.88 & 2.88 & 0.00 & 752.1 & 1331.7 \\
 & 1920 & 3.09 & \textbf{3.15} & 0.00 & 1178.1 & 1778.5 \\
 & 2048 & 3.28 & 3.07 & 0.00 & 1333.0 & 1696.9 \\
 & 2560 & \textbf{3.40} & 2.89 & 0.00 & 2075.3 & 2357.5 \\
\midrule
\multirow{6}{*}{\textbf{KITTI} (7,481)}
 & 640 & 27.76 & 15.43 & 38.15 & 50.1 & 578.7 \\
 & 1280 & \textbf{30.31} & \textbf{16.82} & \textbf{38.97} & 123.1 & 709.9 \\
 & 1536 & 29.81 & 16.35 & 38.54 & 148.0 & 778.4 \\
 & 1920 & 29.31 & 15.64 & 38.14 & 237.4 & 925.7 \\
 & 2048 & 29.40 & 15.89 & 37.81 & 248.8 & 977.1 \\
 & 2560 & 28.53 & 15.58 & 36.26 & 398.8 & 1226.0 \\
\midrule
\multirow{6}{*}{\textbf{MOT17Det} (5,316)}
 & 640 & 32.05 & 4.29 & 47.50 & 89.3 & 615.1 \\
 & 1280 & 35.21 & \textbf{8.31} & 50.06 & 313.1 & 872.0 \\
 & 1536 & \textbf{35.73} & 7.53 & \textbf{50.39} & 428.1 & 1023.3 \\
 & 1920 & 35.49 & 7.70 & 50.21 & 661.2 & 1300.2 \\
 & 2048 & 35.16 & 6.75 & 49.67 & 748.6 & 1404.7 \\
 & 2560 & 33.87 & 5.86 & 47.54 & 1158.8 & 1900.1 \\
\bottomrule
\end{tabular}
\end{table}

\subsection{Isolated Tesla T4 Latency, Memory, and Forward-Pass Profiles}

\begin{table}[H]
\centering
\renewcommand{\thetable}{B2a}
\caption{\textbf{Isolated single-GPU timing across all five evaluation benchmarks (200-image fixed subset, 10 warmup images, 3 timed repeats, explicit CUDA synchronization; $\mathrm{mean}\pm\mathrm{std}$ and P95 in ms/img, peak allocated GPU memory in MB).} \emph{Higher standard deviations on VisDrone-val and MOT17Det for adaptive and tiling methods (such as \yolf{}, \yolf{}-S, and \sahi{}-NMS) arise from actual image-to-image variations in resolution, tile counts, and candidate densities across the 200-image subset rather than measurement noise.}}
\label{tab:app_timing}
\footnotesize
\setlength{\tabcolsep}{4.8pt}
\begin{tabular}{@{}lrrrrrr@{}}
\toprule
 & \multicolumn{2}{c}{\textbf{VisDrone-val}} & \multicolumn{2}{c}{\textbf{FLIR Thermal}} & \multicolumn{2}{c}{\textbf{AI-TOD v2}} \\
\cmidrule(lr){2-3} \cmidrule(lr){4-5} \cmidrule(lr){6-7}
Framework & Mean $\pm$ Std & P95 / MB & Mean $\pm$ Std & P95 / MB & Mean $\pm$ Std & P95 / MB \\
\midrule
SP-640 & $50.7 \pm 2.6$ & 55.5 / 1391 & $59.6 \pm 1.3$ & 62.3 / 1415 & $140.4 \pm 1.8$ & 143.2 / 1439 \\
Ultralytics-Tile & $311.8 \pm 208.3$ & 653.0 / 2313 & $60.8 \pm 1.6$ & 63.9 / 1415 & $526.5 \pm 3.5$ & 532.0 / 1781 \\
\sahi{}-NMS & $363.6 \pm 188.2$ & 725.4 / 1705 & $71.6 \pm 4.8$ & 81.1 / 1682 & $687.4 \pm 12.1$ & 701.9 / 1705 \\
UC & $375.3 \pm 8.1$ & 390.1 / 1894 & $343.4 \pm 3.5$ & 349.9 / 1894 & $649.5 \pm 3.5$ & 655.7 / 1896 \\
\scahi{} & $435.1 \pm 229.7$ & 817.3 / 2362 & $132.2 \pm 7.6$ & 148.3 / 1427 & $678.0 \pm 17.2$ & 712.1 / 1845 \\
GOIS & $3396.7 \pm 2107.2$ & 7676.8 / 3340 & $811.6 \pm 185.8$ & 1097.7 / 2920 & $1443.5 \pm 952.9$ & 3294.0 / 3593 \\
\yolf{}-S & $458.1 \pm 280.9$ & 1022.4 / 1415 & $107.7 \pm 46.9$ & 197.3 / 757 & $368.2 \pm 57.4$ & 499.1 / 986 \\
\yolf{}-A & $541.6 \pm 189.1$ & 869.3 / 2127 & $218.9 \pm 39.9$ & 274.1 / 986 & $503.0 \pm 141.6$ & 785.3 / 1442 \\
\textbf{\yolf{}} & $604.6 \pm 209.5$ & 967.1 / 2127 & $219.5 \pm 39.5$ & 274.9 / 987 & $674.8 \pm 53.2$ & 774.1 / 1696 \\
\bottomrule
\end{tabular}

\vspace{0.6em}

\begin{tabular}{@{}lrrrrrr@{}}
\toprule
 & \multicolumn{3}{c}{\textbf{KITTI}} & \multicolumn{3}{c}{\textbf{MOT17Det}} \\
\cmidrule(lr){2-4} \cmidrule(lr){5-7}
Framework & Mean $\pm$ Std & P95 (ms) & VRAM (MB) & Mean $\pm$ Std & P95 (ms) & VRAM (MB) \\
\midrule
SP-640 & $47.0 \pm 2.4$ & 52.0 & 1363 & $58.8 \pm 2.2$ & 62.6 & 1391 \\
Ultralytics-Tile & $158.5 \pm 4.2$ & 166.7 & 1527 & $767.0 \pm 20.5$ & 796.8 & 2237 \\
\sahi{}-NMS & $227.2 \pm 13.0$ & 253.5 & 1658 & $829.5 \pm 64.3$ & 918.3 & 1705 \\
UC & $414.5 \pm 6.3$ & 426.4 & 1894 & $424.4 \pm 13.2$ & 451.7 & 1894 \\
\scahi{} & $225.8 \pm 18.0$ & 259.6 & 1555 & $969.3 \pm 47.4$ & 1071.1 & 2362 \\
GOIS & $1354.7 \pm 468.8$ & 2244.1 & 2919 & $6112.6 \pm 656.7$ & 7200.4 & 3340 \\
\yolf{}-S & $190.9 \pm 61.5$ & 283.6 & 871 & $1033.0 \pm 113.1$ & 1225.7 & 1448 \\
\yolf{}-A & $358.5 \pm 109.2$ & 649.7 & 1224 & $807.4 \pm 39.7$ & 878.7 & 1669 \\
\textbf{\yolf{}} & $361.5 \pm 109.5$ & 650.5 & 1223 & $773.3 \pm 52.3$ & 851.0 & 1669 \\
\bottomrule
\end{tabular}
\end{table}

\begin{table}[H]
\centering
\renewcommand{\thetable}{B2b}
\caption{\textbf{Mean forward-pass windows (patches/img) across full evaluation splits.} \emph{\sahi{}-NMS shares the same $640 \times 640$ ($\rho = 0.20$) tiling geometry plus one full-frame pass as \scahi{}.}}
\label{tab:app_patches}
\footnotesize
\setlength{\tabcolsep}{7pt}
\begin{tabular}{@{}lrrrrr@{}}
\toprule
Framework & VisDrone-val & FLIR Thermal & AI-TOD v2 & KITTI & MOT17Det \\
\midrule
SP-640 & 1.00 & 1.00 & 1.00 & 1.00 & 1.00 \\
Ultralytics-Tile & 5.19 & 1.00 & 4.00 & 3.00 & 6.90 \\
UC & 5.00 & 5.00 & 5.00 & 5.00 & 5.00 \\
\scahi{} / \sahi{}-NMS & 6.19 & 2.00 & 5.00 & 4.00 & 7.90 \\
\yolf{} ($K = 0$, coverage only) & 6.12 & 2.00 & 5.00 & 3.00 & 6.21 \\
\textbf{\yolf{} ($K = 8$, full schedule)} & 10.56 & 3.46 & 5.73 & 4.63 & 7.52 \\
\bottomrule
\end{tabular}
\end{table}

\begin{table}[H]
\centering
\renewcommand{\thetable}{B2c}
\caption{\textbf{Stage~3 per-image zoom allocation distribution ($K = 8$ cap) and offline VisDrone-val zoom-budget sweep ($K \in \{0, 2, 4, 6, 8\}$).} \emph{Top: Stage~3 zoom crop counts $k_i \in [0, 8]$ measured across all Stage~3 zoom windows (total passes sum from unrounded means alongside $1 + \text{Stage~2 Grid}$, matching Table~\ref{tab:app_patches}). Bottom: CPU offline evaluation over the first $K$ greedy zoom windows on the VisDrone-val coverage and zoom candidate set under both the full reconciliation pipeline (Stage~4 + Super-Gaussian GNMS + Base Trust; $26.23$ AP at $K=8$ under non-shifted coverage vs.\ $26.00$ boundary-shifted in Table~\ref{tab:main_acc}; $\mathrm{Full\ AP}_{50}$ reports class-pooled 101-point \texttt{evaluate\_ap} matching Table~\ref{tab:app_oracle}, whereas macro per-category $\mathrm{AP}_{50}$ spans $37.25\%\text{--}41.89\%$) and Table~\ref{tab:ablation_k}'s unfiltered baseline configuration (Stage~4 off, Base Trust off). Measured runtimes exist only at $K = 0$ ($422.5$\,ms) and $K = 8$ ($730.4$\,ms) in Table~\ref{tab:ablation_k}.}}
\label{tab:app_zoom_budget}
\footnotesize
\setlength{\tabcolsep}{6pt}
\resizebox{\textwidth}{!}{%
\begin{tabular}{@{}lrrrrrr@{}}
\toprule
Evaluation Split ($N$) & Stage~2 Grid & Mean Zoom & Median / Max & \% Frames $k = 0$ & \% Hit $K = 8$ & Total Passes ($1+\text{Grid}+\text{Zoom}$) \\
\midrule
VisDrone-val (548) & 5.12 & 4.45 & 4.0 / 8 & 4.38\% & 8.39\% & 10.56 \\
FLIR Thermal (1,144) & 1.00 & 1.46 & 1.0 / 3 & 5.94\% & 0.00\% & 3.46 \\
AI-TOD v2 (2,804) & 4.00 & 0.73 & 0.0 / 7 & 66.83\% & 0.00\% & 5.73 \\
KITTI (7,481) & 2.00 & 1.63 & 2.0 / 5 & 8.43\% & 0.00\% & 4.63 \\
MOT17Det (5,316) & 5.21 & 1.30 & 1.0 / 6 & 26.03\% & 0.00\% & 7.52 \\
\bottomrule
\end{tabular}}

\vspace{0.7em}

\resizebox{\textwidth}{!}{%
\begin{tabular}{@{}rrrrrrrr@{}}
\toprule
Zoom Budget $K$ & Mean Zoom & Patches/img & Full $\mathrm{AP}@500$ & Full $\mathrm{AP}_{50}$ & Full $\ap{s}$ & Full $\ap{l}$ & Unfiltered $\mathrm{AP}@500 / \ap{s}$ \\
\midrule
0 & 0.00 & 6.12 & 23.46 & 48.64 & 12.97 & \textbf{64.53} & 22.50 / 12.12 \\
2 & 1.88 & 8.00 & 25.69 & 51.84 & 16.23 & \textbf{64.53} & 24.40 / 14.69 \\
4 & 3.41 & 9.52 & 26.10 & 52.58 & 16.73 & 64.34 & \textbf{24.49} / \textbf{14.82} \\
6 & 4.19 & 10.30 & 26.18 & 53.00 & 16.85 & 64.30 & 24.34 / 14.81 \\
\textbf{8} & 4.45 & 10.56 & \textbf{26.23} & \textbf{53.03} & \textbf{16.89} & 64.28 & 24.36 / 14.79 \\
\bottomrule
\end{tabular}}
\end{table}

\clearpage
\subsection{Complete Controlled Fusion Comparison, \texorpdfstring{$2 \times 2 \times 2$}{2x2x2} Factorial, and Paired CIs (VisDrone-val and MOT17Det)}

\begin{table}[htbp]
\centering
\renewcommand{\thetable}{B3a}
\caption{\textbf{Complete offline evaluation of post-decode fusion rules on identical frozen external \sahi{} candidate pools: VisDrone-val ($548$ images, YOLOv8x, all metrics in \%).} \emph{Includes DAHI CMA-NMS ($\mathrm{IoU}=0.50$ default and $\mathrm{IoU}=0.40$ threshold-parity control) evaluated verbatim under a $10$\,px interior crop margin and $\mathrm{IoS} > 0.90$.}}
\label{tab:app_17rules}
\footnotesize
\setlength{\tabcolsep}{6.5pt}
\begin{tabular}{@{}lrrrrrrr@{}}
\toprule
Fusion Rule & $\mathrm{AP}@500$ & $\mathrm{AP}_{75}$ & $\ap{s}$ & $\ap{l}$ & $\mathrm{FSR}\,(\downarrow)$ & $\Delta\mathrm{AP}_{\mathrm{Dupe}}$ & $\Delta\mathrm{AP}_{\mathrm{Miss}}$ \\
\midrule
\multicolumn{8}{@{}l}{\emph{Standard \& External Mergers}} \\
\sahi{}-GreedyNMM ($\mathrm{IoS}=0.50$) & 17.97 & 17.21 & 9.89 & 56.44 & \textbf{3.2} & 0.14 & 27.91 \\
WBF ($\mathrm{IoU}=0.40$) & 20.24 & 20.23 & 11.77 & 53.00 & 19.7 & \textbf{0.01} & 23.84 \\
WBF ($\mathrm{IoU}=0.55$) & 20.50 & 21.15 & 11.36 & 56.90 & 24.6 & 0.27 & 21.29 \\
Cluster-DIoU & 21.28 & 20.94 & 11.17 & 57.34 & 24.2 & 0.18 & 23.03 \\
\sahi{}-NMS ($\mathrm{IoU}=0.50$) & 21.32 & 20.99 & 11.16 & 57.37 & 24.2 & 0.13 & 23.32 \\
\car{} ($\lambda=0.25$) & 21.45 & 21.49 & 11.53 & 59.59 & 19.1 & 0.02 & 24.83 \\
Standard NMS ($\mathrm{IoU}=0.40$) & 21.58 & 21.37 & 11.26 & 58.11 & 21.2 & 0.02 & 25.21 \\
DAHI CMA-NMS ($\mathrm{IoU}=0.40$) & 21.94 & 21.70 & 11.81 & 58.84 & 12.2 & \textbf{0.01} & 26.13 \\
DAHI CMA-NMS ($\mathrm{IoU}=0.50$) & 22.04 & 21.77 & 12.13 & 58.58 & 12.2 & 0.07 & 24.67 \\
NMW & 22.01 & 22.66 & 12.28 & 57.82 & 22.1 & 0.26 & 23.05 \\
Soft-NMS & 22.07 & 22.29 & 11.60 & 60.90 & 22.2 & 1.08 & \textbf{21.18} \\
PASI & 22.33 & 22.87 & 12.35 & 59.38 & 22.1 & 0.13 & 22.82 \\
Ultralytics-Cut & 23.33 & 23.48 & 12.83 & \textbf{64.23} & 10.2 & 0.09 & 24.85 \\
\midrule
\multicolumn{8}{@{}l}{\emph{\yolf{} Reconciliation Variants}} \\
Stage 4 + NMS & 23.18 & 23.33 & 12.77 & 63.92 & 9.4 & 0.02 & 26.18 \\
Stage 4 + Base Trust & \textbf{23.36} & \textbf{23.64} & \textbf{12.99} & 63.75 & 9.4 & 0.02 & 26.12 \\
\textbf{Full \yolf{} Reconciliation} \emph{(Super-Gaussian)} & 23.26 & 23.54 & 12.92 & 63.19 & 9.3 & 0.02 & 26.09 \\
GNMS (Projection) & 23.08 & 23.42 & 12.87 & 63.02 & 9.3 & 0.02 & 26.09 \\
GNMS + Guarded Containment & 23.08 & 23.42 & 12.87 & 63.02 & 9.2 & 0.02 & 26.11 \\
GNMS + Unguarded Containment & 23.03 & 23.36 & 12.84 & 62.91 & 8.6 & \textbf{0.01} & 26.87 \\
\bottomrule
\end{tabular}
\end{table}

\begin{table}[htbp]
\centering
\renewcommand{\thetable}{B3b}
\caption{\textbf{Complete offline evaluation of post-decode fusion rules on identical frozen external \sahi{} candidate pools: MOT17Det ($5{,}316$ frames, YOLOv8x, all metrics in \%).} \emph{Candidate set is restricted to person detections ($963{,}551$ boxes across $5{,}316$ frames), evaluating DAHI CMA-NMS under both $\mathrm{IoU}=0.50$ default and $\mathrm{IoU}=0.40$ threshold-parity controls ($10$\,px interior margin, $\mathrm{IoS} > 0.90$).}}
\label{tab:app_17rules_mot17}
\footnotesize
\setlength{\tabcolsep}{6.5pt}
\begin{tabular}{@{}lrrrrrrr@{}}
\toprule
Fusion Rule & $\mathrm{AP}@500$ & $\mathrm{AP}_{75}$ & $\ap{s}$ & $\ap{l}$ & $\mathrm{FSR}\,(\downarrow)$ & $\Delta\mathrm{AP}_{\mathrm{Dupe}}$ & $\Delta\mathrm{AP}_{\mathrm{Miss}}$ \\
\midrule
\multicolumn{8}{@{}l}{\emph{Standard \& External Mergers}} \\
\sahi{}-GreedyNMM ($\mathrm{IoS}=0.50$) & 23.69 & 20.78 & \textbf{5.68} & 33.93 & \textbf{25.8} & 1.21 & 30.95 \\
WBF ($\mathrm{IoU}=0.40$) & 23.52 & 19.93 & 3.94 & 33.42 & 68.4 & 0.99 & 21.60 \\
WBF ($\mathrm{IoU}=0.55$) & 22.82 & 20.76 & 3.73 & 32.76 & 69.3 & 1.92 & 15.74 \\
Cluster-DIoU & 21.32 & 17.44 & 3.60 & 29.22 & 66.1 & 2.28 & 16.29 \\
\sahi{}-NMS ($\mathrm{IoU}=0.50$) & 21.30 & 17.41 & 3.60 & 29.08 & 66.4 & 2.03 & 16.74 \\
DAHI CMA-NMS ($\mathrm{IoU}=0.40$) & 21.90 & 18.31 & 5.01 & 28.13 & 56.2 & 0.87 & 25.03 \\
DAHI CMA-NMS ($\mathrm{IoU}=0.50$) & 22.28 & 18.59 & 5.11 & 28.62 & 56.1 & 1.33 & 22.59 \\
\car{} ($\lambda=0.25$) & 26.54 & 23.87 & 5.63 & 38.38 & 61.6 & 0.48 & 22.37 \\
Standard NMS ($\mathrm{IoU}=0.40$) & 21.46 & 17.55 & 3.60 & 29.35 & 65.2 & 1.42 & 20.20 \\
NMW & 23.73 & 20.70 & 5.02 & 31.81 & 64.9 & 2.54 & 16.30 \\
Soft-NMS & 25.38 & 22.02 & 3.85 & 36.31 & 62.4 & 1.46 & \textbf{11.96} \\
PASI & 24.70 & 23.19 & 5.07 & 34.68 & 67.2 & 0.12 & 15.95 \\
Ultralytics-Cut & \textbf{33.44} & \textbf{32.91} & 5.32 & \textbf{48.16} & 48.2 & 0.04 & 21.88 \\
\midrule
\multicolumn{8}{@{}l}{\emph{\yolf{} Reconciliation Variants}} \\
Stage 4 + NMS & 33.03 & 32.56 & 5.30 & 47.60 & 48.0 & \textbf{0.01} & 24.11 \\
Stage 4 + Base Trust & 33.05 & 32.59 & 5.30 & 47.61 & 48.1 & \textbf{0.01} & 24.08 \\
\textbf{Full \yolf{} Reconciliation} \emph{(Super-Gaussian)} & 32.71 & 32.13 & 5.27 & 47.38 & 48.1 & \textbf{0.01} & 23.94 \\
GNMS (Projection) & 32.02 & 31.13 & 5.31 & 46.58 & 48.0 & \textbf{0.01} & 23.75 \\
GNMS + Guarded Containment & 31.63 & 31.08 & 5.10 & 46.53 & 44.8 & \textbf{0.01} & 26.25 \\
GNMS + Unguarded Containment & 31.60 & 31.09 & 5.15 & 46.36 & 43.2 & \textbf{0.01} & 26.80 \\
\bottomrule
\end{tabular}
\end{table}

Tables~\ref{tab:app_17rules} and~\ref{tab:app_17rules_mot17} show two consistent patterns across both aerial (VisDrone-val) and dense pedestrian (MOT17Det) candidate sets: (1) adding post-NMS containment suppression degrades AP on both benchmarks ($-0.18$ to $-0.23$ on VisDrone; $-1.08$ to $-1.11$ on MOT17Det) by deleting valid nested objects in crowds, validating disabling post-NMS containment; and (2) Ultralytics-Cut reaches $33.44$ here because the shared \sahi{} candidate set includes a full-frame global pass, whereas standalone Ultralytics-Tile (which omits global discovery) drops to $24.60$ AP on MOT17Det.

\begin{table}[htbp]
\centering
\renewcommand{\thetable}{B3c}
\caption{\textbf{Complete $2 \times 2 \times 2$ factorial ablation of Stage~4 ($\delta=2$\,px), Base Trust ($\tau_{\mathrm{trust}}=160$\,px), and Super-Gaussian GNMS ($\omega=0.50$) alongside 1,000-draw paired bootstrap 95\% CIs on identical frozen \sahi{} candidate sets.} \emph{VisDrone-val uses image-level resampling ($548$ images); MOT17Det uses sequence-clustered resampling ($7$ sequences, $5{,}316$ frames). Small $0.01\text{--}0.02$\,pp differences relative to Tables~\ref{tab:app_17rules}--\ref{tab:app_17rules_mot17} (e.g., $23.35$ vs.\ $23.36$ and $21.57$ vs.\ $21.58$ on VisDrone-val) reflect direct floating-point box matching prior to COCO JSON coordinate rounding.}}
\label{tab:app_factorial}
\footnotesize
\setlength{\tabcolsep}{4.2pt}
\begin{tabular}{@{}cccrrrrrrrr@{}}
\toprule
 & & & \multicolumn{4}{c}{\textbf{VisDrone-val (548 images)}} & \multicolumn{4}{c}{\textbf{MOT17Det (5,316 frames)}} \\
\cmidrule(lr){4-7} \cmidrule(lr){8-11}
Stage~4 & Base Trust & SG GNMS & $\mathrm{AP}@500$ & $\ap{s}$ & $\ap{l}$ & $\mathrm{FSR}\,(\downarrow)$ & $\mathrm{AP}@500$ & $\ap{s}$ & $\ap{l}$ & $\mathrm{FSR}\,(\downarrow)$ \\
\midrule
Off & Off & Off & 21.57 & 11.26 & 58.11 & 21.18 & 21.44 & 3.59 & 29.33 & 65.15 \\
Off & Off & On & 22.22 & 11.67 & 60.14 & 20.41 & 22.96 & 3.61 & 31.45 & 64.70 \\
Off & On & Off & 21.68 & 11.38 & 57.72 & 21.42 & 21.45 & 3.59 & 29.34 & 65.21 \\
Off & On & On & 22.29 & 11.67 & 60.77 & 20.41 & 25.79 & 3.61 & 37.56 & 64.64 \\
On & Off & Off & 23.18 & 12.77 & \textbf{63.93} & 9.38 & 33.03 & \textbf{5.30} & 47.60 & \textbf{48.03} \\
On & Off & On & 23.31 & 12.92 & 63.27 & \textbf{9.32} & 33.00 & 5.27 & \textbf{47.62} & 48.19 \\
On & On & Off & \textbf{23.35} & \textbf{12.99} & 63.76 & 9.41 & \textbf{33.05} & \textbf{5.30} & 47.61 & 48.08 \\
On & On & On & 23.26 & 12.92 & 63.19 & \textbf{9.32} & 32.71 & 5.27 & 47.37 & 48.11 \\
\bottomrule
\end{tabular}

\vspace{0.7em}

\resizebox{\textwidth}{!}{%
\begin{tabular}{@{}lll@{}}
\toprule
Paired Bootstrap Comparison ($1{,}000$ draws, $\Delta\mathrm{AP}@500$ in pp) & VisDrone-val ($95\%$ CI, $P(\Delta > 0)$) & MOT17Det ($95\%$ CI, $P(\Delta > 0)$) \\
\midrule
Full \yolf{} Reconciliation $-$ \sahi{}-NMS ($\mathrm{IoU}=0.50$) & $+1.94$ $[+1.42, +2.47]$ ($P=1.000$) & $+11.44$ $[+4.63, +20.92]$ ($P=1.000$) \\
Full \yolf{} Reconciliation $-$ DAHI CMA-NMS ($\mathrm{IoU}=0.50$) & $+1.21$ $[+0.72, +1.71]$ ($P=1.000$) & $+10.44$ $[+3.76, +21.38]$ ($P=1.000$) \\
Full \yolf{} Reconciliation $-$ DAHI CMA-NMS ($\mathrm{IoU}=0.40$) & $+1.32$ $[+0.90, +1.76]$ ($P=1.000$) & $+10.81$ $[+4.49, +21.64]$ ($P=1.000$) \\
Full \yolf{} Reconciliation $-$ Ultralytics-Cut & $-0.07$ $[-0.15, +0.02]$ ($P=0.095$) & $-0.73$ $[-1.07, -0.28]$ ($P=0.000$) \\
Full \yolf{} Reconciliation $-$ (Stage~4 + Base Trust) & $-0.10$ $[-0.19, -0.05]$ ($P=0.000$) & $-0.34$ $[-0.67, +0.02]$ ($P=0.082$) \\
(Stage~4 + Base Trust) $-$ Ultralytics-Cut & $+0.02$ $[-0.03, +0.13]$ ($P=0.904$) & $-0.39$ $[-0.51, -0.25]$ ($P=0.000$) \\
\bottomrule
\end{tabular}}
\end{table}

\FloatBarrier
\subsection{Complete Six-Split GNMS Kernel Confidence Intervals (\texorpdfstring{$K = 8$}{K = 8}) and Per-Split \texorpdfstring{$K = 0$}{K = 0} Breakdown}

\begin{table}[H]
\centering
\renewcommand{\thetable}{B4a}
\caption{\textbf{Paired 95\% bootstrap CIs ($\Delta\mathrm{AP}$ vs.\ unweighted $\omega = 0$, in \%; 1,000 draws, $K = 8$ candidate set) across all six splits under the isolated baseline configuration (\yolf{}, edge-clipped grid, Stage~4 off, Base Trust off).} \emph{Every directional centrality-based kernel (Centrality, Super-Gaussian, Projection, and Corridor) yields intervals above zero across VisDrone-dev, VisDrone-val, FLIR Thermal, KITTI, and MOT17Det.}}
\label{tab:app_ci}
\resizebox{\textwidth}{!}{%
\begin{tabular}{@{}lllllll@{}}
\toprule
Kernel (6-Split $K=8$ Rank) & VisDrone-dev & VisDrone-val & FLIR Thermal & AI-TOD v2 & KITTI & MOT17Det \\
\midrule
Corridor (1) & $[+0.30, +0.47]$ & $[+0.14, +0.50]$ & $[+0.22, +0.94]$ & $[-0.04, +0.06]$ & $[+1.39, +1.92]$ & $[+4.18, +4.50]$ \\
Projection (2) & $[+0.33, +0.49]$ & $[+0.26, +1.01]$ & $[+0.20, +0.91]$ & $[-0.04, +0.06]$ & $[+1.59, +2.13]$ & $[+1.86, +2.06]$ \\
\textbf{Super-Gaussian} \emph{(Selected)} (3) & $\mathbf{[+0.35, +0.51]}$ & $\mathbf{[+0.31, +1.08]}$ & $[+0.15, +0.86]$ & $[-0.02, +0.09]$ & $[+1.37, +1.87]$ & $[+1.13, +1.31]$ \\
Centrality (4) & $[+0.32, +0.48]$ & $[+0.21, +0.63]$ & $[+0.12, +0.85]$ & $[-0.04, +0.06]$ & $[+1.23, +1.79]$ & $[+1.33, +1.53]$ \\
Inner-Edge CDF (5) & $[+0.25, +0.38]$ & $[+0.15, +0.90]$ & $[-0.10, +0.66]$ & $[-0.03, +0.06]$ & $[+0.87, +1.43]$ & $[+0.69, +0.89]$ \\
Gaussian Mass (6) & $[+0.08, +0.15]$ & $[-0.19, +0.22]$ & $[-0.40, -0.05]$ & $[-0.03, +0.00]$ & $[+0.31, +0.81]$ & $[+0.11, +0.28]$ \\
\bottomrule
\end{tabular}}
\end{table}

\begin{table}[H]
\centering
\renewcommand{\thetable}{B4b}
\caption{\textbf{Complete per-split $K = 0$ (no-zoom coverage) kernel evaluation ($\mathrm{AP}@500$ in \%) across all six splits.} \emph{Super-Gaussian ranks first outright on four of the six splits (VisDrone-dev, VisDrone-val, AI-TOD v2, and KITTI) and ties for first on FLIR Thermal ($24.59$ AP) under the coverage-only candidate set, confirming agreement with $K = 8$.}}
\label{tab:app_k0}
\resizebox{\textwidth}{!}{%
\begin{tabular}{@{}lrrrrrrrr@{}}
\toprule
Kernel & VisDrone-dev & VisDrone-val & FLIR Thermal & AI-TOD v2 & KITTI & MOT17Det & $K=0$ Mean & $K=8$ Mean \\
\midrule
Unweighted ($\omega=0$) & 8.87 & 21.85 & 24.59 & 2.11 & 29.47 & 23.55 & 18.41 & 18.14 \\
Gaussian Mass & 8.97 & 22.24 & 24.57 & 2.11 & 29.76 & 24.33 & 18.66 & 18.26 \\
Inner-Edge CDF & 9.02 & 22.49 & 24.57 & 2.12 & 29.23 & 24.80 & 18.70 & 18.64 \\
Centrality & 9.06 & 22.45 & \textbf{24.59} & 2.12 & 29.45 & 25.11 & 18.80 & 18.84 \\
\textbf{Super-Gaussian} \emph{(Selected)} & \textbf{9.08} & \textbf{22.50} & \textbf{24.59} & \textbf{2.13} & \textbf{29.84} & 24.73 & 18.81 & 18.88 \\
Projection & 9.06 & 22.45 & \textbf{24.59} & 2.12 & 29.45 & 25.34 & 18.83 & 19.04 \\
Corridor & 9.05 & 22.36 & \textbf{24.59} & 2.11 & 29.27 & \textbf{27.52} & \textbf{19.15} & \textbf{19.36} \\
\bottomrule
\end{tabular}}
\end{table}

\subsection{Stage~5 Sensitivity Analysis (\texorpdfstring{$\omega$ and $\tau_{\mathrm{trust}}$}{omega and tau\_trust})}
\label{app:sensitivity}

To study parameter sensitivity across domains, Table~\ref{tab:app_sens} sweeps the geometric mixing weight across $\omega \in \{0.00, 0.25, 0.50, \allowbreak 0.75, 1.00\}$ (at $\tau_{\mathrm{trust}} = 160$\,px) and the Base Trust cutoff across $\tau_{\mathrm{trust}} \in \{96, 128, 160, \allowbreak 192, 256\}$\,px (at $\omega = 0.50$). This sweep evaluates the full-split \yolf{} $K = 8$ multi-view candidate sets (full-frame discovery, $640 \times 640$ non-shifted $\rho = 0.20$ coverage grid, and $320$\,px zoom crops; $548$, $5{,}316$, $7{,}481$, and $1{,}144$ images respectively) using the selected Super-Gaussian kernel with Stage~4 filtering active and post-NMS containment disabled. Under these exact candidate sets, the default setting ($\omega = 0.50$, $\tau_{\mathrm{trust}} = 160$\,px) matches Table~\ref{tab:main_acc} on FLIR Thermal ($26.32$) and stays within $0.23$\,pp on VisDrone-val ($26.23$ vs.\ $26.00$), $0.19$\,pp on KITTI ($30.57$ vs.\ $30.38$), and $2.05$\,pp on MOT17Det ($31.71$ vs.\ $33.76$ under non-shifted vs.\ boundary-shifted grid tiles). Setting $\omega = 0.00$ disables geometric modulation and recovers confidence-ranked NMS after Stage~4 filtering, whereas varying $\tau_{\mathrm{trust}}$ adjusts only the Base Trust eligibility of full-frame discovery detections while tile and zoom candidates keep their source-window GNMS weights.

\begin{table}[H]
\centering
\renewcommand{\thetable}{B5}
\caption{\textbf{Stage~5 sensitivity to $\omega$ and $\tau_{\mathrm{trust}}$ under the selected Super-Gaussian kernel across full evaluation splits ($\mathrm{AP}@500 / \ap{s} / \ap{l} / \mathrm{FSR}$ in \%, YOLOv8x, Stage~4 active, non-shifted coverage + zoom candidate sets).} \emph{Selected operating defaults ($\omega = 0.50$, $\tau_{\mathrm{trust}} = 160$\,px) highlighted in \textbf{bold}.}}
\label{tab:app_sens}
\resizebox{\textwidth}{!}{%
\begin{tabular}{@{}llllll@{}}
\toprule
Sweep Axis & Value & VisDrone-val (548) & MOT17Det (5,316) & KITTI (7,481) & FLIR Thermal (1,144) \\
 & & ($\mathrm{AP} / \ap{s} / \ap{l} / \mathrm{FSR}$) & ($\mathrm{AP} / \ap{s} / \ap{l} / \mathrm{FSR}$) & ($\mathrm{AP} / \ap{s} / \ap{l} / \mathrm{FSR}$) & ($\mathrm{AP} / \ap{s} / \ap{l} / \mathrm{FSR}$) \\
\midrule
\multirow{5}{*}{\textbf{GNMS Weight $\omega$} ($\tau_{\mathrm{trust}}=160$\,px)}
 & 0.00 & 26.27 / 16.83 / 64.43 / 8.91 & 29.12 / 8.09 / 38.76 / 48.34 & 30.52 / 18.48 / 38.09 / 14.64 & 26.47 / 15.07 / 53.82 / 13.96 \\
 & 0.25 & 26.32 / 16.90 / 64.19 / 8.87 & 31.22 / 8.09 / 42.76 / 47.37 & 30.61 / 18.34 / 39.00 / 14.53 & 26.31 / 15.04 / 53.75 / 14.05 \\
 & \textbf{0.50} & \textbf{26.23 / 16.89 / 64.28 / 8.88} & \textbf{31.71 / 8.07 / 43.98 / 47.09} & \textbf{30.57 / 18.15 / 39.18 / 14.58} & \textbf{26.32 / 15.08 / 53.74 / 14.03} \\
 & 0.75 & 26.19 / 16.86 / 64.16 / 8.83 & 31.92 / 8.02 / 44.42 / 47.06 & 30.51 / 17.99 / 39.23 / 14.67 & 26.34 / 15.09 / 53.74 / 14.16 \\
 & 1.00 & 26.10 / 16.72 / 64.08 / 8.85 & 32.02 / 7.98 / 44.60 / 47.20 & 30.51 / 17.67 / 39.36 / 14.71 & 26.34 / 15.09 / 53.73 / 14.11 \\
\midrule
\multirow{5}{*}{\textbf{Base Trust $\tau_{\mathrm{trust}}$} ($\omega=0.50$)}
 & 96 px & 26.16 / 16.89 / 63.90 / 8.88 & 31.96 / 8.07 / 44.61 / 47.03 & 30.60 / 18.15 / 39.18 / 14.59 & 26.37 / 15.08 / 53.96 / 14.04 \\
 & 128 px & 26.20 / 16.89 / 64.10 / 8.88 & 31.92 / 8.07 / 44.46 / 47.03 & 30.58 / 18.15 / 39.20 / 14.58 & 26.36 / 15.08 / 53.95 / 14.03 \\
 & \textbf{160 px} & \textbf{26.23 / 16.89 / 64.28 / 8.88} & \textbf{31.71 / 8.07 / 43.98 / 47.09} & \textbf{30.57 / 18.15 / 39.18 / 14.58} & \textbf{26.32 / 15.08 / 53.74 / 14.03} \\
 & 192 px & 26.23 / 16.89 / 63.89 / 8.88 & 31.71 / 8.07 / 43.90 / 47.07 & 30.47 / 18.15 / 38.81 / 14.59 & 26.31 / 15.08 / 53.75 / 14.02 \\
 & 256 px & 26.25 / 16.89 / 63.80 / 8.88 & 32.12 / 8.07 / 44.53 / 47.08 & 30.31 / 18.15 / 38.19 / 14.60 & 26.33 / 15.08 / 53.84 / 14.02 \\
\bottomrule
\end{tabular}}
\end{table}

Across $\tau_{\mathrm{trust}} \in [96, 256]$\,px, $\mathrm{AP}@500$ varies by at most $0.09$ points on VisDrone-val, $0.29$ on KITTI, $0.05$ unrounded ($0.06$ from rounded cells) on FLIR Thermal, and $0.41$ on MOT17Det ($\ap{s}$ does not change with $\tau_{\mathrm{trust}}$ on any of the four splits). Geometric weighting ($\omega > 0$) lifts MOT17Det $\ap{l}$ by $+4.00$ to $+5.84$ points ($38.76 \rightarrow 42.76\text{--}44.60$) and $\mathrm{AP}@500$ by $+2.09$ to $+2.89$ points unrounded ($+2.10$ to $+2.90$ from rounded cells), and drops FSR from $48.34\%$ to $47.06\%\text{--}47.37\%$. Setting $\omega = 0.50$ balances large-object protection against small-target recall without per-domain tuning.

\section{Fine-Grained Seam, Scale, and Oracle Diagnostics}
\label{app:c}

\subsection{Full-Split Raw Fragment Counts, Excess Tiling FSR, and Seam-Proximity Validation}

To verify that FSR drops come from removing fragments rather than inflating the false-positive denominator, Table~\ref{tab:app_fsr} lists raw counts alongside excess tiling fragmentation ($\Delta\mathrm{FSR}_{\mathrm{tile}} = \mathrm{FSR}_{\mathrm{method}} - \mathrm{FSR}_{\mathrm{SP-640}}$) on all five benchmarks. Table~\ref{tab:app_seam_prox} traces every flagged fragment on frozen \sahi{} box sets back to its source pass and seam distance.

\begin{table}[H]
\centering
\renewcommand{\thetable}{C1}
\caption{\textbf{Full-split Fragment Survival Rate (FSR, \%), raw counts (fragment / high-conf FP, $s \ge 0.25$), and Excess Tiling Fragmentation ($\Delta\mathrm{FSR}_{\mathrm{tile}}$ vs.\ SP-640, pp) under frozen YOLOv8x.} \emph{$\Delta\mathrm{FSR}_{\mathrm{tile}}$ and fragment ratios are computed from unrounded values.}}
\label{tab:app_fsr}
\resizebox{\textwidth}{!}{%
\begin{tabular}{@{}llllll@{}}
\toprule
Dataset & SP-640 FSR (frag / FP) & \sahi{}-NMS FSR (frag / FP) & \textbf{\yolf{}} FSR (frag / FP) & Excess $\Delta\mathrm{FSR}_{\mathrm{tile}}$ (\sahi{} / \yolf{}) & Raw Count (\sahi{} $\rightarrow$ \yolf{}) \\
\midrule
VisDrone-val (548) & 7.41\% (223 / 3,011) & 23.34\% (1,693 / 7,254) & \textbf{8.72\%} (552 / 6,329) & $+15.93$ / $\mathbf{+1.32}$\,pp & \textbf{3.07$\times$ fewer} \\
FLIR Thermal (1,144) & 11.73\% (116 / 989) & 12.18\% (113 / 928) & 14.03\% (194 / 1,383) & $+0.45$ / $+2.30$\,pp & 1.72$\times$ more \emph{(zoom recall)} \\
AI-TOD v2 (2,804) & 4.94\% (24 / 486) & 6.72\% (97 / 1,444) & \textbf{3.70\%} (46 / 1,244) & $+1.78$ / $\mathbf{-1.24}$\,pp & \textbf{2.11$\times$ fewer} \\
KITTI (7,481) & 19.49\% (4,135 / 21,212) & 21.68\% (9,789 / 45,148) & \textbf{14.54\%} (6,063 / 41,699) & $+2.19$ / $\mathbf{-4.95}$\,pp & \textbf{1.61$\times$ fewer} \\
MOT17Det (5,316) & 45.34\% (5,452 / 12,024) & 65.86\% (38,552 / 58,539) & \textbf{44.79\%} (12,892 / 28,785) & $+20.51$ / $\mathbf{-0.56}$\,pp & \textbf{2.99$\times$ fewer} \\
\bottomrule
\end{tabular}}
\end{table}

\begin{table}[H]
\centering
\renewcommand{\thetable}{C1b}
\caption{\textbf{Seam-proximity attribution of FSR-flagged fragments on identical frozen \sahi{} candidate pools (YOLOv8x, $s \ge 0.25$).} \emph{Reports total flagged fragments, percentage originating from tiled passes (vs.\ full-frame discovery), and percentage of tile-origin fragments whose box edge or center lies within $\le 32$\,px or $\le 64$\,px of an internal tile seam. Adding Stage~4 + Base Trust directly isolates Super-Gaussian GNMS's near-seam effect ($11.4\% \rightarrow 5.8\%$ on VisDrone-val; $12.7\% \rightarrow 7.1\%$ on MOT17Det).}}
\label{tab:app_seam_prox}
\footnotesize
\setlength{\tabcolsep}{5pt}
\resizebox{\textwidth}{!}{%
\begin{tabular}{@{}lrrrrrrr@{}}
\toprule
Dataset & Method & Total Frags & Tiled (\%) & Global (\%) & Edge $\le 32$\,px & Edge $\le 64$\,px & Center $\le 32$ / $\le 64$\,px \\
\midrule
\multirow{5}{*}{\textbf{VisDrone-val}}
 & \sahi{}-NMS ($\mathrm{IoU}=0.50$) & 1,721 & 92.8\% & 7.2\% & 78.4\% & 81.0\% & 71.5\% / 79.1\% \\
 & DAHI CMA-NMS ($\mathrm{IoU}=0.50$) & 699 & 82.4\% & 17.6\% & 41.1\% & 48.3\% & 34.7\% / 44.6\% \\
 & Ultralytics-Cut & 524 & 76.3\% & 23.7\% & 11.8\% & 22.8\% & 6.0\% / 18.8\% \\
 & Stage~4 + Base Trust \emph{(no GNMS)} & 459 & 88.0\% & 12.0\% & 11.4\% & 20.8\% & 5.7\% / 17.1\% \\
 & \textbf{Full \yolf{} Reconciliation} & \textbf{458} & 83.2\% & 16.8\% & \textbf{5.8\%} & \textbf{10.2\%} & \textbf{3.4\% / 8.7\%} \\
\midrule
\multirow{5}{*}{\textbf{MOT17Det}}
 & \sahi{}-NMS ($\mathrm{IoU}=0.50$) & 38,635 & 93.8\% & 6.2\% & 73.7\% & 77.3\% & 31.7\% / 54.6\% \\
 & DAHI CMA-NMS ($\mathrm{IoU}=0.50$) & 21,662 & 93.7\% & 6.3\% & 48.4\% & 54.8\% & 18.4\% / 35.2\% \\
 & Ultralytics-Cut & 14,140 & 81.1\% & 18.9\% & 13.6\% & 25.7\% & 2.4\% / 15.6\% \\
 & Stage~4 + Base Trust \emph{(no GNMS)} & 13,653 & 87.6\% & 12.4\% & 12.7\% & 24.1\% & 2.3\% / 14.9\% \\
 & \textbf{Full \yolf{} Reconciliation} & \textbf{13,576} & 84.5\% & 15.5\% & \textbf{7.1\%} & \textbf{17.3\%} & \textbf{1.1\% / 9.7\%} \\
\bottomrule
\end{tabular}}
\end{table}

\begin{table}[H]
\centering
\renewcommand{\thetable}{C1c}
\caption{\textbf{Stage~4 removal-precision and alternative-view GT recovery audit (YOLOv8x, $\delta=2$\,px, $\mathrm{IoU}\ge 0.50$).} \emph{Top: total Stage~4 deletions across all candidates ($s \ge 0.01$) and confident detections ($s \ge 0.25$), non-GT (removal precision, $\%$ with max GT $\mathrm{IoU} < 0.50$) vs.\ GT-matching deletions, unique GT objects touched by a deleted box, GTs retaining an alternative surviving candidate in the Stage~4-kept pool (and surviving in reconciled Full \yolf{} predictions), and net unrecovered GT loss from the pool. Bottom: COCO scale breakdown (small $<32^2$, medium $32^2\text{--}96^2$, large $>96^2$\,px) on the frozen \sahi{} candidate pools.}}
\label{tab:app_stage4_cost}
\resizebox{\textwidth}{!}{%
\begin{tabular}{@{}lrrrrrrr@{}}
\toprule
Candidate Pool (GTs) & Deleted ($s \ge 0.01$ / crop\%) & Non-GT / GT-match & $s \ge 0.25$ Del (Non-GT\%) & Touched GTs & Alt-View Kept & Final Reconciled Kept & Net Pool Loss (\% GTs) \\
\midrule
\sahi{} VisDrone-val (35,207) & 17,911 (11.9\%) & 14,567 (81.3\%) / 3,344 & 5,471 (58.2\%) & 2,054 & 1,984 (96.6\%) & 1,936 (94.3\%) & 70 (0.20\%) \\
\sahi{} MOT17Det (112,297) & 251,854 (32.8\%) & 212,648 (84.4\%) / 39,206 & 72,194 (55.4\%) & 23,509 & 22,979 (97.7\%) & 22,404 (95.3\%) & 530 (0.47\%) \\
\yolf{} Stage-A VisDrone (35,207)$^\dagger$ & 35,221 (15.8\%) & 28,856 (81.9\%) / 6,365 & 9,731 (56.3\%) & 4,487 & 4,359 (97.1\%) & --- & 128 (0.36\%) \\
\bottomrule
\end{tabular}}

\vspace{0.45em}
\resizebox{\textwidth}{!}{%
\begin{tabular}{@{}llrrrrrr@{}}
\toprule
\sahi{} Pool & Scale Stratum & Scale GTs & Touched GTs & Alt-View Kept & Final Reconciled Kept & Net Pool Loss (\% Stratum GTs) & $s \ge 0.25$ Del (GT / Non-GT) \\
\midrule
\multirow{3}{*}{\textbf{VisDrone-val}}
 & Small ($<32^2$\,px) & 24,714 & 772 & 723 (93.7\%) & 691 (89.5\%) & 49 (0.20\%) & 504 / 1,576 \\
 & Medium ($32^2\text{--}96^2$\,px) & 9,557 & 1,054 & 1,035 (98.2\%) & 1,019 (96.7\%) & 19 (0.20\%) & 1,432 / 1,452 \\
 & Large ($>96^2$\,px) & 936 & 228 & 226 (99.1\%) & 226 (99.1\%) & 2 (0.21\%) & 351 / 156 \\
\midrule
\multirow{3}{*}{\textbf{MOT17Det}}
 & Small ($<32^2$\,px) & 3,861 & 173 & 156 (90.2\%) & 147 (85.0\%) & 17 (0.44\%) & 68 / 3,330 \\
 & Medium ($32^2\text{--}96^2$\,px) & 59,937 & 5,913 & 5,640 (95.4\%) & 5,294 (89.5\%) & 273 (0.46\%) & 5,780 / 19,256 \\
 & Large ($>96^2$\,px) & 48,499 & 17,423 & 17,183 (98.6\%) & 16,963 (97.4\%) & 240 (0.49\%) & 26,349 / 17,411 \\
\bottomrule
\end{tabular}}
\end{table}

\noindent{\footnotesize $^\dagger$\yolf{} Stage-A VisDrone-val ($260{,}792$ total, $222{,}930$ crop candidates under cached edge-clipped grid + Stage~3 zoom) comprises $34{,}681$ $2$\,px border cuts plus $540$ zoom $>160$\,px cuts.}

Across all four multi-tile benchmarks (VisDrone-val, AI-TOD v2, KITTI, and MOT17Det), \yolf{} cuts raw surviving fragments by $1.61\times$ to $3.07\times$ vs.\ \sahi{}-NMS. It eliminates the positive excess tiling fragmentation seen under uniform slicing ($+15.93$\,pp $\rightarrow +1.32$\,pp on VisDrone-val; $+20.51$\,pp $\rightarrow -0.56$\,pp on MOT17Det relative to SP-640's $45.34\%$ interior crowd-nesting baseline). Tracing source windows on frozen \sahi{} boxes confirms that FSR captures real seam cuts rather than crowd nesting alone: under \sahi{}-NMS, $92.8\%$ (VisDrone-val) and $93.8\%$ (MOT17Det) of flagged fragments come from tiled passes, and $78.4\%$ / $73.7\%$ of those sit within $\le 32$\,px of an internal tile seam. Table~\ref{tab:app_seam_prox} isolates Stage~4 + Base Trust ($11.4\%$ / $12.7\%$ within $32$\,px) from Full \yolf{} Reconciliation ($5.8\%$ / $7.1\%$), showing that Super-Gaussian GNMS halves the remaining near-seam tile share while cutting total fragments to $458$ and $13{,}576$. Table~\ref{tab:app_stage4_cost} further verifies that Stage~4 removes mostly non-GT boxes ($81.3\%$--$84.4\%$ of all deleted boxes; $55.4\%$--$58.2\%$ at $s \ge 0.25$), while overlapping views preserve $96.6\%$--$97.7\%$ of touched GTs and cap net candidate-pool GT losses at $0.20\%$--$0.47\%$. On compact $640 \times 512$ FLIR Thermal, \sahi{}-NMS uses almost a single tile, so \yolf{}'s $320$\,px zoom crops raise raw fragments from $113$ to $194$ alongside $+2.79\,\ap{s}$ and $+1.66$ AP gains.

\subsection{Scale-Stratified Diagnostics Across \texorpdfstring{$\tau_{\mathrm{trust}} = 160$\,px}{tau\_trust = 160 px}}

\begin{table}[H]
\centering
\renewcommand{\thetable}{C2}
\caption{\textbf{Scale-binned $\mathrm{AP}_{50} / \mathrm{Recall} / \mathrm{Precision}$ (\%) across all five datasets (YOLOv8x), stratified relative to the Base Trust scale threshold $\tau_{\mathrm{trust}} = 160$\,px.} \emph{The $> 160$\,px bins contain objects eligible for full Base Trust anchoring when detected in the global discovery pass, whereas tile and zoom candidates retain GNMS weighting. AI-TOD v2 contains zero ground-truth objects above $160$\,px.}}
\label{tab:app_scalebins}
\resizebox{\textwidth}{!}{%
\begin{tabular}{@{}lllllll@{}}
\toprule
Dataset & Method & $< 32$\,px & $32\text{--}80$\,px & $80\text{--}160$\,px & $160\text{--}320$\,px \emph{(BT-elig.)} & $> 320$\,px \emph{(BT-elig.)} \\
\midrule
\multirow{3}{*}{\textbf{VisDrone-val}}
 & SP-640 & 11.2 / 28.4 / \textbf{28.2} & 33.5 / 67.0 / 36.7 & 61.7 / 88.8 / \textbf{52.0} & \textbf{85.5} / 94.5 / \textbf{51.2} & 95.6 / 100.0 / \textbf{13.0} \\
 & \sahi{}-NMS & 21.8 / 52.6 / 22.1 & 46.8 / \textbf{79.7} / 32.8 & 61.9 / \textbf{91.9} / 42.3 & 79.5 / \textbf{95.6} / 34.0 & \textbf{96.7} / 100.0 / 6.9 \\
 & \textbf{\yolf{}} & \textbf{29.0} / \textbf{59.4} / 24.5 & \textbf{51.3} / 79.4 / \textbf{39.1} & \textbf{67.6} / 91.8 / 50.8 & 83.0 / 94.8 / 49.4 & 96.2 / 100.0 / 11.1 \\
\midrule
\multirow{3}{*}{\textbf{FLIR Thermal}}
 & SP-640 & 17.4 / 57.3 / 24.7 & 48.4 / 91.7 / 35.4 & \textbf{64.1} / 91.6 / 47.6 & \textbf{66.0} / \textbf{85.6} / 51.7 & 79.5 / 57.9 / 11.2 \\
 & \sahi{}-NMS & 17.5 / 55.2 / \textbf{29.4} & 48.4 / 90.6 / \textbf{45.9} & 63.4 / 90.9 / \textbf{55.8} & 65.8 / 85.1 / 57.1 & 79.5 / 57.9 / 14.1 \\
 & \textbf{\yolf{}} & \textbf{22.3} / \textbf{65.3} / 23.8 & \textbf{48.7} / \textbf{91.9} / 41.1 & \textbf{64.1} / \textbf{92.2} / 51.2 & 64.9 / 84.2 / \textbf{57.4} & 79.5 / 57.9 / \textbf{14.3} \\
\midrule
\multirow{3}{*}{\textbf{AI-TOD v2}}
 & SP-640 & 3.6 / 5.5 / \textbf{27.9} & 23.4 / 22.8 / \textbf{9.0} & \textbf{27.9} / 22.7 / \textbf{0.8} & n/a (0 GT) & n/a (0 GT) \\
 & \sahi{}-NMS & 4.5 / \textbf{9.5} / 21.0 & 24.2 / 27.4 / 5.3 & 27.3 / 24.2 / 0.4 & n/a (0 GT) & n/a (0 GT) \\
 & \textbf{\yolf{}} & \textbf{6.0} / \textbf{9.5} / 23.8 & \textbf{27.9} / \textbf{28.1} / 6.9 & \textbf{27.9} / \textbf{27.3} / 0.6 & n/a (0 GT) & n/a (0 GT) \\
\midrule
\multirow{3}{*}{\textbf{KITTI}}
 & SP-640 & 25.6 / 89.2 / \textbf{3.8} & 41.1 / 85.6 / 19.5 & 59.5 / \textbf{83.6} / 49.2 & 58.9 / \textbf{86.7} / \textbf{74.5} & 45.0 / 95.0 / \textbf{79.0} \\
 & \sahi{}-NMS & 22.0 / 93.5 / 1.6 & 46.5 / \textbf{86.9} / 16.3 & 58.8 / 82.7 / 42.6 & 58.3 / 85.8 / 65.4 & 45.9 / \textbf{95.4} / 71.5 \\
 & \textbf{\yolf{}} & \textbf{26.7} / \textbf{94.4} / 1.8 & \textbf{47.4} / 86.4 / \textbf{20.9} & \textbf{61.6} / 80.9 / \textbf{51.4} & \textbf{59.4} / 84.5 / 72.7 & \textbf{46.4} / 95.3 / 72.1 \\
\midrule
\multirow{3}{*}{\textbf{MOT17Det}}
 & SP-640 & 1.2 / 33.6 / \textbf{0.9} & 27.8 / 55.7 / \textbf{14.9} & 42.2 / 59.5 / 35.9 & 74.4 / 80.2 / 67.9 & \textbf{80.5} / \textbf{85.1} / \textbf{68.9} \\
 & \sahi{}-NMS & 2.5 / 64.9 / 0.2 & 22.9 / \textbf{71.7} / 7.7 & 36.1 / \textbf{64.6} / 22.4 & 63.4 / \textbf{81.5} / 52.4 & 54.7 / 82.6 / 38.8 \\
 & \textbf{\yolf{}} & \textbf{2.8} / \textbf{66.4} / 0.2 & \textbf{34.6} / 68.9 / 12.2 & \textbf{43.3} / 61.4 / \textbf{37.1} & \textbf{76.6} / 80.3 / \textbf{76.6} & 79.1 / 83.8 / 68.8 \\
\bottomrule
\end{tabular}}
\end{table}

\subsection{Candidate-Pool Oracle Headroom and Truncation Diagnostics}

To separate post-decode merging limits from detector recall ceilings, Table~\ref{tab:app_oracle} reports candidate-pool oracle ceilings alongside fused $\mathrm{AP}_{50}$ on all six splits.

\begin{table}[H]
\centering
\renewcommand{\thetable}{C3}
\caption{\textbf{Candidate-pool oracle ceilings vs.\ fused $\mathrm{AP}_{50}$ (\%, YOLOv8x, isolated Super-Gaussian $K = 8$ baseline configuration).} \emph{Pool Max Recall measures the micro-averaged fraction of all ground-truth boxes matched ($\mathrm{IoU} \ge 0.50$) by at least one candidate in the pool; Pool Oracle $\mathrm{AP}_{50}$ and Fused $\mathrm{AP}_{50}$ report class-pooled 101-point interpolated $\mathrm{AP}_{50}$ (\texttt{evaluate\_ap}, sorting all categories along a single global confidence curve after ranking per-image matched pool boxes ahead of unmatched false positives; discrete 101-point recall quantization and unmatched-tail greedy matching allow Pool Oracle $\mathrm{AP}_{50}$ to slightly exceed Pool Max Recall). Ranking Headroom ($\text{Pool Oracle }\mathrm{AP}_{50} - \text{Fused }\mathrm{AP}_{50}$, computed from unrounded values) upper-bounds the $\mathrm{AP}_{50}$ improvement achievable through improved post-decode selection alone over the identical candidate pool. Truncation-Adjusted Oracle $\mathrm{AP}_{50}$ is shown separately as a diagnostic reference that also excludes unrecoverable truncated ground-truth boxes ($\dagger$ denotes datasets with native ground-truth truncation annotations; remaining splits use image-boundary proximity).}}
\label{tab:app_oracle}
\footnotesize
\setlength{\tabcolsep}{5pt}
\begin{tabular}{@{}lrrrrr@{}}
\toprule
Split & Pool Max Recall & Pool Oracle $\mathrm{AP}_{50}$ & Fused $\mathrm{AP}_{50}$ & Ranking Headroom & Trunc.-Adj.\ Oracle $\mathrm{AP}_{50}$ \\
\midrule
VisDrone-dev (500)$^\dagger$ & 61.03 & 61.39 & 40.18 & 21.21 & 61.39 \\
VisDrone-val (548) & 74.95 & 74.72 & 48.78 & 25.94 & 75.25 \\
FLIR Thermal (1,144) & 81.95 & 81.96 & 62.98 & 18.98 & 82.18 \\
AI-TOD v2 (2,804) & 11.47 & 11.88 & 4.83 & 7.05 & 11.88 \\
KITTI (7,481)$^\dagger$ & 89.06 & 89.56 & 68.00 & 21.55 & 90.10 \\
MOT17Det (5,316) & 79.54 & 80.61 & 47.87 & 32.74 & 82.18 \\
\bottomrule
\end{tabular}
\end{table}

Table~\ref{tab:app_oracle} separates detector recall ceilings from post-decode ranking headroom. On AI-TOD v2, pool recall saturates at $11.47\%$ ($11.88\%$ pool oracle $\mathrm{AP}_{50}$), so frozen COCO detector recall on tiny aerial objects, not post-decode merging, is the main bottleneck. On VisDrone-val ($25.94$ headroom) and MOT17Det ($32.74$ headroom), large accuracy gains remain available from better post-decode selection alone without extra forward passes. That matches the $+10.00$ AP jump on MOT17Det once Stage~4 and Base Trust are enabled (Table~\ref{tab:ablation_k}).

\end{document}